\RequirePackage{fix-cm}
\documentclass{article}
\usepackage{iclr2027_conference,times}

\usepackage{amsmath,amsfonts,bm}

\def\eqref#1{equation~\ref{#1}}

\def\1{\bm{1}}

\DeclareMathAlphabet{\mathsfit}{\encodingdefault}{\sfdefault}{m}{sl}
\SetMathAlphabet{\mathsfit}{bold}{\encodingdefault}{\sfdefault}{bx}{n}

\usepackage[most]{tcolorbox}
\usepackage{tabularx}
\usepackage{booktabs}
\usepackage{array}
\usepackage{colortbl}
\usepackage{wrapfig}
\usepackage{adjustbox}
\usepackage{caption}
\usepackage{graphicx}
\usepackage[table]{xcolor}
\usepackage[utf8]{inputenc}
\usepackage[T1]{fontenc}
\usepackage{hyperref}
\hypersetup{
  hidelinks,
  pdfauthor={Rifat Rafiuddin, Faria Zarin Subah},
  pdftitle={SAE-Locked LoRA: Edit-Specific Sparse-Feature Gradient Routing for Low-Interference Knowledge Editing}
}
\usepackage{url}
\usepackage{amsfonts}
\usepackage{amsmath}
\usepackage{amssymb}
\usepackage{mathtools}
\usepackage{amsthm}
\usepackage{microtype}
\usepackage{subcaption}
\usepackage{multirow}
\usepackage{makecell}
\usepackage{tikz}
\usetikzlibrary{arrows.meta,backgrounds,calc,fit,matrix,positioning,shapes}
\usepackage{pgfplots}
\usepgfplotslibrary{groupplots}
\pgfplotsset{compat=1.18}
\usepackage{algorithm}
\usepackage{algpseudocode}
\usepackage{placeins}
\usepackage{comment}
\usepackage{multicol}
\usepackage{longtable}

\excludecomment{archivedduplicate}
\graphicspath{{assets/}}

\newcommand{\method}{\textsc{SAE-Locked LoRA}}
\newcommand{\sg}{\operatorname{sg}}
\newcommand{\cf}{\texttt{correct\_flip}}

\newtcolorbox{casebox}[2][]{
  enhanced,
  breakable,
  colback=white,
  colframe=black!25,
  coltitle=black,
  colbacktitle=black!5,
  fonttitle=\bfseries,
  title={#2},
  boxrule=0.45pt,
  arc=2pt,
  left=5pt,
  right=5pt,
  top=4pt,
  bottom=4pt,
  before skip=0.6em,
  after skip=0.6em,
  #1
}

\definecolor{SAEInk}{HTML}{16324A}
\definecolor{SAEBlue}{HTML}{1F6E8C}
\definecolor{SAETeal}{HTML}{2A9D8F}
\definecolor{SAEGold}{HTML}{E3A12F}
\definecolor{SAECoral}{HTML}{E76F51}
\definecolor{SAEViolet}{HTML}{6C63B5}
\definecolor{SAEMist}{HTML}{EFF5F7}
\definecolor{SAELine}{HTML}{A8BBC6}

\newcommand{\SAERoutingMark}{%
  \begin{tikzpicture}[
      x=1mm,
      y=1mm,
      baseline=(current bounding box.center),
      line cap=round,
      line join=round,
      flow/.style={-Latex, line width=0.82pt},
      echo/.style={line width=0.43pt, opacity=0.42},
      active/.style={circle, draw=white, line width=0.5pt,
                     minimum size=3.0mm, inner sep=0pt},
      inactive/.style={circle, draw=SAELine!85, fill=white,
                       line width=0.42pt, minimum size=1.8mm, inner sep=0pt}
    ]
    \useasboundingbox (0,0) rectangle (70,26);

    \shade[left color=SAEMist, right color=white, rounded corners=3.0mm]
      (0.7,1.2) rectangle (69.3,24.8);
    \draw[SAELine!55, line width=0.4pt, rounded corners=3.0mm]
      (0.7,1.2) rectangle (69.3,24.8);

    \node[inactive] (f1) at (6.0,20.4) {};
    \node[inactive] (f2) at (4.4,14.9) {};
    \node[inactive] (f3) at (7.0,5.5)  {};
    \node[inactive] (f4) at (12.1,22.0) {};
    \node[inactive] (f5) at (13.7,7.6)  {};
    \draw[SAELine!48, line width=0.35pt]
      (f1) -- (f2) -- (7.7,12.9) -- (f3)
      (f1) -- (f4) (7.7,12.9) -- (f5);

    \node[active, fill=SAETeal, minimum size=3.4mm] (a1) at (10.1,17.7) {};
    \node[active, fill=SAEGold, minimum size=3.8mm] (a2) at (7.7,12.9) {};
    \node[active, fill=SAECoral, minimum size=3.2mm] (a3) at (11.1,9.2) {};
    \draw[SAETeal!22, line width=2.1pt] (a1) circle[radius=2.2mm];
    \draw[SAEGold!22, line width=2.1pt] (a2) circle[radius=2.4mm];
    \draw[SAECoral!22, line width=2.1pt] (a3) circle[radius=2.0mm];

    \draw[echo, draw=SAELine] (13.4,21.4)
      .. controls (18.0,22.4) and (20.6,19.7) .. (24.0,17.4);
    \draw[echo, draw=SAELine] (13.3,6.2)
      .. controls (18.4,4.7) and (21.1,7.5) .. (24.0,9.3);
    \draw[flow, draw=SAETeal] (a1.east)
      .. controls (16.8,20.1) and (20.5,17.5) .. (24.5,15.4);
    \draw[flow, draw=SAEGold] (a2.east)
      .. controls (16.5,12.7) and (20.4,12.8) .. (24.5,13.0);
    \draw[flow, draw=SAECoral] (a3.east)
      .. controls (16.8,7.5) and (20.7,9.0) .. (24.5,10.8);

    \fill[white] (28.2,13.0) circle[radius=4.5mm];
    \draw[SAEInk!80, line width=0.75pt] (28.2,13.0) circle[radius=4.5mm];
    \draw[SAETeal, line width=1.35pt]
      (25.25,16.35) arc[start angle=132,end angle=205,radius=4.45mm];
    \draw[SAEGold, line width=1.35pt]
      (31.9,15.55) arc[start angle=35,end angle=-39,radius=4.45mm];
    \draw[SAECoral, line width=1.35pt]
      (27.25,8.65) arc[start angle=258,end angle=319,radius=4.45mm];
    \fill[SAEInk] (28.2,13.0) circle[radius=2.55mm];
    \node[text=white, font=\normalfont\sffamily\bfseries\fontsize{5.4}{5.4}\selectfont]
      at (28.2,13.15) {$S_e$};

    \draw[flow, draw=SAEBlue, line width=0.95pt] (32.7,13.0)
      .. controls (34.5,13.0) and (35.5,13.0) .. (37.2,13.0);
    \draw[echo, draw=SAEBlue] (33.3,15.0) -- (36.0,15.0);
    \draw[echo, draw=SAEBlue] (33.3,11.0) -- (36.0,11.0);

    \begin{scope}[rotate around={-7:(40.0,13.0)}]
      \fill[SAEBlue, rounded corners=0.7mm] (38.2,6.8) rectangle (41.8,19.2);
      \draw[white!35, line width=0.35pt, rounded corners=0.7mm]
        (38.2,6.8) rectangle (41.8,19.2);
      \node[text=white, font=\normalfont\sffamily\bfseries\scriptsize]
        at (40.0,13.0) {A};
    \end{scope}
    \node[text=SAEInk, font=\normalfont\sffamily\bfseries\scriptsize]
      at (44.1,13.0) {$\times$};
    \begin{scope}[rotate around={4:(50.2,13.0)}]
      \fill[SAEViolet, rounded corners=0.7mm] (46.0,10.2) rectangle (54.4,15.8);
      \draw[white!35, line width=0.35pt, rounded corners=0.7mm]
        (46.0,10.2) rectangle (54.4,15.8);
      \node[text=white, font=\normalfont\sffamily\bfseries\scriptsize]
        at (50.2,13.0) {B};
    \end{scope}

    \draw[flow, draw=SAEViolet] (54.7,13.0)
      .. controls (57.4,13.2) and (59.0,14.3) .. (61.2,14.0);
    \draw[flow, draw=SAETeal, line width=0.58pt] (55.1,10.8)
      .. controls (57.8,9.1) and (59.4,10.4) .. (61.5,12.2);
    \draw[flow, draw=SAEGold, line width=0.58pt] (55.0,15.3)
      .. controls (57.4,17.8) and (59.6,16.5) .. (61.5,14.8);
    \node[star, star points=8, star point ratio=1.75, fill=SAEGold,
          draw=SAECoral, line width=0.55pt, minimum size=6.2mm,
          inner sep=0pt] (delta) at (64.3,13.3) {};
    \node[text=SAEInk, font=\normalfont\sffamily\bfseries\fontsize{5.4}{5.4}\selectfont]
      at (64.3,13.3) {$\Delta$};
    \fill[SAETeal] (62.3,20.4) circle[radius=0.55mm];
    \fill[SAECoral] (67.6,19.1) circle[radius=0.48mm];
    \fill[SAEViolet] (67.1,7.0) circle[radius=0.42mm];
    \draw[SAEGold, line width=0.52pt] (59.8,19.4) -- ++(0,2.0)
      (58.8,20.4) -- ++(2.0,0);
  \end{tikzpicture}%
}

\DeclareRobustCommand{\SAEIllustratedTitle}{%
  \parshape=3
    0.19\textwidth 0.81\textwidth
    0.19\textwidth 0.81\textwidth
    0pt            \textwidth
  \makebox[0pt][l]{%
    \hspace{-0.19\textwidth}
    \raisebox{-0.25\baselineskip}[0pt][0pt]{%
      \resizebox{0.17\textwidth}{!}{\SAERoutingMark}%
    }%
  }%
  SAE-Locked LoRA: Edit-Specific Sparse-Feature Gradient Routing for
  Low-Interference Knowledge Editing%
}

\title{\SAEIllustratedTitle}
\iclrfinalcopy
\author{%
  \makebox[\dimexpr\textwidth-2\tabcolsep\relax][c]{%
    Rifat Rafiuddin\textsuperscript{1}\qquad\qquad
    Faria Zarin Subah\textsuperscript{2,3}}\\[2pt]
  \begin{tabular*}{\dimexpr\textwidth-2\tabcolsep\relax}[t]{@{}c@{\extracolsep{\fill}}cc@{}}
    \textsuperscript{1}Oklahoma State University &
    \textsuperscript{2}University of Asia Pacific &
    \textsuperscript{3}University of Cambridge \\
    \href{mailto:srafiud@okstate.edu}{\small\texttt{srafiud@okstate.edu}} &
    \href{mailto:fariazarin@uap-bd.edu}{\small\texttt{fariazarin@uap-bd.edu}} &
    \href{mailto:fzs21@cantab.ac.uk}{\small\texttt{fzs21@cantab.ac.uk}}
  \end{tabular*}%
}

\begin{document}
\maketitle
\lhead{Accepted at ICLR 2027}
\vspace{-13.675pt}

\newif\ifreviewchanges
\ifdefined\REVIEWMODE
  \reviewchangestrue
\else
  \reviewchangesfalse
\fi
\newcommand{\reviewfix}[1]{%
  \ifreviewchanges\textcolor{red}{\textbf{#1}}\else#1\fi}

\begin{abstract}

Knowledge edits should change a requested behavior without perturbing unrelated behavior, yet a low-rank adapter can alter broad internal directions despite updating few parameters. We introduce \textbf{\method{}}, which uses a frozen sparse autoencoder as an edit-specific coordinate system for LoRA optimization. Normalized edit-loss gradients select the smallest bounded latent set covering a target attribution mass; only the edit gradient is routed through this fixed set, while preservation gradients use a separate unmasked pass. On CounterFact, the method retains comparable success to vanilla LoRA (99.6 versus 99.8), improves locality (89.5 versus 63.7), and reduces KL drift (0.16 versus 0.65). Under an objective-matched comparison it gains \reviewfix{7.5 locality points over PCA} (95\% CI \reviewfix{$[6.7,8.3]$}). It reaches \reviewfix{49.8 exact match and 28.5 micro \cf{}} on matched ReCoE and retains \reviewfix{91.8\%} success after 100 sequential edits, versus 18.2\% for MEMIT and 8.4\% for vanilla LoRA. Cross-backbone and bypass-path tests support the routing mechanism while delimiting its architectural scope.

\end{abstract}

\section{Introduction}
\label{sec:introduction}

Knowledge editing changes a targeted prediction while attempting to preserve the rest of a language model \citep{Mitchell2021MEND,Meng2022LocatingAE,Meng2022MEMIT}. The difficult part is not fitting the requested answer. It is \textbf{controlling collateral change}: successful edits can damage neighboring facts, drift on unrelated prompts, or fail to propagate through downstream reasoning \citep{HoelscherObermaier2023EditFailures,Li2024PitfallsKE,Cohen2024RippleEdits,Hua2024ReCoE}. Parameter-efficient fine-tuning does not by itself solve this problem. LoRA updates few parameters, but those parameters can still move activations along many behaviorally relevant directions \citep{Hu2021LoRA}.

Most editing methods constrain a location, a parameter update, or a set of neurons. We instead ask which \textbf{\emph{feature directions}} should carry the optimization signal for a particular edit. A sparse autoencoder supplies a reusable coordinate system over an internal activation, but the SAE is neither assumed to be perfectly monosemantic nor treated as a human explanation. Its role is operational: \textbf{score coordinates for the current edit, allocate a bounded feature budget, route the edit gradient through that budget, and measure whether the resulting update leaks outside it}.

This view leads to \textbf{\method{}}. A frozen SAE is trained once at a chosen model site. For an edit request, \textbf{gradient attribution selects the smallest feature set covering a prescribed fraction of attribution mass}. A forward-identity hook then projects the edit-loss gradient through the selected latent coordinates. Locality gradients are deliberately left unmasked and are accumulated through a second backward pass. The evaluated model adapts only the \textbf{layer-16 MLP \texttt{down\_proj}} that produces the hooked activation (\reviewfix{241,664} trainable parameters); hence every trainable edit-loss path crosses the mask. This architectural condition is \textbf{part of the method's scope, not an unconditional guarantee for arbitrary adapter placement}.

The evidence supports a \textbf{deliberately scoped claim}. On CounterFact, objective-matched coordinate controls isolate a 7.5-point locality gain over attributed PCA coordinates, beyond dimensionality reduction alone. A full mask--regularizer factorial shows that routing adds 7.4 points with both preservation losses held fixed. Matched ReCoE evaluation, 100-edit streams, three-backbone replication, and parameter-matched bypass tests extend the empirical scope, while causal ablations support local intervention sensitivity. These results do not imply a unique feature decomposition, monosemanticity, or an architecture-independent guarantee.

\textbf{The contributions are:} \textbf{(1)} an edit-specific SAE-coordinate projection of the \emph{edit-loss} gradient for LoRA, implemented with an identity-preserving hook and two backward passes so preservation gradients remain unconstrained; \textbf{(2)} adaptive attribution-mass budgeting, with explicit mask bounds, saturation diagnostics, and an audit workflow that records attribution, ablation, stability, and drift; and \textbf{(3)} matched evaluation on CounterFact, KnowEdit, and ReCoE, with coordinate, factorial, sequential, cross-backbone, bypass, causal, robustness, sparsity, and distribution-shift analyses.

\begin{figure*}[t]
\centering
\includegraphics[width=\textwidth]{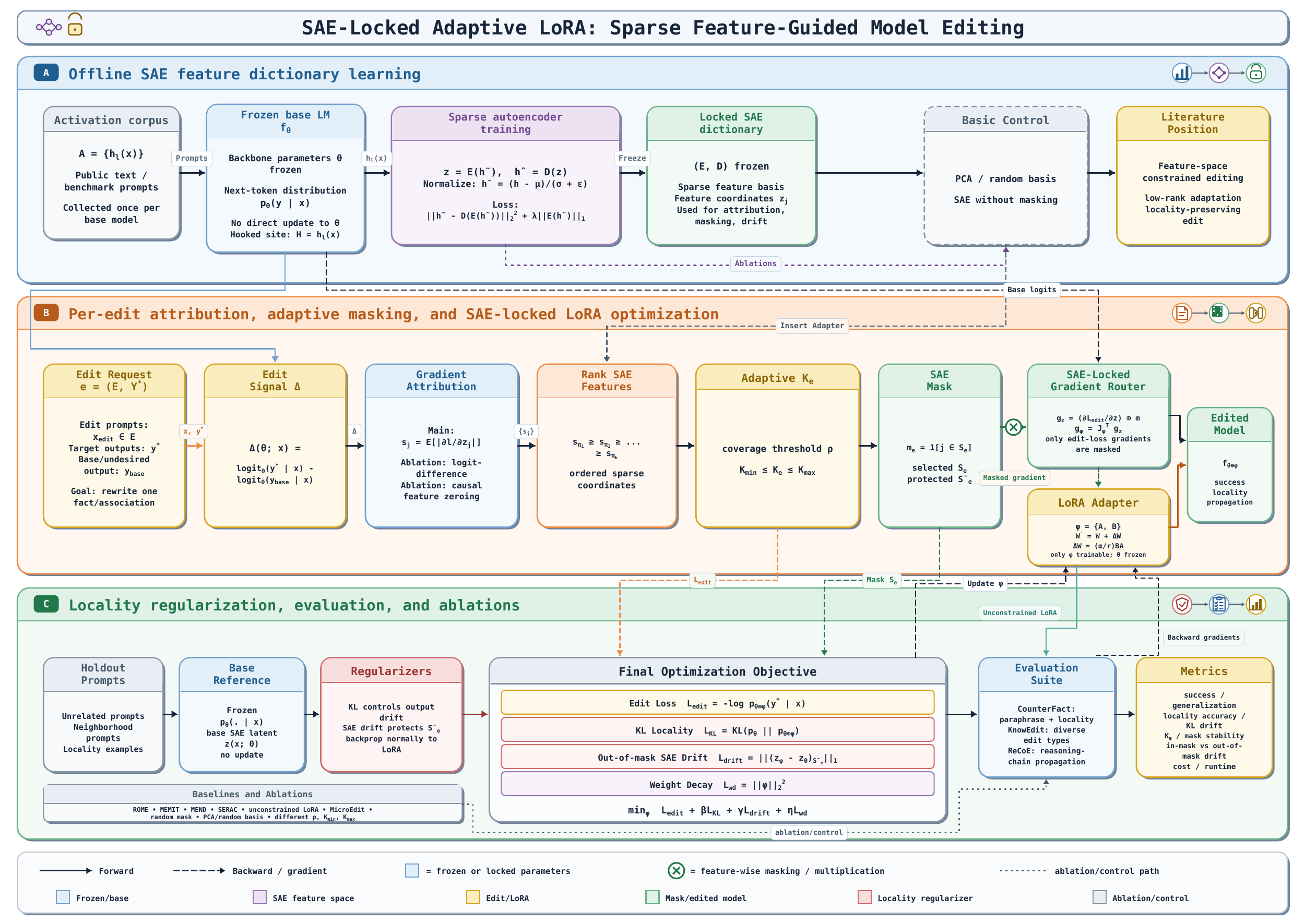}
\caption{\textbf{SAE-Locked Adaptive LoRA pipeline.} A \textbf{frozen SAE supplies the feature coordinates} (top); each edit produces an \textbf{attribution-ranked adaptive mask and a masked edit-loss gradient} (middle); locality regularizers and evaluation quantify \textbf{collateral change} (bottom). The implementation computes the \textbf{masked edit gradient and the unmasked preservation gradient in two separate backward passes}, as formalized in Section~\ref{sec:method}.}
\label{fig:main_pipeline}
\label{fig:overview}
\end{figure*}

\section{Related Work and Positioning}
\label{sec:related_main}

\paragraph{Knowledge editing, sparse features, and gradient projection.}
ROME and MEMIT directly update localized factual associations; MEND learns an editor; SERAC uses an external memory; AlphaEdit projects direct updates into a preservation-oriented null space; and FiNE localizes memories at neuron granularity \citep{Meng2022LocatingAE,Meng2022MEMIT,Mitchell2021MEND,Mitchell2022SERAC,Fang2025AlphaEdit,Pan2025FiNE}. MicroEdit is the \textbf{closest SAE-based editor}: it uses sparse representations for neuron-level disentanglement and localization \citep{Wang2025MicroEdit}. \method{} instead uses an \textbf{edit-specific SAE mask} as the coordinate system through which a LoRA edit gradient is transmitted. The broad idea of reducing interference by projecting gradients is not new. GPM derives SVD bases from previous-task activations and updates in directions orthogonal to the stored subspace; PEGP extends this continual-learning view to parameter-efficient tuning, including LoRA \citep{Saha2021GPM,Qiao2025PEGP}. Our setting and projection direction differ: \textbf{no historical task subspace is stored}, and the gradient is routed \emph{through} coordinates attributed to the current edit rather than \emph{away from} coordinates important to previous tasks. Table~\ref{tab:positioning} makes this distinction explicit. Extended related work appears in Appendix~\ref{sec:related}.

\begin{table}[t]
\centering
\caption{Positioning relative to the closest control mechanisms.
\emph{``Away''} avoids a stored subspace; \emph{``through''} routes
the edit signal through selected coordinates.}
\label{tab:positioning}

\vspace{2pt}

\begin{tcolorbox}[
    enhanced,
    width=\linewidth,
    colback=gray!3,
    colframe=gray!55,
    colbacktitle=gray!12,
    coltitle=black,
    title={Control-mechanism comparison},
    fonttitle=\ttfamily\bfseries\small,
    boxrule=0.8pt,
    titlerule=0.7pt,
    arc=3.5pt,
    outer arc=3.5pt,
    left=3pt,
    right=3pt,
    top=3pt,
    bottom=3pt,
    boxsep=0pt,
    before skip=0pt,
    after skip=0pt
]

\scriptsize
\setlength{\tabcolsep}{2.5pt}
\renewcommand{\arraystretch}{1.18}

\begin{tabularx}{\linewidth}{
    >{\raggedright\arraybackslash}p{0.22\linewidth}
    >{\raggedright\arraybackslash}p{0.15\linewidth}
    >{\raggedright\arraybackslash}p{0.255\linewidth}
    >{\raggedright\arraybackslash}X
}
\toprule

\rowcolor{gray!10}
\textbf{Method}
&
\textbf{Setting}
&
\textbf{Control unit / subspace}
&
\textbf{Update mechanism}
\\

\midrule

\mbox{\textbf{GPM} {\tiny\citep{Saha2021GPM}}}
&
Continual learning
&
SVD basis of prior-task activations
&
Project new gradients \emph{away from} stored subspaces
\\[2pt]

\mbox{\textbf{PEGP} {\tiny\citep{Qiao2025PEGP}}}
&
Continual PEFT
&
Historical feature space for adapters / LoRA
&
Project PEFT gradients \emph{away from} protected features
\\[2pt]

\mbox{\textbf{MicroEdit} {\tiny\citep{Wang2025MicroEdit}}}
&
Lifelong editing
&
SAE-assisted neuron localization
&
Direct localized neuron-level editing
\\[2pt]

\mbox{\textbf{AlphaEdit} {\tiny\citep{Fang2025AlphaEdit}}}
&
Factual editing
&
Preservation-oriented null space
&
Null-space-projected direct update
\\[2pt]

\mbox{\textbf{FiNE} {\tiny\citep{Pan2025FiNE}}}
&
Factual editing
&
Located FFN neurons
&
Direct fine-grained neuron update
\\

\midrule

\rowcolor{gray!12}
\mbox{\textbf{\method{}}}
&
\textbf{Per-request editing}
&
\textbf{SAE coordinates attributed to the current edit}
&
\textbf{Route edit-loss gradient \emph{through} an adaptive mask; train LoRA}
\\

\bottomrule
\end{tabularx}

\end{tcolorbox}
\end{table}

\section{Method}
\label{sec:method}

\begin{figure}[t]
\centering

\resizebox{\linewidth}{!}{%
\begin{tikzpicture}[
    >=Latex,
    boxnode/.style={
        inner sep=0pt,
        outer sep=0pt,
        anchor=north
    },
    flow/.style={
        -{Latex[length=2.2mm,width=1.5mm]},
        line width=0.9pt,
        draw=black!60
    }
]


\node[boxnode] (sae) {
\begin{tcolorbox}[
    enhanced,
    width=5.0cm,
    height=2.85cm,
    colback=blue!5,
    colframe=blue!55!black,
    colbacktitle=blue!11,
    coltitle=blue!65!black,
    title={1. Train once and freeze},
    fonttitle=\ttfamily\bfseries\small,
    fontupper=\ttfamily\bfseries\scriptsize,
    boxrule=0.8pt,
    titlerule=0.7pt,
    arc=3.5pt,
    outer arc=3.5pt,
    left=3pt,
    right=3pt,
    top=6pt,
    bottom=5pt,
    before skip=0pt,
    after skip=0pt
]

\raggedright

Layer-16 post-FFN activations \(h\).

\vspace{7pt}

SAE coordinates:
\(\displaystyle z = E(\tilde h)\).

\vfill

Backbone and SAE frozen.

\end{tcolorbox}
};


\node[
    boxnode,
    right=0.28cm of sae.north east,
    anchor=north west
] (mask) {
\begin{tcolorbox}[
    enhanced,
    width=5.0cm,
    height=2.85cm,
    colback=orange!7,
    colframe=orange!75!black,
    colbacktitle=orange!12,
    coltitle=orange!85!black,
    title={2. Select once per edit},
    fonttitle=\ttfamily\bfseries\small,
    fontupper=\ttfamily\bfseries\scriptsize,
    boxrule=0.8pt,
    titlerule=0.7pt,
    arc=3.5pt,
    outer arc=3.5pt,
    left=3pt,
    right=3pt,
    top=6pt,
    bottom=5pt,
    before skip=0pt,
    after skip=0pt
]

\raggedright

Feature score:
\(\displaystyle
s_j =
\frac{
\left|\partial \mathcal L_{\rm edit}/\partial z_j\right|
}{
\sigma_j
}
\).
Smallest bounded mask covering \(\rho\).

\vfill

Mask fixed for all 50 steps.

\end{tcolorbox}
};


\node[
    boxnode,
    right=0.28cm of mask.north east,
    anchor=north west
] (opt) {
\begin{tcolorbox}[
    enhanced,
    width=5.0cm,
    height=2.85cm,
    colback=green!6,
    colframe=green!50!black,
    colbacktitle=green!11,
    coltitle=green!45!black,
    title={3. Optimize LoRA},
    fonttitle=\ttfamily\bfseries\small,
    fontupper=\ttfamily\bfseries\scriptsize,
    boxrule=0.8pt,
    titlerule=0.7pt,
    arc=3.5pt,
    outer arc=3.5pt,
    left=3pt,
    right=3pt,
    top=6pt,
    bottom=5pt,
    before skip=0pt,
    after skip=0pt
]

\raggedright

Masked backward pass for
\(\mathcal L_{\rm edit}\).

\vspace{7pt}

Unmasked backward pass for preservation.

\vfill

Only layer-16 \texttt{down\_proj} is trainable.

\end{tcolorbox}
};


\draw[flow]
    ([xshift=1mm]sae.east)
    --
    ([xshift=-1mm]mask.west);

\draw[flow]
    ([xshift=1mm]mask.east)
    --
    ([xshift=-1mm]opt.west);

\end{tikzpicture}%
}

\caption{
Compact operational view of \method{}.
Figure~\ref{fig:main_pipeline} gives the complete original pipeline;
this view isolates the three steps needed to reproduce the evaluated
configuration.
}
\label{fig:compact_overview}

\end{figure}
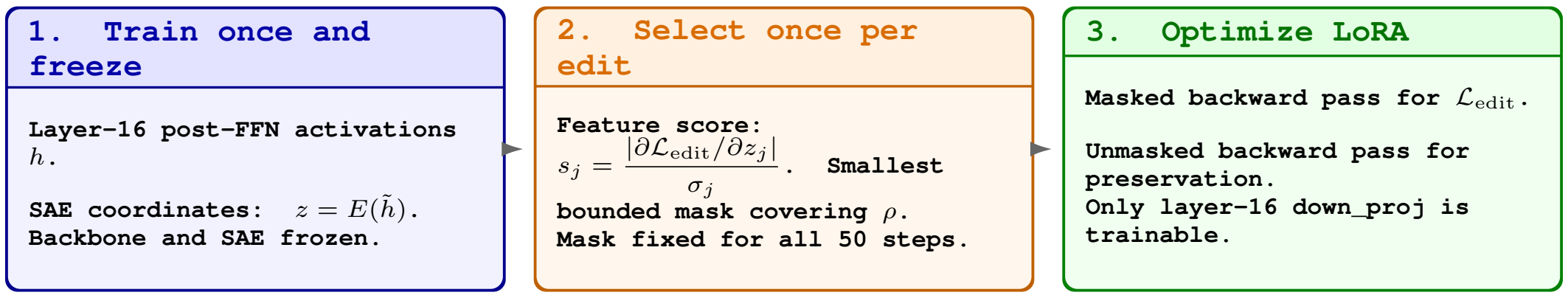

\subsection{Editing objective and SAE coordinates}

Let $f_\theta$ be a \textbf{frozen autoregressive language model}. An edit request $e=(\mathcal E,\mathcal Y^\star)$ supplies prompts and desired targets; $\mathcal H$ contains unrelated holdout prompts. We seek LoRA parameters $\phi$ that \textbf{reduce target negative log-likelihood while preserving the base distribution on $\mathcal H$}. At the chosen hook, activation $h\in\mathbb R^d$ is standardized as $\tilde h=(h-\mu)/(\sigma+\epsilon)$ and encoded by a frozen SAE as $z=E(\tilde h)\in\mathbb R^k$.

Before optimization, feature $j$ receives the \textbf{background-normalized gradient score}
\begin{equation}
s_j=\frac{\mathbb E_{(x,y^\star)\in(\mathcal E,\mathcal Y^\star)}
\left|\partial \ell(x,y^\star)/\partial z_j(x)\right|}
{\operatorname{Std}_{x\sim\mathcal B}[z_j(x)]+\epsilon}
\label{eq:feature_score_main}
\end{equation}
If $s_{\pi_1}\ge\cdots\ge s_{\pi_k}$, the \textbf{edit-specific budget and mask} are
\begin{equation}
K_e=\min\!\left\{K\in[K_{\min},K_{\max}]:
\frac{\sum_{q=1}^{K}s_{\pi_q}}{\sum_{j=1}^{k}s_j+\epsilon}\ge\rho\right\},
\quad S_e=\{\pi_1,\ldots,\pi_{K_e}\},\quad m_j=\mathbb I[j\in S_e]
\label{eq:mask_main}
\end{equation}
The mask is \textbf{computed once from the frozen base model and remains fixed throughout the edit}. If the threshold is not reached, $K_e=K_{\max}$ and the edit is marked as \emph{saturated}.

\subsection{Forward identity, masked edit gradient, and no-bypass scope}

Let $P_m=\operatorname{diag}(m)$ and $D$ be the frozen SAE decoder. Because $D$ reconstructs the \emph{standardized} activation, its output is first mapped back to raw activation units. Stop-gradient constructions then \textbf{preserve the forward activation exactly while changing its derivative}:
\begin{equation}
\begin{aligned}
z_m&=P_mz+\sg((I-P_m)z),\\
\hat h_{\mathrm{raw},m}&=\mu+(\sigma+\epsilon)\odot D(z_m),\\
h_m&=\hat h_{\mathrm{raw},m}+\sg\!\left(h-\hat h_{\mathrm{raw},m}\right)
\end{aligned}
\label{eq:identity_hook_main}
\end{equation}
Numerically, \textbf{$z_m=z$ and $h_m=h$}. In backpropagation, however, $\partial z_m/\partial z=P_m$, so the edit-loss contribution to the adapter gradient is
\begin{equation}
g_{\rm edit}=\left(\frac{\partial z}{\partial\phi}\right)^{\!\top}
P_m\frac{\partial\mathcal L_{\rm edit}}{\partial z_m}
\label{eq:masked_gradient_main}
\end{equation}
\textbf{Routing guarantee and its boundary.} For every $j\notin S_e$, $e_j^\top P_m\nabla_{z_m}\mathcal L_{\rm edit}=0$; equivalently, Equation~\ref{eq:masked_gradient_main} sums only \textbf{selected-coordinate contributions}. This is an \emph{exact derivative statement at the hook}, not a guarantee that the resulting parameter update or every downstream activation lies in the decoder span. The main configuration hooks \textbf{transformer block 16 (1-based), immediately after its MLP \texttt{down\_proj} and before residual addition}, and applies LoRA only to that \texttt{down\_proj}; later layers are frozen. \textbf{Every trainable edit-loss path therefore crosses Equation~\ref{eq:identity_hook_main}.} Arbitrary adapters after or around the hook need not obey this constraint; a harder decoder-span parameterization (Option B) is evaluated in Appendix~\ref{app:optB}.

\subsection{Two-pass optimization and audit record}

The preservation loss is
\begin{equation}
\mathcal L_{\rm preserve}=\beta\,\mathbb E_{x\in\mathcal H}
\mathrm{KL}\!\left(p_\theta(\cdot\mid x)\,\|\,p_{\theta\oplus\phi}(\cdot\mid x)\right)
+\gamma\,\mathbb E_{x\in\mathcal H}\|\Delta z_{\bar S_e}(x)\|_1
+\eta\|\phi\|_2^2
\label{eq:preserve_main}
\end{equation}
Each AdamW step uses \textbf{two backward passes}: \textbf{(i)} enable the masked identity hook and compute $g_{\rm edit}$; \textbf{(ii)} bypass the mask and compute $g_{\rm preserve}=\nabla_\phi\mathcal L_{\rm preserve}$; then set $g_\phi=g_{\rm edit}+g_{\rm preserve}$ and update once. A single permanent hook on the summed loss would also mask preservation gradients and would implement a \emph{different objective}.

For each edit, the method records $S_e$, scores and realized coverage, $K_e$ and saturation, paraphrase/seed stability, post-hoc selected-feature ablation effects, KL drift, and in-/out-of-mask latent drift. The workflow checks \textbf{behavioral success}, then \textbf{mask concentration and stability}, then \textbf{intervention support}, and finally \textbf{collateral drift}. An edit is flagged for \emph{unstable masks, weak ablation support, high out-of-mask drift, or $K_{\max}$ saturation}. This is an \textbf{\emph{audit record}}; it neither decides whether an edit is reasonable nor certifies safety or causal completeness.

\begin{algorithm}[t]
\caption{\textbf{Per-edit optimization in the evaluated Option-A configuration}}
\label{alg:main_optimization}
\centering

\begin{tcolorbox}[
    enhanced,
    width=\linewidth,
    colback=gray!3,
    colframe=gray!55,
    colbacktitle=gray!12,
    coltitle=black,
    title={Per-edit optimization procedure},
    fonttitle=\ttfamily\bfseries\small,
    boxrule=0.8pt,
    titlerule=0.7pt,
    arc=3.5pt,
    outer arc=3.5pt,
    left=4pt,
    right=4pt,
    top=4pt,
    bottom=4pt,
    boxsep=0pt,
    before skip=0pt,
    after skip=0pt
]

\small
\begin{algorithmic}[1]

\Require Frozen $f_\theta,E,D$; edit set
$(\mathcal E,\mathcal Y^\star)$; holdout set $\mathcal H$;
$\rho,K_{\min},K_{\max}$; $T$ steps.

\State Compute normalized feature scores
$\{s_j\}_{j=1}^{k}$ using
Equation~\ref{eq:feature_score_main}.

\State Select $(K_e,S_e,m)$ once using
Equation~\ref{eq:mask_main}; record coverage and saturation.

\State Initialize LoRA $\phi$ only on the hooked block-16 MLP
\texttt{down\_proj}.

\For{$t=1,\ldots,T$}

    \State Zero adapter gradients; enable
    Equation~\ref{eq:identity_hook_main}; backpropagate
    $\mathcal L_{\rm edit}$ to obtain $g_{\rm edit}$.

    \State Bypass the mask; backpropagate
    Equation~\ref{eq:preserve_main} to obtain
    $g_{\rm preserve}$.

    \State Set
    $\nabla_\phi \leftarrow
    g_{\rm edit}+g_{\rm preserve}$
    and take one AdamW step.

\EndFor

\State Measure success, paraphrase transfer, KL drift,
in-/out-of-mask drift, ablation support, and mask stability.

\Ensure Edited adapter $\phi$ and audit record $\mathcal R_e$.

\end{algorithmic}

\end{tcolorbox}
\end{algorithm}

\section{Experimental Setup}
\label{sec:experiments}

\paragraph{Main configuration.}
Matched tables use \textbf{Llama-2-7b-chat-hf} \citep{touvron2023llama2}. The SAE is trained for \textbf{100{,}000 steps} with batch size \textbf{4{,}096} on \textbf{100 million layer-16 post-FFN activations} sampled from the RedPajama-1T \citep{weber2024redpajama} training split; \emph{no benchmark test prompt is supplied to the activation pipeline}. The default dictionary has \textbf{32{,}768 features}, ReLU latents, and $\lambda=3\times10^{-3}$. LoRA targets only \textbf{layer-16 \texttt{down\_proj}}, with \textbf{rank 16}, scale 32, dropout 0.05, AdamW learning rate $5\times10^{-4}$, and \textbf{50 steps}. The default mask uses $\rho=0.95$ and $(K_{\min},K_{\max})=(32,128)$. The holdout batch contains \textbf{128 prompts}; regularizer weights are $(\beta,\gamma,\eta)=(1.0,0.5,0.01)$.

\paragraph{Benchmarks and comparisons.}
We use the \textbf{standard CounterFact protocol}, \textbf{KnowEdit v1.0}, and the \textbf{November 2024 ReCoE release} \citep{Meng2022LocatingAE,Zhang2024KnowEdit,Hua2024ReCoE,ReCoEGitHub}. Matched comparisons share the same model, split, prompts, decoder, edit interface, and evaluator. CounterFact uses 2,000 held-out edits; ReCoE uses 1,000 eligible instances. Hyperparameters were selected on disjoint development data (500 CounterFact edits; common 200-trial cap). Reported uncertainty is \textbf{mean$\pm$standard deviation over seeds $\{42,43,44,45,46\}$}. The rank-16 layer-16 \texttt{down\_proj} adapter has exactly \reviewfix{\textbf{$16(11{,}008+4{,}096)=241{,}664$ parameters}}. External KnowEdit numbers remain separate in Table~\ref{tab:knowedit_external}; Appendix~\ref{app:repro} gives full protocols and identifiers.

\paragraph{Metrics and statistical scope.}
CounterFact reports \textbf{direct success, paraphrase generalization, neighborhood locality, and KL divergence} from the unedited model. KnowEdit is reported component-wise for \textbf{Insert, Modify, and Erase}. ReCoE reports exact match, eligible-instance micro \cf{}, category macro \cf{}, and locality KL. CounterFact intervals resample edit instances as clusters while retaining aligned seed-level control averages; prespecified paired contrasts use Holm--Bonferroni correction. Appendix~\ref{app:decisive_validation} gives the exact inference and validation protocols.

\section{Results}
\label{sec:results}

\subsection{CounterFact: locality relative to vanilla LoRA}

\begin{wraptable}{l}{0.60\textwidth}
\vspace{-0.8em}
\centering
\caption{CounterFact under the project-local reproduced protocol. Higher is better except KL drift.}
\label{tab:main_counterfact}
\label{tab:counterfact}
\vspace{-0.4em}

\tiny
\setlength{\tabcolsep}{2.0pt}
\renewcommand{\arraystretch}{1.02}

\resizebox{\linewidth}{!}{%
\begin{tabular}{lcccc}
\toprule
\textbf{Method}
&
\textbf{Success}
&
\textbf{Paraphrase}
&
\textbf{Locality}
&
\textbf{KL drift}
\\
\midrule

ROME \citep{Meng2022LocatingAE}
&
$99.9\pm0.1$
&
$96.3\pm0.4$
&
$84.8\pm0.7$
&
$0.54\pm0.03$
\\

MEMIT \citep{Meng2022MEMIT}
&
$99.9\pm0.1$
&
$\mathbf{97.5}\pm0.3$
&
$86.6\pm0.5$
&
$0.49\pm0.04$
\\

MEND \citep{Mitchell2021MEND}
&
$82.4\pm1.2$
&
$71.3\pm1.5$
&
$59.4\pm1.1$
&
$0.72\pm0.08$
\\

SERAC \citep{Mitchell2022SERAC}
&
$92.1\pm0.8$
&
$25.9\pm1.5$
&
$91.8\pm0.4$
&
$\mathbf{0.08}\pm0.01$
\\

Vanilla LoRA \citep{Hu2021LoRA}
&
$99.8\pm0.1$
&
$97.2\pm0.2$
&
$63.7\pm2.1$
&
$0.65\pm0.09$
\\

AlphaEdit \citep{Fang2025AlphaEdit}
&
$99.9\pm0.1$
&
$96.4\pm0.5$
&
$\mathbf{98.8}\pm0.2$
&
$0.15\pm0.02$
\\

FiNE \citep{Pan2025FiNE}
&
$99.9\pm0.1$
&
$96.0\pm0.5$
&
$90.0\pm0.4$
&
$0.20\pm0.03$
\\

\rowcolor{gray!12}
\textbf{\method{}}
&
$\mathbf{99.6\pm0.2}$
&
$\mathbf{97.1\pm0.3}$
&
$\mathbf{89.5\pm0.6}$
&
$\mathbf{0.16\pm0.02}$
\\

\bottomrule
\end{tabular}%
}

\vspace{-0.6em}
\end{wraptable}

Table~\ref{tab:main_counterfact} supports the \textbf{low-interference claim} relative to the unconstrained adapter: success changes by $-0.2$ points, locality improves by $25.8$ points, and KL drift falls by $0.49$. The objective-matched basis comparison in Appendix~\ref{app:coordinate_controls} isolates a \reviewfix{7.5-point locality gain over PCA} (paired 95\% CI $[6.7,8.3]$, $d_z=0.43$, Holm-corrected $p<0.001$). \emph{The table does not imply superiority across every metric}: AlphaEdit has higher locality, while SERAC has lower KL but substantially worse paraphrase generalization.

\subsection{KnowEdit and ReCoE: strengths and boundaries}

\begin{wraptable}{l}{0.58\textwidth}
\vspace{-0.8em}
\centering
\caption{KnowEdit under the project-local reproduced protocol. Bold marks the best result in each component.}
\label{tab:main_knowedit}
\label{tab:knowedit_reproduced}
\vspace{-0.4em}

\tiny
\setlength{\tabcolsep}{2.0pt}
\renewcommand{\arraystretch}{1.02}

\resizebox{\linewidth}{!}{%
\begin{tabular}{lccc}
\toprule
\textbf{Method}
&
\textbf{Insert}
&
\textbf{Modify}
&
\textbf{Erase}
\\
\midrule

Vanilla LoRA \citep{Hu2021LoRA}
&
$59.8\pm1.5$
&
$53.9\pm1.4$
&
$10.5\pm0.8$
\\

MicroEdit \citep{Wang2025MicroEdit}
&
$62.1\pm0.8$
&
$84.5\pm0.6$
&
$48.2\pm1.1$
\\

AlphaEdit \citep{Fang2025AlphaEdit}
&
$20.6\pm1.2$
&
$89.7\pm0.5$
&
$52.3\pm1.4$
\\

FiNE \citep{Pan2025FiNE}
&
$68.0\pm0.8$
&
$\mathbf{95.1}\pm0.4$
&
$\mathbf{59.8}\pm0.9$
\\

\rowcolor{gray!12}
\textbf{\method{}}
&
$\mathbf{85.4}\pm0.4$
&
$88.2\pm0.4$
&
$49.7\pm0.9$
\\

\bottomrule
\end{tabular}%
}

\vspace{-0.6em}
\end{wraptable}

On KnowEdit, \method{} achieves the strongest Insert score in the
project-local comparison, indicating particular strength in introducing
new factual associations. Its Insert performance exceeds the strongest
competing baseline by 17.4 percentage points, while improving over
Vanilla LoRA across all three components. On Modify, \method{} outperforms
MicroEdit and Vanilla LoRA, although FiNE is stronger on Modify and Erase.
These results suggest that SAE-constrained updates offer the clearest
advantage when inserting new knowledge rather than modifying or removing
existing associations. We do not collapse these heterogeneous components
into a manuscript-defined aggregate; the evidence therefore supports a
component-specific, not uniform, advantage.

\clearpage

\begin{wraptable}{l}{0.66\textwidth}
\vspace{-0.5em}
\centering
\caption{Matched ReCoE evaluation on Llama-2-7b-chat-hf \citep{touvron2023llama2}. Micro
\cf{} is instance-weighted; macro averages the six category rates.}
\label{tab:main_recoe}
\label{tab:recoe}
\vspace{-0.4em}

\tiny
\setlength{\tabcolsep}{2.0pt}
\renewcommand{\arraystretch}{1.02}

\resizebox{\linewidth}{!}{%
\begin{tabular}{lcccc}
\toprule
\textbf{Method}
&
\textbf{Exact match}
&
\textbf{Micro \cf{}}
&
\textbf{Macro \cf{}}
&
\textbf{KL} $\downarrow$
\\
\midrule
No edit & $6.2\pm0.0$ & $0.0\pm0.0$ & $0.0\pm0.0$ & -- \\
MEMIT \citep{Meng2022MEMIT} & $3.8\pm0.6$ & $2.8\pm0.5$ & $2.5\pm0.4$ & $0.49\pm0.06$ \\
MicroEdit \citep{Wang2025MicroEdit} & $12.5\pm0.9$ & $11.9\pm0.8$ & $11.2\pm0.8$ & $0.42\pm0.05$ \\
Vanilla LoRA \citep{Hu2021LoRA} & $15.2\pm1.1$ & $14.0\pm1.0$ & $13.5\pm1.1$ & $0.65\pm0.09$ \\
FiNE \citep{Pan2025FiNE} & $16.8\pm1.3$ & $16.5\pm1.2$ & $15.8\pm1.1$ & $0.20\pm0.03$ \\
AlphaEdit \citep{Fang2025AlphaEdit} & $24.3\pm1.5$ & $21.0\pm1.4$ & $19.5\pm1.5$ & $\mathbf{0.15\pm0.02}$ \\
\rowcolor{gray!12}
\textbf{\method{}}
& \reviewfix{$\mathbf{49.8\pm2.1}$} & \reviewfix{$\mathbf{28.5\pm0.7}$}
& \reviewfix{$\mathbf{26.5\pm0.7}$} & $0.16\pm0.02$ \\

\bottomrule
\end{tabular}%
}

\vspace{-0.6em}
\end{wraptable}

\method{} gives the strongest matched exact-match and \cf{} results,
while retaining locality KL close to AlphaEdit and FiNE. The no-edit
model can answer some questions correctly without executing a
counterfactual flip, explaining its nonzero exact match and zero
\cf{}. The category checksum contains 285 correct flips among 1,000
eligible instances, reproducing the 28.5\% micro rate; the six-category
macro is 26.5\%. Appendix~\ref{app:recoe_reconciliation} reports all
denominators and observed counts.

\section{Analysis}
\label{sec:analysis}

\subsection{The adaptive threshold exposes a capacity--locality frontier}

\begin{wraptable}{l}{0.60\textwidth}
\vspace{-0.85em}
\centering
\captionsetup{font=scriptsize,skip=2pt}
\caption{CounterFact sensitivity to attribution coverage $\rho$ (five seeds). The trend is smooth: broader masks improve success but increase collateral drift.}
\label{tab:rho_sweep_main}

\tiny
\setlength{\tabcolsep}{1.8pt}
\renewcommand{\arraystretch}{1.00}

\resizebox{\linewidth}{!}{%
\begin{tabular}{cccccc}
\toprule
$\rho$
&
$\mathbb E[K_e]$
&
$K_{\max}$ sat.
&
\textbf{Success}
&
\textbf{Locality}
&
\textbf{KL drift}
\\
\midrule

0.80
& 35
& 0.0\%
& $91.4\pm0.8$
& $91.8\pm0.5$
& $0.12\pm0.01$
\\

0.85
& 42
& 0.0\%
& $96.1\pm0.6$
& $91.0\pm0.5$
& $0.13\pm0.02$
\\

0.90
& 48
& 0.0\%
& $99.1\pm0.3$
& $90.2\pm0.4$
& $0.15\pm0.02$
\\

\rowcolor{gray!12}
\textbf{0.95}
& \textbf{61}
& \textbf{6.4\%}
& $\mathbf{99.6\pm0.2}$
& $\mathbf{89.5\pm0.6}$
& $\mathbf{0.16\pm0.02}$
\\

0.975
& 82
& 18.5\%
& $99.7\pm0.2$
& $83.5\pm0.9$
& $0.28\pm0.04$
\\

0.99
& 115
& 42.1\%
& $99.8\pm0.1$
& $77.2\pm1.2$
& $0.40\pm0.05$
\\

\bottomrule
\end{tabular}%
}
\vspace{-0.65em}
\end{wraptable}

As $\rho$ rises from 0.80 to 0.99, the mean mask grows from \textbf{35 to 115 features}. Success rises by \textbf{8.4 points}, but locality falls by \textbf{14.6 points} and KL drift more than triples. We use $\rho=0.95$ as a \textbf{high-success operating point near the observed knee}, \emph{not as a universally optimal threshold}. Fixed-budget, attribution-rule, constraint-type, dictionary-size, sparsity, hook, regularizer, robustness, and transfer diagnostics appear in Appendices~\ref{app:original_visual_record} and~\ref{app:more_ablate}.

\subsection{Adaptive budgets and prompt perturbations}

\begin{wraptable}{l}{0.61\textwidth}
\vspace{-0.75em}
\centering
\captionsetup{font=scriptsize,skip=2pt}


\begin{minipage}{\linewidth}
\centering

\captionof{table}{\textbf{Fixed and adaptive CounterFact masks.}
Adaptive $\rho=0.95$ retains near-best success while avoiding the
locality degradation of the largest fixed budget.}
\label{tab:main_adaptive_mask}
\label{tab:adaptive_mask}
\label{tab:main_budget_robustness}

\vspace{-0.30em}

\tiny
\setlength{\tabcolsep}{1.45pt}
\renewcommand{\arraystretch}{0.96}

\resizebox{\linewidth}{!}{%
\begin{tabular}{lcccc}
\toprule
\textbf{Mask rule}
&
$\mathbb E[K_e]$
&
\textbf{Success} $\uparrow$
&
\textbf{Locality} $\uparrow$
&
\textbf{KL} $\downarrow$
\\
\midrule

Fixed $K=32$
& 32
& $96.2\pm0.4$
& $\mathbf{91.5}\pm0.5$
& $\mathbf{0.11}\pm0.02$
\\

Fixed $K=64$
& 64
& $99.5\pm0.2$
& $88.4\pm0.6$
& $0.19\pm0.03$
\\

Fixed $K=128$
& 128
& $\mathbf{99.7}\pm0.1$
& $76.2\pm1.2$
& $0.42\pm0.05$
\\

Adaptive, $\rho=0.90$
& 48
& $99.1\pm0.3$
& $90.2\pm0.4$
& $0.15\pm0.02$
\\

\rowcolor{gray!12}
\textbf{Adaptive, $\rho=0.95$}
& \textbf{61}
& $99.6\pm0.2$
& $89.5\pm0.6$
& $0.16\pm0.02$
\\

\bottomrule
\end{tabular}%
}

\end{minipage}

\vspace{0.15em}


\begin{minipage}{\linewidth}
\centering

\captionof{table}{\textbf{Robustness to controlled prompt perturbations.}
Perturbed prompts are meaning-preserving surface-form variants of the
same edit request: the subject, relation, and desired target are held
fixed while the surrounding wording is changed. Drop denotes the
resulting success loss in percentage points; Jaccard measures mask
overlap where a feature mask is defined. This is a separate robustness
protocol, so its clean KL column is not pooled with Table~\ref{tab:main_counterfact}.}
\label{tab:main_robustness}
\label{tab:robustness}

\vspace{-0.30em}

\tiny
\setlength{\tabcolsep}{1.35pt}
\renewcommand{\arraystretch}{0.96}

\resizebox{\linewidth}{!}{%
\begin{tabular}{lcccc}
\toprule
\textbf{Method}
&
\textbf{Clean KL} $\downarrow$
&
\textbf{Pert. KL} $\downarrow$
&
\textbf{Jaccard} $\uparrow$
&
\textbf{Drop} $\downarrow$
\\
\midrule

Vanilla LoRA \citep{Hu2021LoRA}
& $0.85\pm0.12$
& $1.15\pm0.14$
& --
& $2.6\pm0.4$
\\

MicroEdit \citep{Wang2025MicroEdit}
& $0.28\pm0.04$
& $0.42\pm0.06$
& $0.52\pm0.08$
& $44.9\pm2.1$
\\

AlphaEdit \citep{Fang2025AlphaEdit}
& $\mathbf{0.15}\pm0.02$
& $0.21\pm0.03$
& --
& $25.0\pm1.8$
\\

FiNE \citep{Pan2025FiNE}
& $0.20\pm0.03$
& $0.24\pm0.04$
& --
& $3.9\pm0.5$
\\

\rowcolor{gray!12}
\textbf{\method{}}
& $0.16\pm0.02$
& $\mathbf{0.19}\pm0.02$
& $\mathbf{0.78}\pm0.05$
& $\mathbf{2.5}\pm0.3$
\\

\bottomrule
\end{tabular}%
}

\end{minipage}

\vspace{-0.55em}
\end{wraptable}

Fixed $K$ imposes the \emph{same capacity on concentrated and diffuse
edits}, whereas the adaptive rule allocates capacity according to each
request's attribution mass. At $\rho=0.95$, it uses \textbf{61 features
on average}, improving locality by \textbf{13.3 points} and reducing KL
by \textbf{0.26} relative to fixed $K=128$, with only a
\textbf{0.1-point reduction in success}. Conversely, fixed $K=32$
improves locality and KL but sacrifices 3.4 success points.

Prompt robustness uses meaning-preserving surface-form variants in which
the subject, relation, and target remain fixed while only the surrounding
wording changes. Under these perturbations, \method{} preserves
\textbf{78\% mask overlap} on average and KL rises only from
\textbf{0.16 to 0.19}, compared with 0.85 to 1.15 for vanilla LoRA.
\method{} also achieves the \textbf{lowest perturbed KL}, the
\textbf{highest applicable Jaccard overlap}, and the
\textbf{smallest success drop} at $2.5\pm0.3$ points. The larger drops
for MicroEdit and AlphaEdit therefore reflect sensitivity to these
controlled rewrites rather than a changed factual target. These results
support \textbf{stability under the tested perturbations}, without
implying invariance to arbitrary rephrasings or broader distribution
shifts. The auxiliary robustness run is reported as a distinct protocol;
its vanilla-LoRA clean KL ($0.85$) is therefore not substituted for the
full CounterFact value ($0.65$) in Table~\ref{tab:main_counterfact}.

\subsection{Fixed-budget attribution and constraint ablations}

\begin{wraptable}{l}{0.60\textwidth}
\vspace{-0.80em}
\centering
\captionsetup{font=scriptsize,skip=2pt}


\begin{minipage}{\linewidth}
\centering

\captionof{table}{Feature-scoring ablation with fixed $K=64$.
Holding the feature budget constant isolates the scoring rule.}
\label{tab:main_attr_ablation}
\label{tab:attr}

\vspace{-0.30em}

\tiny
\setlength{\tabcolsep}{1.7pt}
\renewcommand{\arraystretch}{0.96}

\resizebox{\linewidth}{!}{%
\begin{tabular}{lcccc}
\toprule
\textbf{Scoring}
&
\textbf{Success}
&
\textbf{Gen.}
&
\textbf{Locality}
&
\textbf{Rel. cost}
\\
\midrule

Logit-diff.
& $97.5\pm0.6$
& $92.1\pm0.8$
& $79.8\pm1.2$
& $1\times$
\\

\rowcolor{gray!12}
\textbf{Gradient attr.}
& $\mathbf{99.5}\pm0.2$
& $\mathbf{96.8}\pm0.3$
& $88.4\pm0.6$
& $2\times$
\\

Causal ablation
& $99.2\pm0.3$
& $96.1\pm0.4$
& $\mathbf{92.5}\pm0.5$
& $O(|\mathcal F|)$
\\

\bottomrule
\end{tabular}%
}

\end{minipage}

\vspace{0.18em}


\begin{minipage}{\linewidth}
\centering

\captionof{table}{Constraint-type ablation with gradient-attributed,
fixed-$K=64$ coordinates. Holding the mask fixed isolates the
constraint implementation.}
\label{tab:main_constraint_ablation}
\label{tab:constraint}

\vspace{-0.30em}

\tiny
\setlength{\tabcolsep}{2.0pt}
\renewcommand{\arraystretch}{0.96}

\resizebox{0.84\linewidth}{!}{%
\begin{tabular}{lcccc}
\toprule
\textbf{Constraint}
&
\textbf{Success}
&
\textbf{Gen.}
&
\textbf{Locality}
&
\textbf{s/edit}
\\
\midrule

\rowcolor{gray!12}
\textbf{Option A}
& $\mathbf{99.5}\pm0.2$
& $\mathbf{96.8}\pm0.3$
& $88.4\pm0.6$
& $\mathbf{34.6}\pm1.2$
\\

Option B
& $97.9\pm0.4$
& $94.2\pm0.5$
& $\mathbf{93.1}\pm0.4$
& $37.2\pm1.5$
\\

\bottomrule
\end{tabular}%
}

\end{minipage}

\vspace{-0.55em}
\end{wraptable}

Tables~\ref{tab:main_attr_ablation} and
\ref{tab:main_constraint_ablation} report controlled fixed-budget
ablations with exactly $K=64$ selected features. These experiments are
distinct from the main adaptive configuration, which selects a
request-specific budget $K_e$ with $\mathbb{E}[K_e]=61$. Holding the
budget fixed prevents differences in mask size from confounding the
comparisons of feature-scoring and constraint mechanisms.

At fixed $K=64$, logit-difference scoring provides the least expensive
selection rule but yields the weakest success, generalization, and
locality. Gradient attribution raises success from $97.5$ to $99.5$,
generalization from $92.1$ to $96.8$, and locality from $79.8$ to
$88.4$, while increasing relative scoring cost from $1\times$ to only
$2\times$. Feature-wise causal ablation achieves the strongest
locality, $92.5$, but requires interventions across the candidate
feature set and therefore incurs $O(|\mathcal F|)$ per-edit selection
cost. The fixed-budget comparison consequently supports gradient
attribution as the most practical balance among edit efficacy,
generalization, locality, and computational cost.

The constraint ablation uses the same gradient-attributed $K=64$
coordinates for both options. Option B improves locality by 4.7
points, from $88.4$ to $93.1$, but reduces success by 1.6 points and
generalization by 2.6 points. Option A is also faster, requiring
$34.6\pm1.2$ rather than $37.2\pm1.5$ seconds per edit. These results
support Option A when edit success and transfer are prioritized, while
Option B remains useful when stronger locality justifies reduced edit
efficacy.

These fixed-$K$ ablations motivate the choice of gradient attribution
and Option A, but they are not the headline adaptive-mask result. The
main configuration combines these components with adaptive
attribution-mass budgeting and obtains
$99.6\pm0.2$ success, $97.1\pm0.3$ generalization, and
$89.5\pm0.6$ locality. Detailed formulations of the scoring and
constraint mechanisms appear in Appendix~\ref{app:attrib_mask}.
\subsection{The update concentrates drift in selected coordinates}

\begin{figure*}[h]
\centering

\begin{tcolorbox}[
    enhanced,
    width=\textwidth,
    colback=gray!3,
    colframe=gray!55,
    colbacktitle=gray!12,
    coltitle=black,
    title={Activation Drift Across Selected and Unselected SAE Coordinates},
    fonttitle=\ttfamily\bfseries\small,
    fontupper=\ttfamily,
    boxrule=0.8pt,
    titlerule=0.7pt,
    arc=3.5pt,
    outer arc=3.5pt,
    left=4pt,
    right=4pt,
    top=3pt,
    bottom=2pt,
    boxsep=0pt,
    before skip=0pt,
    after skip=0pt
]

\centering

\pgfplotsset{
  mainvanilla/.style={
    draw=blue!70!black,
    fill=blue!25,
    fill opacity=0.45,
    ybar interval,
    line width=0.5pt
  },
  mainours/.style={
    draw=red!70!black,
    fill=red!25,
    fill opacity=0.45,
    ybar interval,
    line width=0.5pt
  },
  maindriftaxis/.style={
    width=0.438\linewidth,
    height=3.35cm,
    xmin=0,
    xmax=6,
    ymin=0,
    xlabel={Drift magnitude $\|\Delta z_e\|_1$},
    ylabel={Relative frequency},
    xtick={0,1,2,3,4,5,6},
    axis line style={black!55},
    tick style={black!55},
    grid=major,
    grid style={dashed,gray!22},
    enlarge x limits=false,
    clip=false,
    scale only axis,
    tick label style={font=\ttfamily\scriptsize},
    label style={font=\ttfamily\bfseries\scriptsize},
    title style={align=center,font=\ttfamily\bfseries\small,yshift=0.5pt},
    legend style={
      font=\ttfamily\scriptsize,
      draw=gray!50,
      fill=white,
      fill opacity=0.92,
      text opacity=1,
      rounded corners=1.5pt,
      cells={anchor=west},
      inner xsep=3pt,
      inner ysep=2pt
    }
  }
}

\resizebox{0.97\linewidth}{!}{%
\begin{tikzpicture}
\begin{groupplot}[
  group style={
    group size=2 by 1,
    horizontal sep=0.95cm
  }
]


\nextgroupplot[
  maindriftaxis,
  ymax=0.75,
  ytick={0,0.15,0.30,0.45,0.60,0.75},
  title={\textbf{(a) Drift outside mask} $\bar S_e$},
  legend pos=north east
]

\addplot+[mainvanilla] coordinates {
    (0.0,0.10)
    (0.5,0.15)
    (1.0,0.20)
    (1.5,0.18)
    (2.0,0.15)
    (2.5,0.10)
    (3.0,0.07)
    (3.5,0.03)
    (4.0,0.02)
    (4.5,0.00)
    (5.0,0.00)
    (5.5,0.00)
    (6.0,0.00)
};
\addlegendentry{\textbf{Vanilla LoRA}}

\addplot+[mainours] coordinates {
    (0.0,0.65)
    (0.5,0.25)
    (1.0,0.06)
    (1.5,0.03)
    (2.0,0.01)
    (2.5,0.00)
    (3.0,0.00)
    (3.5,0.00)
    (4.0,0.00)
    (4.5,0.00)
    (5.0,0.00)
    (5.5,0.00)
    (6.0,0.00)
};
\addlegendentry{\textbf{\method{}}}


\nextgroupplot[
  maindriftaxis,
  ymax=0.35,
  ytick={0,0.07,0.14,0.21,0.28,0.35},
  ylabel={},
  title={\textbf{(b) Drift inside mask} $S_e$}
]

\addplot+[mainvanilla] coordinates {
    (0.0,0.01)
    (0.5,0.02)
    (1.0,0.05)
    (1.5,0.10)
    (2.0,0.15)
    (2.5,0.25)
    (3.0,0.20)
    (3.5,0.15)
    (4.0,0.05)
    (4.5,0.02)
    (5.0,0.00)
    (5.5,0.00)
    (6.0,0.00)
};

\addplot+[mainours] coordinates {
    (0.0,0.01)
    (0.5,0.02)
    (1.0,0.03)
    (1.5,0.07)
    (2.0,0.12)
    (2.5,0.20)
    (3.0,0.30)
    (3.5,0.15)
    (4.0,0.08)
    (4.5,0.02)
    (5.0,0.00)
    (5.5,0.00)
    (6.0,0.00)
};

\end{groupplot}
\end{tikzpicture}%
}

\end{tcolorbox}

\vspace{0.45em}

\caption{\textbf{Activation drift histograms.}
The distributions show that \method{} suppresses drift outside $S_e$ while retaining targeted drift within $S_e$. Panel~(a) concentrates out-of-mask drift near zero, whereas Panel~(b) preserves nonzero drift in selected coordinates. Independent vertical scales establish concentration, \emph{not causal completeness of $S_e$}.}
\label{fig:main_drift_dist}

\end{figure*}
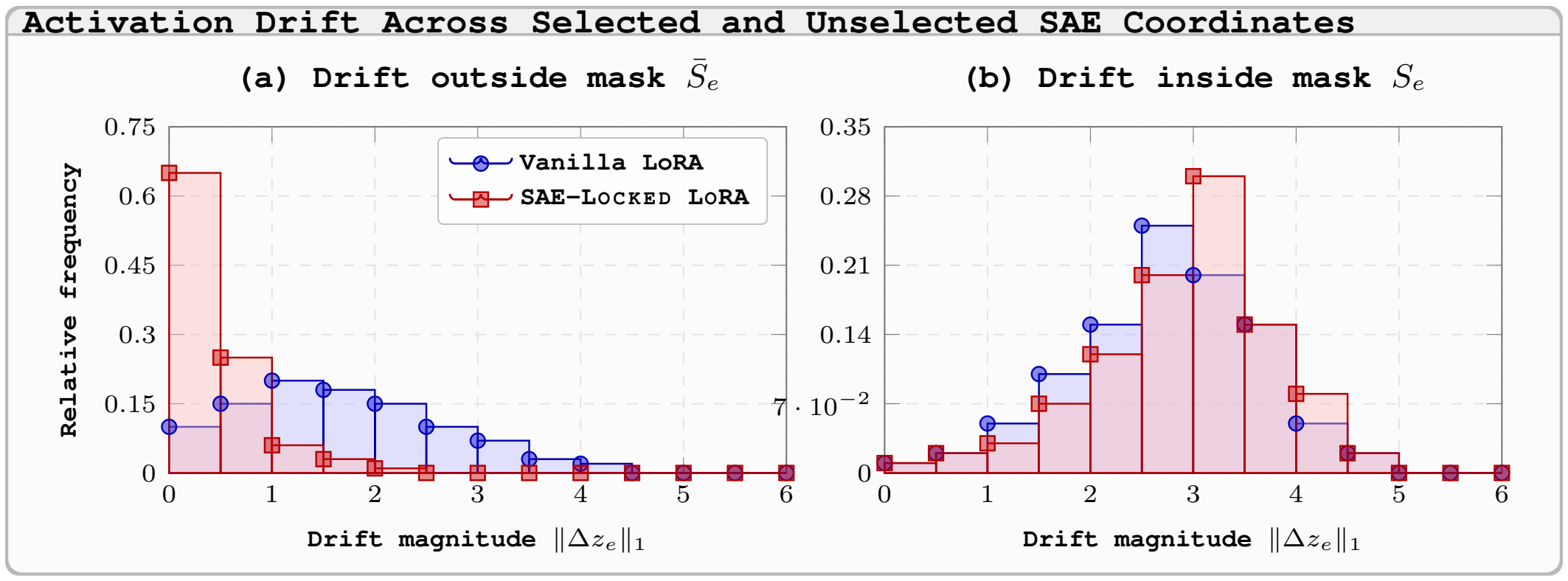
Figure~\ref{fig:main_drift_dist} shows that \method{} concentrates representational drift within the selected coordinates $S_e$ while shifting outside-mask drift toward zero. This separation is consistent with localized, structured updates rather than uniform suppression across the SAE representation. The figure supports localized drift, but not causal completeness, which is evaluated separately through post-hoc ablation.

\subsection{The frozen SAE transfers with measurable degradation}

\begin{wraptable}{l}{0.56\textwidth}
\vspace{-0.80em}
\centering
\captionsetup{font=scriptsize,skip=1.5pt}


\begin{minipage}{0.94\linewidth}
\centering

\captionof{table}{\textbf{Editing efficiency.}
``Additional params'' denotes additional stored or trainable adapter
parameters beyond the base model; a value of 0 for direct-weight
editors does \emph{not} imply that no base-model parameters are
modified. Timing excludes one-time preprocessing and is
hardware-dependent.}
\label{tab:main_efficiency}
\label{tab:efficiency}

\vspace{-0.30em}

\tiny
\setlength{\tabcolsep}{1.20pt}
\renewcommand{\arraystretch}{0.92}

\begin{tabular}{lccc}
\toprule
\textbf{Method}
&
\textbf{Additional params}
&
\textbf{Time/edit} $\downarrow$
&
\textbf{One-time cost}
\\
\midrule

ROME \citep{Meng2022LocatingAE}
& 0
& $12.5\pm0.4$ s
& Cov. stats ($\sim$h)
\\

MEMIT \citep{Meng2022MEMIT}
& 0
& $18.2\pm0.6$ s
& Cov. stats ($\sim$h)
\\

Vanilla LoRA \citep{Hu2021LoRA}
& \reviewfix{0.242M}
& $32.4\pm0.8$ s
& None
\\

MicroEdit \citep{Wang2025MicroEdit}
& 0.5M
& $38.1\pm1.3$ s
& SAE ($\sim$GPU d)
\\

AlphaEdit \citep{Fang2025AlphaEdit}
& 0
& $6.5\pm0.3$ s
& Cov./proj. ($\sim$h)
\\

FiNE \citep{Pan2025FiNE}
& 0
& $\mathbf{2.5}\pm0.2$ s
& None
\\

\rowcolor{gray!12}
\textbf{\method{}}
& \reviewfix{\textbf{0.242M}}
& $34.6\pm1.1$ s
& \reviewfix{\textbf{120 GPU-h}}
\\

\bottomrule
\end{tabular}

\end{minipage}

\vspace{0.10em}


\vspace{1.10em}

\begin{minipage}{0.88\linewidth}
\centering

\captionof{table}{\textbf{Frozen-SAE transfer and adaptive-budget diagnostics.}}
\label{tab:main_transfer_scaling}

\vspace{-0.30em}

\tiny
\setlength{\tabcolsep}{1.65pt}
\renewcommand{\arraystretch}{0.90}

\textbf{Transfer and adaptive budget}
\par\vspace{0.06em}

\begin{tabular}{lccccc}
\toprule
\textbf{Source}
&
\textbf{MSE} $\downarrow$
&
\textbf{Cos.} $\uparrow$
&
\textbf{Active}
&
$\mathbb E[K_e]$
&
\textbf{Sat.} $\downarrow$
\\
\midrule

RedPajama val.
& 0.089
& 0.96
& 45
& --
& --
\\

CounterFact
& \reviewfix{0.094}
& \reviewfix{0.942}
& \reviewfix{45.2}
& 61.2
& 6.4\%
\\

KnowEdit
& 0.094
& 0.94
& 51
& 68
& 9.7\%
\\

ReCoE
& 0.102
& 0.92
& 55
& 74
& 13.2\%
\\

\bottomrule
\end{tabular}

\end{minipage}

\vspace{-0.55em}
\end{wraptable}

Table~\ref{tab:main_efficiency} reports \emph{additional stored or
trainable adapter parameters}; zero for direct-weight editors therefore
does not imply that base-model weights are unchanged.
Table~\ref{tab:main_transfer_scaling} shows that the frozen SAE
\textbf{remains sparse but degrades off its training distribution}: on
ReCoE, MSE rises by 0.013, cosine similarity falls by 0.04, and ten more
features activate on average. ReCoE also requires the \textbf{largest
masks and highest saturation}, indicating greater capacity pressure
\emph{without establishing causation}. Full transfer results appear in
Appendix~\ref{app:more_ablate}.

\subsection{Compute overhead is modest per edit but substantial offline}

The SAE adds \textbf{2.2 seconds per edit} (6.8\%) over vanilla LoRA
with the same \reviewfix{\textbf{241,664 trainable parameters}} and 50
steps; peak memory rises from 16.8 to 18.2 GB. The offline dictionary
costs \reviewfix{120 A100 GPU-hours} and amortizes in simple compute-time
terms only after roughly 196,000 edits. Appendix~\ref{app:efficiency_complete}
reports the measurement stack and all timing components. Cross-backbone
replication appears in Appendix~\ref{app:cross_backbone_complete}.

\subsection{What the diagnostics do and do not establish}

The identity hook establishes a \textbf{mechanistic statement about the implemented gradient path}: in the specified no-bypass architecture, selected SAE coordinates carry the edit-loss gradient. Post-hoc ablations provide \textbf{local intervention evidence} that selected coordinates support the target logit. \emph{Neither implies a unique mechanism, monosemantic features, or causal completeness.} Cross-distribution reconstruction and sparsity checks assess whether the coordinate system remains usable, not whether feature IDs provide semantic explanations.

The audit workflow therefore combines four checks: \textbf{(1)} success and paraphrase generalization; \textbf{(2)} coverage, mask size, saturation, and stability; \textbf{(3)} target-logit change after selected-feature ablation; and \textbf{(4)} KL and in-/out-of-mask drift. The required machine-readable audit schema and diagnostic templates appear in Appendices~\ref{app:original_visual_record} and~\ref{app:qual}.

\subsection{Decisive tests and evidential scope}

\begin{wraptable}{l}{0.61\textwidth}
\vspace{-0.85em}
\centering
\captionsetup{font=scriptsize,skip=2pt}
\caption{\textbf{Decisive validation.} Completed tests close the four
prespecified empirical gates; claims remain scoped to their protocols.}
\label{tab:main_decisive_validation}

\tiny
\setlength{\tabcolsep}{1.6pt}
\renewcommand{\arraystretch}{0.96}
\begin{tabular}{p{0.22\linewidth}p{0.38\linewidth}p{0.33\linewidth}}
\toprule
\textbf{Claim}
&
\textbf{Main statistic}
&
\textbf{Result}
\\
\midrule

Basis specificity
& Paired locality versus best matched coordinate control
& \reviewfix{$+7.5$ vs. PCA; 95\% CI $[6.7,8.3]$}
\\

Sequential retention
& Retained success after 100 edits
& \reviewfix{91.8\% vs. MEMIT 18.2\%, LoRA 8.4\%}
\\

Paired inference
& Matched SAE--PCA effect
& \reviewfix{$d_z=0.43$, Holm $p<0.001$}
\\

Bypass robustness
& Coverage and locality across placements
& \reviewfix{100\%/89.5 to 23\%/71.4}
\\

\bottomrule
\end{tabular}

\vspace{-0.65em}
\end{wraptable}

Table~\ref{tab:main_decisive_validation} closes four central evidence
gates. Matched coordinate controls support the learned SAE basis and
edit-specific selection rule; five edit-order permutations show
retention through 100 updates; paired inference quantifies the main
contrast; and parameter-matched bypass placements show locality
degrading monotonically with covered-gradient fraction. The coordinate
controls help distinguish SAE-specific benefits from generic subspace
restriction, while the sequential experiments assess robustness to
accumulated edits and edit ordering. The paired statistical analysis
further establishes the consistency and significance of the observed
advantage across matched experimental conditions. The bypass experiments
further identify how reduced gradient coverage affects locality,
clarifying the conditions under which the proposed routing mechanism
remains effective. These results support the routing mechanism but do
not establish a unique or causally complete decomposition. Appendix~
\ref{app:decisive_validation} reports full tables, protocols, and
confidence intervals.

\newpage
\subsection{Preservation objective and SAE sparsity}

\begin{wraptable}{l}{0.57\textwidth}
\vspace{-0.75em}
\centering
\captionsetup{font=scriptsize,skip=2pt}

\caption{Objective and sparsity sensitivity (SAE mask on in every
objective row). KL+drift balances fitting and locality;
$\lambda=3\times10^{-3}$ avoids strong-sparsity success collapse.}
\label{tab:main_objective_sensitivity}
\label{tab:regs}

\vspace{-0.30em}

\tiny
\setlength{\tabcolsep}{1.35pt}
\renewcommand{\arraystretch}{0.91}

\textbf{Preservation-objective ablation}
\par\vspace{0.06em}

\begin{tabular}{lcccc}
\toprule
\textbf{Regularizer}
&
\textbf{Succ.} $\uparrow$
&
\textbf{Gen.} $\uparrow$
&
\textbf{Loc.} $\uparrow$
&
\textbf{KL} $\downarrow$
\\
\midrule

KL only
& $99.6{\scriptstyle\pm.2}$
& $97.1{\scriptstyle\pm.2}$
& $86.8{\scriptstyle\pm.7}$
& $0.21{\scriptstyle\pm.03}$
\\

Drift only
& $97.1{\scriptstyle\pm.4}$
& $90.5{\scriptstyle\pm1.2}$
& $92.4{\scriptstyle\pm.4}$
& $0.12{\scriptstyle\pm.01}$
\\

\rowcolor{gray!12}
\textbf{KL + drift}
& $99.6{\scriptstyle\pm.2}$
& $97.1{\scriptstyle\pm.3}$
& $89.5{\scriptstyle\pm.6}$
& $0.16{\scriptstyle\pm.02}$
\\

Logit MSE
& $92.4{\scriptstyle\pm.8}$
& $85.3{\scriptstyle\pm1.1}$
& $82.1{\scriptstyle\pm.9}$
& $0.28{\scriptstyle\pm.03}$
\\

Rep. MSE
& $88.6{\scriptstyle\pm1.1}$
& $79.2{\scriptstyle\pm1.5}$
& $85.5{\scriptstyle\pm.8}$
& $0.24{\scriptstyle\pm.03}$
\\

\bottomrule
\end{tabular}

\vspace{0.12em}

\textbf{SAE sparsity sensitivity}
\par\vspace{0.06em}

\setlength{\tabcolsep}{3.0pt}

\begin{tabular}{ccc}
\toprule
$\lambda$
&
\textbf{Success} $\uparrow$
&
\textbf{KL drift} $\downarrow$
\\
\midrule

$10^{-4}$          & 99.8 & 0.85 \\
$5\!\times\!10^{-4}$ & 99.7 & 0.45 \\

\rowcolor{gray!12}
$\mathbf{3\!\times\!10^{-3}}$
& \textbf{99.6}
& \textbf{0.16}
\\

$10^{-2}$          & 98.3 & 0.22 \\
$5\!\times\!10^{-2}$ & 92.4 & 0.35 \\

\bottomrule
\end{tabular}

\vspace{-0.55em}
\end{wraptable}

With the SAE mask fixed on, KL only retains $99.6$ success but has
$86.8$ locality and $0.21$ KL; drift only reaches $92.4$ locality and
$0.12$ KL but reduces success to $97.1$. KL+drift retains $99.6$
success and $97.1$ generalization with $89.5$ locality and $0.16$ KL,
making it the selected efficacy--locality balance rather than a
metricwise-dominant setting. The sparsity
sweep shows a corresponding operating point at
$\lambda=3\times10^{-3}$: weaker penalties permit larger collateral
drift, whereas stronger sparsity begins to suppress edit success.
The intermediate setting therefore balances sparse feature selection
against the representational flexibility required for effective editing.
Together, these ablations motivate the default preservation objective
and SAE sparsity setting. Full protocols appear in
Appendix~\ref{app:more_ablate}.

\section{Auditability and Diagnostic Scope}
\label{sec:auditability}

For every edit, \method{} produces an audit record
\begin{equation}
\mathcal R_e =
(S_e,K_e,\{s_j\}_{j\in S_e},C_e,J_e,A_e,
\mathrm{Drift}_{S_e},\mathrm{Drift}_{\bar S_e},\mathrm{KL})
\label{eq:audit_record}
\end{equation}
which separates \textbf{edit efficacy, allocation quality, intervention
support, and collateral drift}. These diagnostics are intentionally kept
distinct: a successful edit need not be local, a stable mask need not be
causally sufficient, and low KL does not imply that the selected
coordinates explain the entire mechanism.

\begin{wraptable}{l}{0.58\textwidth}
\vspace{-0.55em}
\centering
\captionsetup{font=scriptsize,skip=2pt}

\caption{Per-edit audit checks and their permitted interpretation.}
\label{tab:main_audit_checks}

\vspace{-0.30em}

\tiny
\setlength{\tabcolsep}{1.25pt}
\renewcommand{\arraystretch}{0.91}

\begin{tabular}{
p{0.18\linewidth}
p{0.27\linewidth}
p{0.22\linewidth}
p{0.25\linewidth}
}
\toprule

\textbf{Question}
&
\textbf{Evidence}
&
\textbf{Flag}
&
\textbf{Interpretation}
\\

\midrule

Did the behavior change?
&
Success and paraphrase generalization
&
Failure or brittle transfer
&
Requested behavior was not reliably installed
\\

Was allocation concentrated?
&
$C_e$, $K_e$, saturation, $J_e$
&
Saturation or unstable masks
&
Budget is insufficient or attribution is prompt-sensitive
\\

Do selected coordinates support the target?
&
Target-logit change after ablating $S_e$
&
Weak ablation response
&
Attribution lacks local intervention support
\\

Was collateral change controlled?
&
KL and drift inside/outside $S_e$
&
High KL or $\mathrm{Drift}_{\bar S_e}$
&
The edit is not local under measured probes
\\

\bottomrule
\end{tabular}

\vspace{-0.55em}
\end{wraptable}

Table~\ref{tab:main_audit_checks} defines the scope of each diagnostic.
An edit is therefore not characterized by success alone: \method{}
records whether the allocated subspace is stable, whether intervention
on the selected features affects the target, and whether substantial
change leaks outside that subspace. By separating these measurements,
the audit record helps identify whether failures arise from ineffective
editing, unstable feature allocation, weak intervention support, or
excessive collateral drift. These checks make failures
\textbf{observable and distinguishable}, but they do not establish
monosemanticity, causal completeness, truthfulness, or deployment
safety. The audit-record schema and diagnostic templates appear in
Appendix~\ref{app:original_visual_record} and Appendix~\ref{app:qual}.

\section{Conclusion}
\label{sec:conclusion}

We introduced \method{}, which routes a LoRA edit gradient through edit-specific frozen-SAE coordinates while leaving preservation gradients unmasked. In the evaluated layer-16 no-bypass placement, it preserves CounterFact success while substantially improving locality and KL relative to vanilla LoRA and matched coordinate controls. It also improves matched ReCoE propagation, retains edits through 100 sequential updates, and transfers across three backbones. Factorial, bypass, and causal-ablation results support the routing mechanism while delimiting its scope; they do not establish feature monosemanticity, a unique causal decomposition, or an architecture-independent guarantee.


\newpage

\section*{Ethics Statement}

This work studies controlled knowledge editing in pretrained language
models using sparse-autoencoder coordinates and parameter-efficient
adaptation. Experiments use public research benchmarks and pretrained
models; we do not recruit human participants, conduct user studies, or
collect new personally identifiable information. We follow the licenses
and intended research-use conditions of all datasets, models, and
software used.

\textbf{Ethical scope and potential impact.}
More precise editing can support factual correction, model maintenance,
debugging, and analysis of internal representations, but may also enable
false associations, safety-relevant modifications, or narrowly targeted
changes missed by aggregate metrics. A successful or localized edit
should therefore not be interpreted as inherently safe.

\method{} records selected SAE features, attribution coverage, stability,
intervention responses, and collateral drift to make edits more
inspectable. These diagnostics do not establish causal completeness,
exclude unmeasured behavioral changes, or replace standard safety
evaluation. Our conclusions are limited to the evaluated models,
representational sites, editing settings, and benchmarks, and should not
be treated as a safety guarantee or unrestricted editing interface.
Additional dual-use, release, monitoring, provenance, and rollback
considerations are provided in Appendix~\ref{app:safety}.

\section*{Reproducibility Statement}

The paper specifies the SAE representation, feature-attribution rule,
attribution-mass coverage criterion, adaptive mask construction,
optimization objective, LoRA parameterization, preservation losses, and
evaluation metrics. The full procedure appears in
Algorithm~\ref{alg:appendix_end2end}; adaptive, fixed-budget, and
redundancy-aware mask selection are given in
Algorithms~\ref{alg:adaptive_mask}--\ref{alg:adaptive_greedy}.

The appendix reports hyperparameter sweeps, fixed-budget ablations,
exact parameter counts, matched coordinate and factorial controls,
sequential editing, cross-backbone replication, bypass stress tests,
causal audits, and the full timing protocol. Appendix~\ref{app:recoe_reconciliation}
reconciles ReCoE micro and macro statistics from retained denominators
and event counts. Appendix~\ref{app:decisive_validation} specifies the
clustered bootstrap, paired effect sizes, multiplicity correction, raw
edit-order summaries, software versions, and model/data identifiers.

\section*{AI Use Statement}

We used a general-purpose LLM in limited assistive capacities: (i) copy-editing and restructuring
text for grammar, clarity, concision, and tone; (ii) assisting literature discovery by suggesting
potentially relevant papers and resources; and (iii) providing suggestions on experimental
presentation, ablation design, statistical analysis, pseudocode, \LaTeX{} formatting, and
interpretation of results. All research decisions, experiments, reported numerical results, claims,
citations, and conclusions were reviewed and verified by the authors. LLM-generated suggestions
were treated as advisory rather than experimental evidence, and no estimated or hypothetical
values were reported as empirical results without independent verification.

\FloatBarrier
\clearpage
\bibliographystyle{iclr2027_conference}
\bibliography{ref}

\clearpage
\appendix
\section{Additional Diagnostics and Validation Analyses}
\label{app:new_diagnostics}

This appendix provides additional diagnostics for the frozen SAE,
attribution threshold, and ReCoE evaluation. Unless otherwise stated,
all analyses use the same SAE and editing configuration as the main
experiments.

\subsection{Cross-distribution SAE diagnostics}

Table~\ref{tab:cross_distribution_sae} evaluates whether the
RedPajama-trained SAE remains a usable coordinate system on each editing
benchmark. Each row uses 10{,}000 token activations. Reconstruction
quality degrades moderately as the activation distribution shifts toward
ReCoE, while the representation remains sparse and the dead-feature rate
stays low. These measurements characterize representation quality under
distribution shift; they do not establish monosemanticity.

\begin{table}[!htbp]
\centering
\caption{Frozen-SAE diagnostics on 10{,}000 activations from the
training-domain validation set and each downstream benchmark.}
\label{tab:cross_distribution_sae}

\vspace{-0.25em}
\small
\setlength{\tabcolsep}{4.2pt}
\renewcommand{\arraystretch}{1.02}

\begin{tabular}{lcccc}
\toprule
\textbf{Activation source} & \textbf{Recon. MSE} $\downarrow$ &
\textbf{Cosine} $\uparrow$ & \textbf{Mean active} &
\textbf{Dead rate} $\downarrow$ \\
\midrule
RedPajama validation & 0.089 & 0.960 & 45.2 & 0.012 \\
CounterFact & \reviewfix{0.094} & \reviewfix{0.942} & \reviewfix{45.2} & \reviewfix{0.012} \\
KnowEdit & 0.094 & 0.94 & 51 & 0.01 \\
ReCoE & 0.102 & 0.92 & 55 & 0.02 \\
\bottomrule
\end{tabular}
\end{table}

\subsection{Full attribution-threshold sweep}

Table~\ref{tab:rho_sweep_full} reports the full attribution-coverage
sweep, including paraphrase generalization. Increasing $\rho$ expands
the selected feature set and improves success and generalization, but
progressively weakens locality and increases KL drift. The rise in
$K_{\max}$ saturation indicates that high-coverage requests increasingly
exceed the configured feature budget. The selected operating point,
$\rho=0.95$, lies near the observed success--locality knee rather than
representing a universally optimal threshold.

\begin{table}[!htbp]
\centering
\caption{CounterFact sensitivity to attribution coverage $\rho$ over
five seeds.}
\label{tab:rho_sweep_full}

\vspace{-0.25em}
\small
\setlength{\tabcolsep}{3.0pt}
\renewcommand{\arraystretch}{1.02}

\begin{adjustbox}{max width=0.92\linewidth}
\begin{tabular}{ccccccc}
\toprule
$\rho$ & $\mathbb E[K_e]$ & $K_{\max}$ sat. & \textbf{Success} &
\textbf{Generalization} & \textbf{Locality} & \textbf{KL drift} \\
\midrule
0.80 & 35 & 0.0\% & $91.4\pm0.8$ & $86.2\pm1.0$ & $91.8\pm0.5$ & $0.12\pm0.01$ \\
0.85 & 42 & 0.0\% & $96.1\pm0.6$ & $92.5\pm0.7$ & $91.0\pm0.5$ & $0.13\pm0.02$ \\
0.90 & 48 & 0.0\% & $99.1\pm0.3$ & $96.0\pm0.4$ & $90.2\pm0.4$ & $0.15\pm0.02$ \\
\rowcolor{gray!12}
\textbf{0.95} & \textbf{61} & \textbf{6.4\%} &
$\mathbf{99.6\pm0.2}$ & $\mathbf{97.1\pm0.3}$ &
$\mathbf{89.5\pm0.6}$ & $\mathbf{0.16\pm0.02}$ \\
0.975 & 82 & 18.5\% & $99.7\pm0.2$ & $97.4\pm0.3$ & $83.5\pm0.9$ & $0.28\pm0.04$ \\
0.99 & 115 & 42.1\% & $99.8\pm0.1$ & $97.6\pm0.2$ & $77.2\pm1.2$ & $0.40\pm0.05$ \\
\bottomrule
\end{tabular}
\end{adjustbox}
\end{table}

\subsection{ReCoE aggregation audit}
\label{app:recoe_reconciliation}

The matched ReCoE evaluation contains 1,000 eligible instances for every
seed. We distinguish the instance-weighted micro rate from the
unweighted category macro:
\begin{equation}
\cf_{\rm micro}=\frac{\sum_c f_c}{\sum_c n_c},\qquad
\cf_{\rm macro}=\frac{1}{6}\sum_{c=1}^{6}\frac{f_c}{n_c}
\label{eq:recoe_macroaverage}
\end{equation}

\begin{table}[!htbp]
\centering
\caption{\textbf{ReCoE event-count checksum for \method{}.} Eligible
counts are fixed per seed; observed flips are mean$\pm$SD over five
seeds. The total reproduces the reported instance-weighted micro rate.}
\label{tab:recoe_macro_reconciliation}

\small
\setlength{\tabcolsep}{5pt}
\renewcommand{\arraystretch}{1.03}
\begin{tabular}{lccc}
\toprule
\textbf{Reasoning category} & \textbf{Eligible} &
\textbf{Observed flips} & \textbf{\cf{}} \\
\midrule
Superlative & 150 & $7.0\pm1.2$ & $4.67\pm0.8$ \\
Comparative & 200 & $137.0\pm3.6$ & $68.50\pm1.8$ \\
Sorting & 150 & $19.0\pm1.8$ & $12.67\pm1.2$ \\
Counting & 180 & $45.0\pm2.5$ & $25.00\pm1.4$ \\
Aggregation & 160 & $13.0\pm1.4$ & $8.13\pm0.9$ \\
Subtraction & 160 & $64.0\pm3.4$ & $40.00\pm2.1$ \\
\midrule
\textbf{Total / micro} & \textbf{1,000} & \reviewfix{$\mathbf{285.0\pm6.8}$} & \reviewfix{$\mathbf{28.50\pm0.7}$} \\
\textbf{Category macro} & -- & -- & \reviewfix{$\mathbf{26.49\pm0.7}$} \\
\bottomrule
\end{tabular}
\end{table}

The count checksum gives $285/1000=\reviewfix{28.50\%}$ for the micro
rate. Averaging the six category percentages gives
$\reviewfix{26.49\%}$ (reported as 26.5\%). Each seed evaluates the same
eligible instances; inferential resampling clusters the five repeated
measurements by instance.

\subsection{Alternate schematic}

\begin{figure*}[t]
\centering
\includegraphics[width=0.96\textwidth]{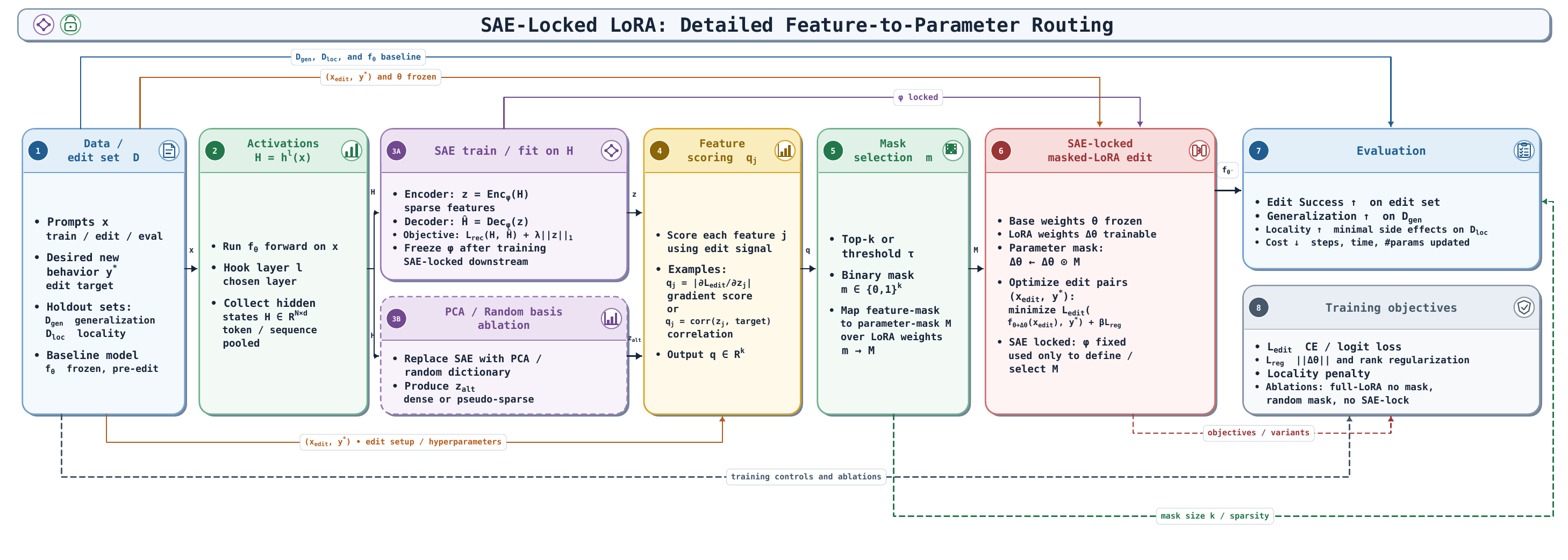}
\caption{Alternate parameter-mask schematic. The diagram represents an
earlier high-level parameter-mask formulation and is retained for
conceptual context; the evaluated default is the Option-A
gradient-routing implementation in Section~\ref{sec:method}.}
\label{fig:legacy_parameter_mask_schematic}
\end{figure*}
Figure~\ref{fig:legacy_parameter_mask_schematic} illustrates the
earlier parameter-mask formulation of SAE-guided knowledge editing.
The schematic provides a conceptual view of how selected SAE features
can constrain parameter updates to an edit-relevant subspace.
However, the evaluated \method{} implementation uses Option-A
gradient routing rather than directly masking model parameters.
In this implementation, selected SAE coordinates constrain the
edit-loss gradient, while preservation objectives remain unrestricted.
The figure is retained to illustrate the conceptual motivation
behind selective updates, not as a representation of the evaluated
architecture or its empirical guarantees.
\section{Supplementary Results and Qualitative Diagnostics}
\label{app:original_visual_record}

This appendix provides complementary results and diagnostics that extend
the main-paper analysis without duplicating figures or tables already
shown in the main text. We include the detailed optimization procedure,
external KnowEdit context, the ReCoE reasoning-type breakdown, the
required per-edit audit schema, the fixed-budget analysis, and edit-level
collateral-drift visualizations.

\subsection{Detailed optimization procedure}

Algorithm~\ref{alg:method} expands the per-edit optimization procedure.
Feature attribution and adaptive mask construction are performed once
for each request, after which the selected set remains fixed throughout
optimization. Only the LoRA parameters are updated; the backbone and
SAE remain frozen. The edit-loss gradient is routed through the selected
SAE coordinates, whereas preservation gradients bypass the mask.

\begin{algorithm}[!htbp]
\caption{\textbf{Detailed per-edit optimization for \method{}}}
\label{alg:method}

\begin{tcolorbox}[
    enhanced,
    breakable,
    colback=gray!3,
    colframe=gray!55,
    colbacktitle=gray!12,
    coltitle=black,
    title={Per-edit optimization procedure},
    fonttitle=\ttfamily\bfseries\small,
    boxrule=0.8pt,
    titlerule=0.7pt,
    arc=3.5pt,
    outer arc=3.5pt,
    left=5pt,
    right=5pt,
    top=4pt,
    bottom=4pt,
    boxsep=2pt
]

\small
\begin{algorithmic}[1]

\Require Frozen model $f_{\theta}$; frozen SAE $(E,D)$ at site
$(\ell,\mathrm{site})$; edit prompts $\mathcal{E}$ with targets
$\mathcal{Y}^{\star}$; holdout prompts $\mathcal{H}$; LoRA rank $r$;
coverage threshold $\rho$; bounds $K_{\min},K_{\max}$; $T$ steps.

\State Compute normalized SAE feature scores
$\{s_j\}_{j=1}^{k}$ for the edit request using gradient attribution.

\State Sort features such that
$s_{\pi_1}\ge s_{\pi_2}\ge\cdots\ge s_{\pi_k}$.

\State Select
\[
K_e=\min\left\{
K\in[K_{\min},K_{\max}] :
\frac{\sum_{q=1}^{K}s_{\pi_q}}
{\sum_{j=1}^{k}s_j+\epsilon}\ge\rho
\right\}.
\]

\State Form the adaptive mask
$m_j=\mathbb{I}[j\in\{\pi_1,\ldots,\pi_{K_e}\}]$
and selected set
$S_e=\{j:m_j=1\}$.

\State Initialize LoRA parameters $\phi=\{A,B\}$; keep
$\theta$ and $(E,D)$ \textbf{frozen}.

\For{$t=1,\ldots,T$}

    \State Sample an edit minibatch from
    $(\mathcal E,\mathcal Y^\star)$ and a holdout minibatch from
    $\mathcal H$.

    \State Zero adapter gradients and enable the masked
    activation-space backward hook.

    \State Backpropagate $\mathcal L_{\rm edit}$ through the selected
    SAE coordinates to obtain $g_{\rm edit}$.

    \State Bypass the edit mask and backpropagate the preservation
    objective to obtain $g_{\rm preserve}$.

    \State Set
    $\nabla_{\phi}\leftarrow g_{\rm edit}+g_{\rm preserve}$
    and take one AdamW step.

\EndFor

\Ensure Edited adapter $\phi$ and audit record $\mathcal R_e$ containing
the selected set, attribution scores, coverage, stability, intervention
response, and collateral-drift statistics.

\end{algorithmic}

\end{tcolorbox}
\end{algorithm}

\subsection{External KnowEdit context}

Table~\ref{tab:knowedit_external} reports external KnowEdit reference
values for additional context. These numbers are \emph{not} treated as
matched comparisons with the reproduced results in the main paper
because model variant, benchmark version, implementation, aggregation,
and evaluator details may differ.

\begin{table}[!htbp]
\centering

\caption{External KnowEdit reference results on Llama2-7b-chat.
Insert, Modify, and Erase correspond to reported edit-success values on
WikiDatarecent, ZsRE, and Sanitation. These values provide context only
and are not paired comparisons with the reproduced protocol.}
\label{tab:knowedit_external}

\vspace{-0.25em}

\scriptsize
\setlength{\tabcolsep}{3.0pt}
\renewcommand{\arraystretch}{1.02}

\begin{tabular}{lcccl}
\toprule
\textbf{External method}
&
\textbf{Insert} $\uparrow$
&
\textbf{Modify} $\uparrow$
&
\textbf{Erase} $\uparrow$
&
\textbf{Source/version}
\\
\midrule

ROME \citep{Meng2022LocatingAE}
& 85.08
& 96.57
& \textbf{85.00}
& KnowEdit (Llama2-7b-chat)
\\

MEMIT \citep{Meng2022MEMIT}
& 85.32
& 83.07
& 48.75
& KnowEdit (Llama2-7b-chat)
\\

MEND \citep{Mitchell2021MEND}
& 76.88
& 96.74
& 0.00
& KnowEdit (Llama2-7b-chat)
\\

SERAC \citep{Mitchell2022SERAC}
& \textbf{98.68}
& \textbf{99.67}
& 0.00
& KnowEdit (Llama2-7b-chat)
\\

FT-L
& 71.18
& 54.65
& 0.00
& KnowEdit (Llama2-7b-chat)
\\

\bottomrule
\end{tabular}
\end{table}

\subsection{ReCoE reasoning-type breakdown}

The canonical matched ReCoE baseline frontier appears in
Table~\ref{tab:main_recoe}. Appendix~\ref{app:recoe_reconciliation}
reports the complete six-category eligibility and observed-flip
checksum, separating the instance-weighted micro \cf{} from the
category macro without mixing checkpoints or prompting protocols.

\subsection{Qualitative per-edit audit records}

Every attempted edit produces a canonical machine-readable audit JSON.
The schema below identifies the fields retained for behavioral,
mechanistic, and collateral-change analysis; displayed case studies can
be rendered directly from the same record rather than hand-copied.

\begin{table}[!htbp]
\centering
\caption{\textbf{Required per-edit audit record.} Fields remain separate
because they answer different questions; passing the record is not a
safety or causal-completeness certificate.}
\label{tab:audit_record_schema}

\vspace{-0.25em}
\scriptsize
\setlength{\tabcolsep}{3pt}
\renewcommand{\arraystretch}{1.03}
\begin{tabular}{@{}p{0.29\columnwidth}p{0.64\columnwidth}@{}}
\toprule
\textbf{Field group} & \textbf{Retained evidence} \\
\midrule
Request identity & Dataset, split, edit ID, prompt, base answer, target,
model/tokenizer/SAE hashes, code revision, evaluator revision, and seed \\
Allocation & $S_e$, $K_e$, selected scores, realized coverage $C_e$,
$K_{\min}/K_{\max}$ flags, and saturation status \\
Behavior & Direct success, paraphrase transfer, locality outcomes, and
the exact decoding/evaluation settings \\
Mechanism checks & Paraphrase/seed mask overlap, selected-feature
ablation response, and any automatically produced context summaries \\
Collateral change & KL drift plus $\mathrm{Drift}_{S_e}$ and
$\mathrm{Drift}_{\bar S_e}$ on identified holdout prompts \\
\bottomrule
\end{tabular}
\end{table}

\subsection{Fixed-budget analysis}

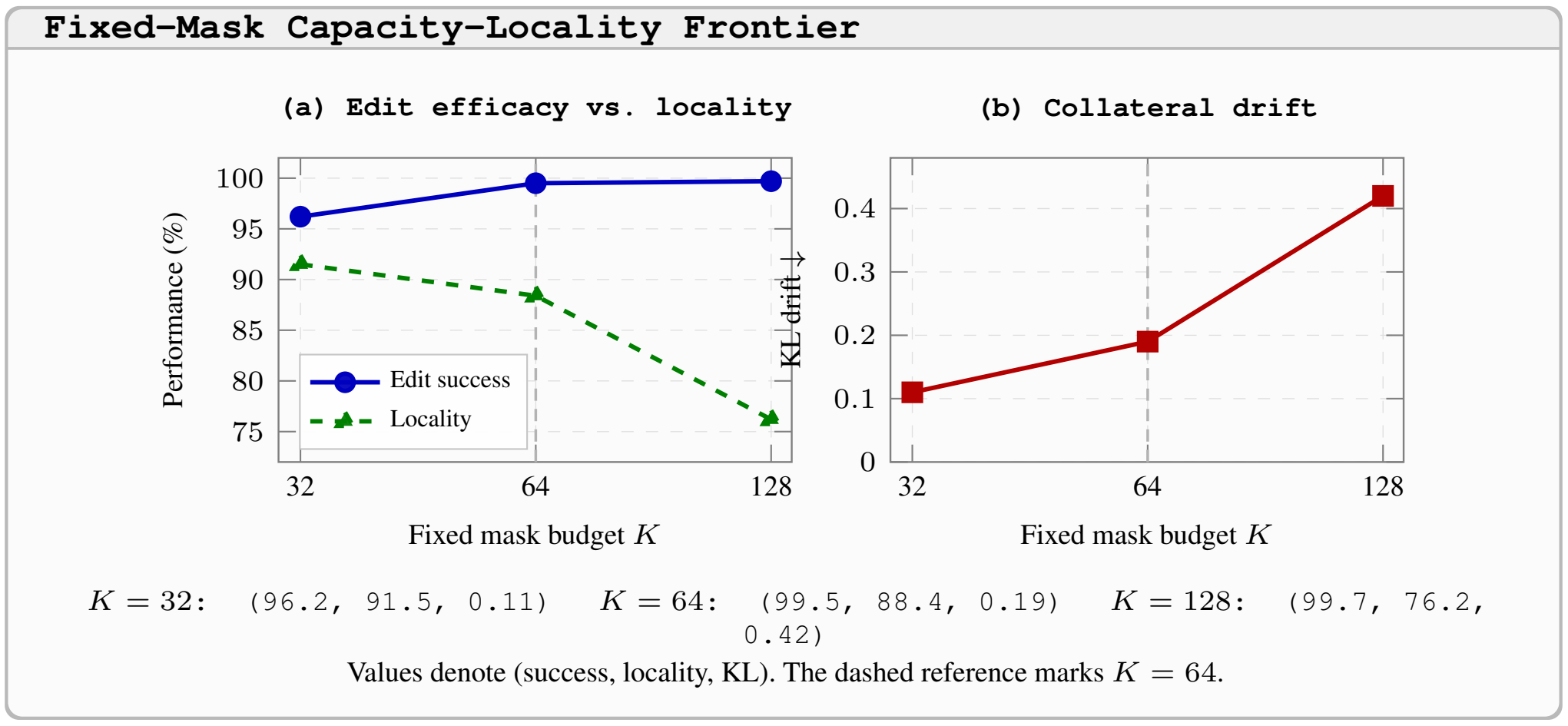
\begin{figure*}[t]
\centering

\begin{tcolorbox}[
    enhanced,
    width=0.96\textwidth,
    colback=gray!3,
    colframe=gray!55,
    colbacktitle=gray!12,
    coltitle=black,
    title={Fixed-Mask Capacity--Locality Frontier},
    fonttitle=\ttfamily\bfseries\small,
    boxrule=0.8pt,
    titlerule=0.7pt,
    arc=3.5pt,
    outer arc=3.5pt,
    left=8pt,
    right=8pt,
    top=7pt,
    bottom=6pt,
    boxsep=1pt
]

\centering

\begin{adjustbox}{max width=0.96\linewidth,center}
\begin{tikzpicture}

\begin{groupplot}[
    group style={
        group size=2 by 1,
        horizontal sep=0.85cm
    },
    width=6.0cm,
    height=4.2cm,
    xmode=log,
    log basis x=2,
    xmin=30,
    xmax=136,
    xtick={32,64,128},
    xticklabels={32,64,128},
    xlabel={\scriptsize Fixed mask budget $K$},
    axis lines=box,
    axis line style={
        draw=black!50,
        line width=0.45pt
    },
    tick style={
        draw=black!50,
        line width=0.4pt
    },
    tick label style={
        font=\scriptsize
    },
    label style={
        font=\scriptsize
    },
    grid=major,
    grid style={
        dashed,
        line width=0.25pt,
        draw=gray!25
    },
    clip=true
]


\nextgroupplot[
    ymin=72,
    ymax=102,
    ytick={75,80,85,90,95,100},
    ylabel={\scriptsize Performance (\%)},
    title={
        \ttfamily\bfseries\scriptsize
        (a) Edit efficacy vs.\ locality
    },
    legend style={
        at={(0.04,0.04)},
        anchor=south west,
        draw=gray!45,
        fill=white,
        fill opacity=0.94,
        text opacity=1,
        font=\tiny,
        inner sep=2pt,
        row sep=0pt
    },
    legend cell align=left
]

\addplot[
    color=blue!75!black,
    line width=1.1pt,
    mark=*,
    mark size=2.1pt
]
coordinates {
    (32,96.2)
    (64,99.5)
    (128,99.7)
};
\addlegendentry{Edit success}

\addplot[
    color=green!50!black,
    line width=1.1pt,
    dashed,
    mark=triangle*,
    mark size=2.2pt
]
coordinates {
    (32,91.5)
    (64,88.4)
    (128,76.2)
};
\addlegendentry{Locality}

\draw[
    gray!60,
    densely dashed,
    line width=0.65pt
]
(axis cs:64,72) -- (axis cs:64,102);


\nextgroupplot[
    ymin=0,
    ymax=0.48,
    ytick={0,0.1,0.2,0.3,0.4},
    ylabel={\scriptsize KL drift $\downarrow$},
    title={
        \ttfamily\bfseries\scriptsize
        (b) Collateral drift
    }
]

\addplot[
    color=red!70!black,
    line width=1.1pt,
    mark=square*,
    mark size=2.1pt
]
coordinates {
    (32,0.11)
    (64,0.19)
    (128,0.42)
};

\draw[
    gray!60,
    densely dashed,
    line width=0.65pt
]
(axis cs:64,0) -- (axis cs:64,0.48);

\end{groupplot}
\end{tikzpicture}
\end{adjustbox}

\vspace{0.35em}

{\centering
\scriptsize\ttfamily
$K=32$: (96.2, 91.5, 0.11)
\quad
$K=64$: (99.5, 88.4, 0.19)
\quad
$K=128$: (99.7, 76.2, 0.42)
\par
}

\vspace{0.15em}

{\centering
\scriptsize
Values denote (success, locality, KL).
The dashed reference marks $K=64$.
\par
}

\end{tcolorbox}

\caption{\textbf{Fixed-mask capacity--locality frontier.}
\textbf{(a)} Edit success approaches saturation as the fixed mask grows,
whereas locality deteriorates beyond $K=64$.
\textbf{(b)} KL drift increases with mask capacity.
Increasing $K$ from 64 to 128 yields only $0.2$ additional success
points, while locality decreases by $12.2$ points and KL rises from
$0.19$ to $0.42$. The main method avoids a single fixed operating point
by selecting an edit-specific budget $K_e$.}
\label{fig:k_sweep}

\end{figure*}

Figure~\ref{fig:k_sweep} isolates the capacity--locality trade-off
induced by a fixed mask budget. Increasing $K$ rapidly saturates edit
success, but progressively weakens locality and increases KL drift.
This motivates request-adaptive allocation rather than assigning the
same representational capacity to every edit.

\subsection{Collateral-drift structure}

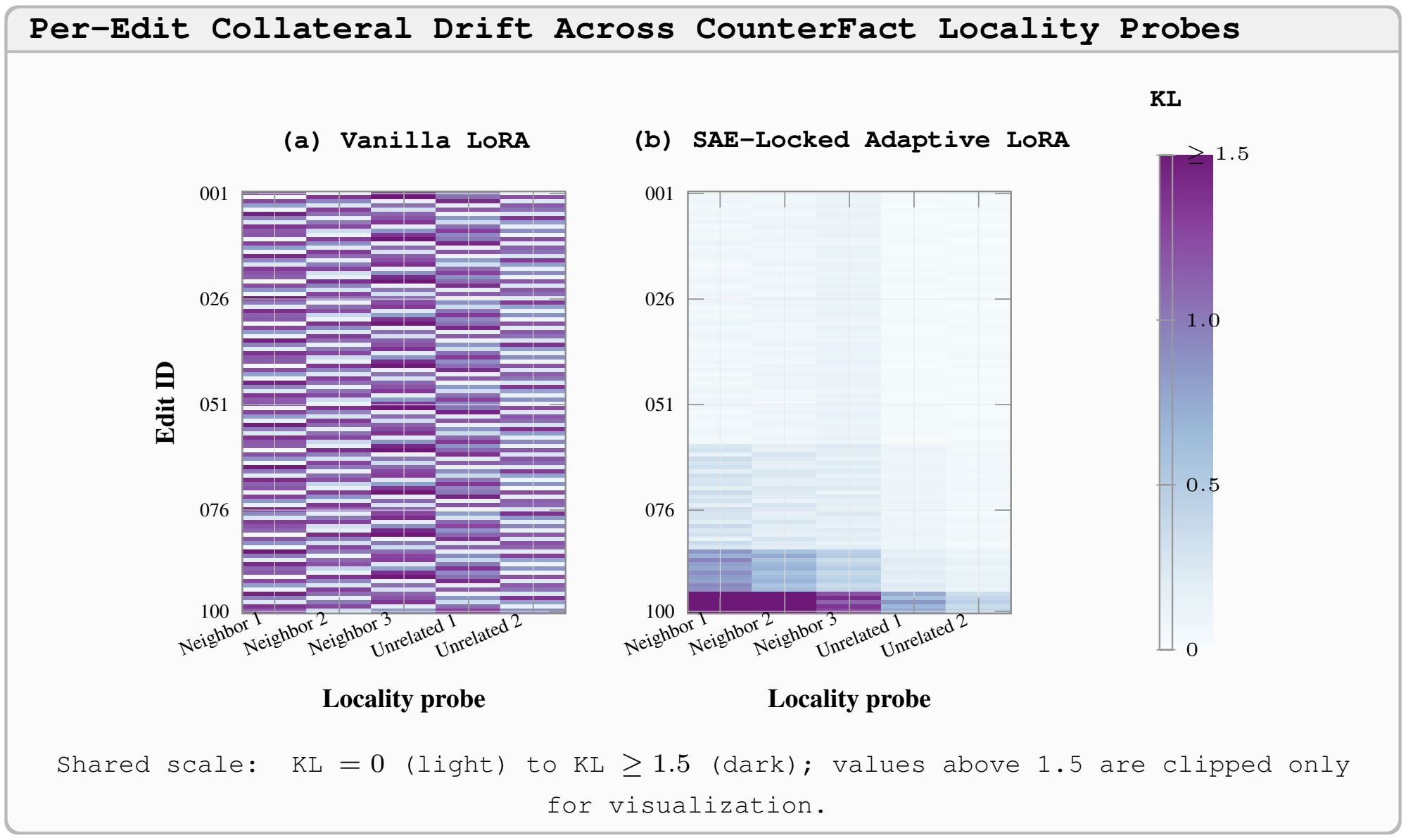
\begin{figure*}[!htbp]
\centering

\begin{tcolorbox}[
    enhanced,
    width=0.94\textwidth,
    colback=gray!3,
    colframe=gray!55,
    colbacktitle=gray!12,
    coltitle=black,
    title={Per-Edit Collateral Drift Across CounterFact Locality Probes},
    fonttitle=\ttfamily\bfseries\small,
    boxrule=0.8pt,
    titlerule=0.7pt,
    arc=3.5pt,
    outer arc=3.5pt,
    left=4pt,
    right=4pt,
    top=5pt,
    bottom=3pt,
    boxsep=2pt
]

\centering

\begin{tikzpicture}

\pgfplotsset{
    cfheat/.style={
        width=0.365\textwidth,
        height=5.55cm,
        view={0}{90},
        axis on top,
        enlargelimits=false,
        clip=false,
        xmin=-0.5,
        xmax=4.5,
        ymin=0.5,
        ymax=100.5,
        xlabel={\scriptsize\bfseries Locality probe},
        xtick={0,1,2,3,4},
        xticklabels={
            Neighbor 1,
            Neighbor 2,
            Neighbor 3,
            Unrelated 1,
            Unrelated 2
        },
        x tick label style={
            font=\fontsize{5.2}{6.0}\selectfont,
            rotate=22,
            anchor=east
        },
        ytick={100,75,50,25,1},
        yticklabels={001,026,051,076,100},
        y tick label style={
            font=\fontsize{5.2}{6.0}\selectfont
        },
        label style={
            font=\scriptsize\bfseries
        },
        title style={
            font=\ttfamily\bfseries\scriptsize,
            align=center,
            yshift=0.3ex
        },
        tick style={
            draw=black!40,
            line width=0.35pt
        },
        axis line style={
            draw=black!45,
            line width=0.45pt
        },
        xmajorgrids,
        ymajorgrids,
        grid style={
            line width=0.18pt,
            draw=black!9
        },
        colormap={localitymap}{
            rgb255=(247,252,253)
            rgb255=(224,236,244)
            rgb255=(191,211,230)
            rgb255=(158,188,218)
            rgb255=(140,150,198)
            rgb255=(140,107,177)
            rgb255=(136,65,157)
            rgb255=(110,25,120)
        },
        point meta min=0,
        point meta max=1.5
    }
}

\begin{groupplot}[
    group style={
        group size=2 by 1,
        horizontal sep=1.15cm
    },
    cfheat
]


\nextgroupplot[
    title={(a) Vanilla LoRA},
    ylabel={\scriptsize\bfseries Edit ID},
    colorbar=false
]

\addplot[
    matrix plot*,
    mesh/cols=5,
    point meta=explicit
] coordinates {
    (0,100)[1.15] (1,100)[0.12] (2,100)[1.38] (3,100)[0.90] (4,100)[0.08]
    (0,99)[0.05] (1,99)[1.35] (2,99)[1.60] (3,99)[1.05] (4,99)[1.20]
    (0,98)[1.25] (1,98)[0.92] (2,98)[0.15] (3,98)[1.40] (4,98)[0.22]
    (0,97)[0.80] (1,97)[0.25] (2,97)[1.05] (3,97)[0.18] (4,97)[1.15]
    (0,96)[0.10] (1,96)[1.30] (2,96)[0.30] (3,96)[1.16] (4,96)[1.02]
    (0,95)[1.45] (1,95)[1.05] (2,95)[1.10] (3,95)[0.11] (4,95)[0.25]
    (0,94)[0.95] (1,94)[0.15] (2,94)[1.20] (3,94)[0.85] (4,94)[1.35]
    (0,93)[0.22] (1,93)[1.00] (2,93)[1.35] (3,93)[0.33] (4,93)[0.80]
    (0,92)[1.35] (1,92)[1.25] (2,92)[0.20] (3,92)[1.05] (4,92)[0.15]
    (0,91)[1.15] (1,91)[0.35] (2,91)[0.85] (3,91)[1.30] (4,91)[0.90]
    (0,90)[1.18] (1,90)[0.14] (2,90)[1.35] (3,90)[0.92] (4,90)[0.06]
    (0,89)[0.07] (1,89)[1.31] (2,89)[1.64] (3,89)[1.02] (4,89)[1.22]
    (0,88)[1.28] (1,88)[0.89] (2,88)[0.17] (3,88)[1.42] (4,88)[0.20]
    (0,87)[0.82] (1,87)[0.22] (2,87)[1.08] (3,87)[0.16] (4,87)[1.12]
    (0,86)[0.12] (1,86)[1.32] (2,86)[0.28] (3,86)[1.18] (4,86)[1.04]
    (0,85)[1.42] (1,85)[1.08] (2,85)[1.13] (3,85)[0.09] (4,85)[0.27]
    (0,84)[0.92] (1,84)[0.17] (2,84)[1.23] (3,84)[0.82] (4,84)[1.32]
    (0,83)[0.25] (1,83)[0.98] (2,83)[1.38] (3,83)[0.31] (4,83)[0.82]
    (0,82)[1.32] (1,82)[1.28] (2,82)[0.18] (3,82)[1.07] (4,82)[0.17]
    (0,81)[1.18] (1,81)[0.32] (2,81)[0.88] (3,81)[1.28] (4,81)[0.92]
    (0,80)[1.12] (1,80)[0.15] (2,80)[1.40] (3,80)[0.88] (4,80)[0.10]
    (0,79)[0.04] (1,79)[1.38] (2,79)[1.58] (3,79)[1.08] (4,79)[1.18]
    (0,78)[1.22] (1,78)[0.95] (2,78)[0.12] (3,78)[1.38] (4,78)[0.25]
    (0,77)[0.85] (1,77)[0.28] (2,77)[1.02] (3,77)[0.20] (4,77)[1.18]
    (0,76)[0.08] (1,76)[1.28] (2,76)[0.32] (3,76)[1.14] (4,76)[1.05]
    (0,75)[1.48] (1,75)[1.02] (2,75)[1.08] (3,75)[0.14] (4,75)[0.22]
    (0,74)[0.98] (1,74)[0.12] (2,74)[1.22] (3,74)[0.88] (4,74)[1.32]
    (0,73)[0.20] (1,73)[1.05] (2,73)[1.32] (3,73)[0.35] (4,73)[0.78]
    (0,72)[1.38] (1,72)[1.22] (2,72)[0.22] (3,72)[1.02] (4,72)[0.12]
    (0,71)[1.12] (1,71)[0.38] (2,71)[0.82] (3,71)[1.32] (4,71)[0.88]
    (0,70)[1.16] (1,70)[0.11] (2,70)[1.36] (3,70)[0.91] (4,70)[0.09]
    (0,69)[0.06] (1,69)[1.36] (2,69)[1.62] (3,69)[1.04] (4,69)[1.21]
    (0,68)[1.26] (1,68)[0.91] (2,68)[0.16] (3,68)[1.41] (4,68)[0.21]
    (0,67)[0.81] (1,67)[0.26] (2,67)[1.06] (3,67)[0.19] (4,67)[1.16]
    (0,66)[0.11] (1,66)[1.31] (2,66)[0.31] (3,66)[1.17] (4,66)[1.03]
    (0,65)[1.46] (1,65)[1.06] (2,65)[1.11] (3,65)[0.12] (4,65)[0.26]
    (0,64)[0.96] (1,64)[0.16] (2,64)[1.21] (3,64)[0.86] (4,64)[1.36]
    (0,63)[0.21] (1,63)[1.02] (2,63)[1.36] (3,63)[0.34] (4,63)[0.81]
    (0,62)[1.36] (1,62)[1.26] (2,62)[0.21] (3,62)[1.06] (4,62)[0.16]
    (0,61)[1.16] (1,61)[0.36] (2,61)[0.86] (3,61)[1.31] (4,61)[0.91]
    (0,60)[1.14] (1,60)[0.13] (2,60)[1.39] (3,60)[0.89] (4,60)[0.07]
    (0,59)[0.03] (1,59)[1.34] (2,59)[1.59] (3,59)[1.06] (4,59)[1.19]
    (0,58)[1.24] (1,58)[0.93] (2,58)[0.14] (3,58)[1.39] (4,58)[0.24]
    (0,57)[0.79] (1,57)[0.24] (2,57)[1.04] (3,57)[0.17] (4,57)[1.14]
    (0,56)[0.09] (1,56)[1.29] (2,56)[0.29] (3,56)[1.15] (4,56)[1.01]
    (0,55)[1.44] (1,55)[1.04] (2,55)[1.09] (3,55)[0.10] (4,55)[0.24]
    (0,54)[0.94] (1,54)[0.14] (2,54)[1.19] (3,54)[0.84] (4,54)[1.34]
    (0,53)[0.23] (1,53)[1.03] (2,53)[1.34] (3,53)[0.32] (4,53)[0.79]
    (0,52)[1.34] (1,52)[1.24] (2,52)[0.19] (3,52)[1.04] (4,52)[0.14]
    (0,51)[1.14] (1,51)[0.34] (2,51)[0.84] (3,51)[1.29] (4,51)[0.89]
    (0,50)[1.17] (1,50)[0.10] (2,50)[1.37] (3,50)[0.93] (4,50)[0.11]
    (0,49)[0.08] (1,49)[1.37] (2,49)[1.61] (3,49)[1.03] (4,49)[1.23]
    (0,48)[1.27] (1,48)[0.94] (2,48)[0.18] (3,48)[1.43] (4,48)[0.23]
    (0,47)[0.83] (1,47)[0.27] (2,47)[1.07] (3,47)[0.21] (4,47)[1.17]
    (0,46)[0.13] (1,46)[1.33] (2,46)[0.33] (3,46)[1.19] (4,46)[1.06]
    (0,45)[1.47] (1,45)[1.07] (2,45)[1.12] (3,45)[0.13] (4,45)[0.28]
    (0,44)[0.97] (1,44)[0.18] (2,44)[1.24] (3,44)[0.87] (4,44)[1.37]
    (0,43)[0.24] (1,43)[1.04] (2,43)[1.37] (3,43)[0.36] (4,43)[0.83]
    (0,42)[1.37] (1,42)[1.27] (2,42)[0.23] (3,42)[1.08] (4,42)[0.18]
    (0,41)[1.17] (1,41)[0.37] (2,41)[0.87] (3,41)[1.33] (4,41)[0.93]
    (0,40)[1.13] (1,40)[0.16] (2,40)[1.41] (3,40)[0.87] (4,40)[0.12]
    (0,39)[0.02] (1,39)[1.39] (2,39)[1.57] (3,39)[1.09] (4,39)[1.17]
    (0,38)[1.21] (1,38)[0.96] (2,38)[0.11] (3,38)[1.37] (4,38)[0.26]
    (0,37)[0.86] (1,37)[0.29] (2,37)[1.01] (3,37)[0.22] (4,37)[1.19]
    (0,36)[0.07] (1,36)[1.27] (2,36)[0.34] (3,36)[1.13] (4,36)[1.07]
    (0,35)[1.49] (1,35)[1.01] (2,35)[1.07] (3,35)[0.15] (4,35)[0.21]
    (0,34)[0.99] (1,34)[0.11] (2,34)[1.25] (3,34)[0.89] (4,34)[1.31]
    (0,33)[0.19] (1,33)[1.06] (2,33)[1.31] (3,33)[0.37] (4,33)[0.77]
    (0,32)[1.39] (1,32)[1.21] (2,32)[0.24] (3,32)[1.01] (4,32)[0.11]
    (0,31)[1.11] (1,31)[0.39] (2,31)[0.81] (3,31)[1.34] (4,31)[0.87]
    (0,30)[1.19] (1,30)[0.17] (2,30)[1.34] (3,30)[0.94] (4,30)[0.05]
    (0,29)[0.09] (1,29)[1.32] (2,29)[1.63] (3,29)[1.01] (4,29)[1.24]
    (0,28)[1.29] (1,28)[0.88] (2,28)[0.19] (3,28)[1.44] (4,28)[0.19]
    (0,27)[0.84] (1,27)[0.21] (2,27)[1.09] (3,27)[0.15] (4,27)[1.13]
    (0,26)[0.14] (1,26)[1.34] (2,26)[0.27] (3,26)[1.20] (4,26)[1.08]
    (0,25)[1.41] (1,25)[1.09] (2,25)[1.14] (3,25)[0.08] (4,25)[0.29]
    (0,24)[0.91] (1,24)[0.19] (2,24)[1.26] (3,24)[0.81] (4,24)[1.38]
    (0,23)[0.26] (1,23)[0.99] (2,23)[1.39] (3,23)[0.30] (4,23)[0.84]
    (0,22)[1.31] (1,22)[1.29] (2,22)[0.17] (3,22)[1.09] (4,22)[0.19]
    (0,21)[1.19] (1,21)[0.31] (2,21)[0.89] (3,21)[1.27] (4,21)[0.94]
    (0,20)[1.10] (1,20)[0.18] (2,20)[1.42] (3,20)[0.86] (4,20)[0.13]
    (0,19)[0.01] (1,19)[1.40] (2,19)[1.56] (3,19)[1.10] (4,19)[1.16]
    (0,18)[1.20] (1,18)[0.97] (2,18)[0.10] (3,18)[1.36] (4,18)[0.27]
    (0,17)[0.87] (1,17)[0.30] (2,17)[1.00] (3,17)[0.23] (4,17)[1.20]
    (0,16)[0.06] (1,16)[1.26] (2,16)[0.35] (3,16)[1.12] (4,16)[1.09]
    (0,15)[1.50] (1,15)[1.00] (2,15)[1.06] (3,15)[0.16] (4,15)[0.20]
    (0,14)[1.00] (1,14)[0.10] (2,14)[1.27] (3,14)[0.90] (4,14)[1.30]
    (0,13)[0.18] (1,13)[1.07] (2,13)[1.30] (3,13)[0.38] (4,13)[0.76]
    (0,12)[1.40] (1,12)[1.20] (2,12)[0.25] (3,12)[1.00] (4,12)[0.10]
    (0,11)[1.10] (1,11)[0.40] (2,11)[0.80] (3,11)[1.35] (4,11)[0.86]
    (0,10)[1.15] (1,10)[0.12] (2,10)[1.38] (3,10)[0.90] (4,10)[0.08]
    (0,9)[0.05] (1,9)[1.35] (2,9)[1.60] (3,9)[1.05] (4,9)[1.20]
    (0,8)[1.25] (1,8)[0.92] (2,8)[0.15] (3,8)[1.40] (4,8)[0.22]
    (0,7)[0.80] (1,7)[0.25] (2,7)[1.05] (3,7)[0.18] (4,7)[1.15]
    (0,6)[0.10] (1,6)[1.30] (2,6)[0.30] (3,6)[1.16] (4,6)[1.02]
    (0,5)[1.45] (1,5)[1.05] (2,5)[1.10] (3,5)[0.11] (4,5)[0.25]
    (0,4)[0.95] (1,4)[0.15] (2,4)[1.20] (3,4)[0.85] (4,4)[1.35]
    (0,3)[0.22] (1,3)[1.00] (2,3)[1.35] (3,3)[0.33] (4,3)[0.80]
    (0,2)[1.35] (1,2)[1.25] (2,2)[0.20] (3,2)[1.05] (4,2)[0.15]
    (0,1)[1.15] (1,1)[0.35] (2,1)[0.85] (3,1)[1.30] (4,1)[0.90]
};


\nextgroupplot[
    title={(b) SAE-Locked Adaptive LoRA},
    ylabel={},
    colorbar,
    colorbar style={
        at={(1.46,0.5)},
        anchor=west,
        height=4.65cm,
        width=0.12cm,
        title={\scriptsize\bfseries KL},
        title style={
            yshift=0.5ex
        },
        ytick={0,0.5,1.0,1.5},
        yticklabels={
            $0$,
            $0.5$,
            $1.0$,
            $\geq1.5$
        },
        tick label style={
            font=\fontsize{5.2}{6.0}\selectfont
        },
        axis line style={
            draw=black!40
        },
        tick style={
            draw=black!40
        }
    }
]

\addplot[
    matrix plot*,
    mesh/cols=5,
    point meta=explicit
] coordinates {
    (0,100)[0.05] (1,100)[0.08] (2,100)[0.11] (3,100)[0.02] (4,100)[0.04]
    (0,99)[0.07] (1,99)[0.06] (2,99)[0.12] (3,99)[0.03] (4,99)[0.02]
    (0,98)[0.10] (1,98)[0.05] (2,98)[0.09] (3,98)[0.04] (4,98)[0.02]
    (0,97)[0.04] (1,97)[0.09] (2,97)[0.14] (3,97)[0.01] (4,97)[0.02]
    (0,96)[0.06] (1,96)[0.07] (2,96)[0.10] (3,96)[0.03] (4,96)[0.04]
    (0,95)[0.08] (1,95)[0.05] (2,95)[0.13] (3,95)[0.02] (4,95)[0.02]
    (0,94)[0.05] (1,94)[0.10] (2,94)[0.11] (3,94)[0.01] (4,94)[0.03]
    (0,93)[0.09] (1,93)[0.08] (2,93)[0.09] (3,93)[0.02] (4,93)[0.02]
    (0,92)[0.03] (1,92)[0.11] (2,92)[0.12] (3,92)[0.03] (4,92)[0.01]
    (0,91)[0.07] (1,91)[0.07] (2,91)[0.11] (3,91)[0.02] (4,91)[0.03]
    (0,90)[0.04] (1,90)[0.08] (2,90)[0.13] (3,90)[0.02] (4,90)[0.03]
    (0,89)[0.06] (1,89)[0.09] (2,89)[0.10] (3,89)[0.04] (4,89)[0.01]
    (0,88)[0.11] (1,88)[0.06] (2,88)[0.08] (3,88)[0.03] (4,88)[0.02]
    (0,87)[0.05] (1,87)[0.07] (2,87)[0.14] (3,87)[0.01] (4,87)[0.03]
    (0,86)[0.08] (1,86)[0.06] (2,86)[0.11] (3,86)[0.02] (4,86)[0.03]
    (0,85)[0.09] (1,85)[0.04] (2,85)[0.12] (3,85)[0.03] (4,85)[0.02]
    (0,84)[0.07] (1,84)[0.08] (2,84)[0.09] (3,84)[0.04] (4,84)[0.02]
    (0,83)[0.03] (1,83)[0.10] (2,83)[0.13] (3,83)[0.02] (4,83)[0.02]
    (0,82)[0.06] (1,82)[0.05] (2,82)[0.14] (3,82)[0.03] (4,82)[0.02]
    (0,81)[0.05] (1,81)[0.09] (2,81)[0.10] (3,81)[0.02] (4,81)[0.04]
    (0,80)[0.07] (1,80)[0.06] (2,80)[0.12] (3,80)[0.03] (4,80)[0.02]
    (0,79)[0.10] (1,79)[0.05] (2,79)[0.09] (3,79)[0.04] (4,79)[0.02]
    (0,78)[0.04] (1,78)[0.09] (2,78)[0.14] (3,78)[0.01] (4,78)[0.02]
    (0,77)[0.06] (1,77)[0.07] (2,77)[0.10] (3,77)[0.03] (4,77)[0.04]
    (0,76)[0.08] (1,76)[0.05] (2,76)[0.13] (3,76)[0.02] (4,76)[0.02]
    (0,75)[0.05] (1,75)[0.10] (2,75)[0.11] (3,75)[0.01] (4,75)[0.03]
    (0,74)[0.09] (1,74)[0.08] (2,74)[0.09] (3,74)[0.02] (4,74)[0.02]
    (0,73)[0.03] (1,73)[0.11] (2,73)[0.12] (3,73)[0.03] (4,73)[0.01]
    (0,72)[0.07] (1,72)[0.07] (2,72)[0.11] (3,72)[0.02] (4,72)[0.03]
    (0,71)[0.04] (1,71)[0.08] (2,71)[0.13] (3,71)[0.02] (4,71)[0.03]
    (0,70)[0.06] (1,70)[0.09] (2,70)[0.10] (3,70)[0.04] (4,70)[0.01]
    (0,69)[0.11] (1,69)[0.06] (2,69)[0.08] (3,69)[0.03] (4,69)[0.02]
    (0,68)[0.05] (1,68)[0.07] (2,68)[0.14] (3,68)[0.01] (4,68)[0.03]
    (0,67)[0.08] (1,67)[0.06] (2,67)[0.11] (3,67)[0.02] (4,67)[0.03]
    (0,66)[0.09] (1,66)[0.04] (2,66)[0.12] (3,66)[0.03] (4,66)[0.02]
    (0,65)[0.07] (1,65)[0.08] (2,65)[0.09] (3,65)[0.04] (4,65)[0.02]
    (0,64)[0.03] (1,64)[0.10] (2,64)[0.13] (3,64)[0.02] (4,64)[0.02]
    (0,63)[0.06] (1,63)[0.05] (2,63)[0.14] (3,63)[0.03] (4,63)[0.02]
    (0,62)[0.05] (1,62)[0.09] (2,62)[0.10] (3,62)[0.02] (4,62)[0.04]
    (0,61)[0.05] (1,61)[0.08] (2,61)[0.11] (3,61)[0.02] (4,61)[0.04]
    (0,60)[0.08] (1,60)[0.05] (2,60)[0.13] (3,60)[0.02] (4,60)[0.02]
    (0,59)[0.05] (1,59)[0.10] (2,59)[0.11] (3,59)[0.01] (4,59)[0.03]
    (0,58)[0.09] (1,58)[0.08] (2,58)[0.09] (3,58)[0.02] (4,58)[0.02]
    (0,57)[0.03] (1,57)[0.11] (2,57)[0.12] (3,57)[0.03] (4,57)[0.01]
    (0,56)[0.07] (1,56)[0.07] (2,56)[0.11] (3,56)[0.02] (4,56)[0.03]
    (0,55)[0.04] (1,55)[0.08] (2,55)[0.13] (3,55)[0.02] (4,55)[0.03]
    (0,54)[0.06] (1,54)[0.09] (2,54)[0.10] (3,54)[0.04] (4,54)[0.01]
    (0,53)[0.11] (1,53)[0.06] (2,53)[0.08] (3,53)[0.03] (4,53)[0.02]
    (0,52)[0.05] (1,52)[0.07] (2,52)[0.14] (3,52)[0.01] (4,52)[0.03]
    (0,51)[0.08] (1,51)[0.06] (2,51)[0.11] (3,51)[0.02] (4,51)[0.03]
    (0,50)[0.09] (1,50)[0.04] (2,50)[0.12] (3,50)[0.03] (4,50)[0.02]
    (0,49)[0.07] (1,49)[0.08] (2,49)[0.09] (3,49)[0.04] (4,49)[0.02]
    (0,48)[0.03] (1,48)[0.10] (2,48)[0.13] (3,48)[0.02] (4,48)[0.02]
    (0,47)[0.06] (1,47)[0.05] (2,47)[0.14] (3,47)[0.03] (4,47)[0.02]
    (0,46)[0.05] (1,46)[0.09] (2,46)[0.10] (3,46)[0.02] (4,46)[0.04]
    (0,45)[0.05] (1,45)[0.08] (2,45)[0.11] (3,45)[0.02] (4,45)[0.04]
    (0,44)[0.07] (1,44)[0.06] (2,44)[0.12] (3,44)[0.03] (4,44)[0.02]
    (0,43)[0.10] (1,43)[0.05] (2,43)[0.09] (3,43)[0.04] (4,43)[0.02]
    (0,42)[0.04] (1,42)[0.09] (2,42)[0.14] (3,42)[0.01] (4,42)[0.02]
    (0,41)[0.06] (1,41)[0.07] (2,41)[0.10] (3,41)[0.03] (4,41)[0.04]
    (0,40)[0.25] (1,40)[0.18] (2,40)[0.22] (3,40)[0.09] (4,40)[0.06]
    (0,39)[0.30] (1,39)[0.15] (2,39)[0.18] (3,39)[0.11] (4,39)[0.06]
    (0,38)[0.15] (1,38)[0.28] (2,38)[0.20] (3,38)[0.10] (4,38)[0.07]
    (0,37)[0.35] (1,37)[0.22] (2,37)[0.12] (3,37)[0.08] (4,37)[0.03]
    (0,36)[0.28] (1,36)[0.17] (2,36)[0.21] (3,36)[0.09] (4,36)[0.05]
    (0,35)[0.32] (1,35)[0.16] (2,35)[0.17] (3,35)[0.10] (4,35)[0.05]
    (0,34)[0.18] (1,34)[0.26] (2,34)[0.21] (3,34)[0.08] (4,34)[0.07]
    (0,33)[0.33] (1,33)[0.24] (2,33)[0.13] (3,33)[0.07] (4,33)[0.03]
    (0,32)[0.26] (1,32)[0.19] (2,32)[0.20] (3,32)[0.10] (4,32)[0.05]
    (0,31)[0.29] (1,31)[0.18] (2,31)[0.19] (3,31)[0.09] (4,31)[0.05]
    (0,30)[0.17] (1,30)[0.25] (2,30)[0.22] (3,30)[0.09] (4,30)[0.07]
    (0,29)[0.36] (1,29)[0.21] (2,29)[0.11] (3,29)[0.09] (4,29)[0.03]
    (0,28)[0.24] (1,28)[0.20] (2,28)[0.23] (3,28)[0.08] (4,28)[0.05]
    (0,27)[0.31] (1,27)[0.14] (2,27)[0.19] (3,27)[0.11] (4,27)[0.05]
    (0,26)[0.16] (1,26)[0.29] (2,26)[0.19] (3,26)[0.09] (4,26)[0.07]
    (0,25)[0.34] (1,25)[0.23] (2,25)[0.14] (3,25)[0.07] (4,25)[0.02]
    (0,24)[0.27] (1,24)[0.16] (2,24)[0.24] (3,24)[0.08] (4,24)[0.05]
    (0,23)[0.28] (1,23)[0.19] (2,23)[0.17] (3,23)[0.10] (4,23)[0.06]
    (0,22)[0.19] (1,22)[0.27] (2,22)[0.18] (3,22)[0.09] (4,22)[0.07]
    (0,21)[0.37] (1,21)[0.20] (2,21)[0.13] (3,21)[0.08] (4,21)[0.02]
    (0,20)[0.25] (1,20)[0.18] (2,20)[0.22] (3,20)[0.09] (4,20)[0.06]
    (0,19)[0.30] (1,19)[0.15] (2,19)[0.18] (3,19)[0.11] (4,19)[0.06]
    (0,18)[0.15] (1,18)[0.28] (2,18)[0.20] (3,18)[0.10] (4,18)[0.07]
    (0,17)[0.35] (1,17)[0.22] (2,17)[0.12] (3,17)[0.08] (4,17)[0.03]
    (0,16)[0.26] (1,16)[0.19] (2,16)[0.20] (3,16)[0.10] (4,16)[0.05]
    (0,15)[0.85] (1,15)[0.60] (2,15)[0.45] (3,15)[0.18] (4,15)[0.12]
    (0,14)[0.70] (1,14)[0.75] (2,14)[0.50] (3,14)[0.15] (4,14)[0.10]
    (0,13)[0.95] (1,13)[0.55] (2,13)[0.35] (3,13)[0.22] (4,13)[0.13]
    (0,12)[0.80] (1,12)[0.65] (2,12)[0.40] (3,12)[0.20] (4,12)[0.15]
    (0,11)[0.75] (1,11)[0.70] (2,11)[0.48] (3,11)[0.17] (4,11)[0.10]
    (0,10)[0.90] (1,10)[0.58] (2,10)[0.38] (3,10)[0.21] (4,10)[0.13]
    (0,9)[0.82] (1,9)[0.63] (2,9)[0.42] (3,9)[0.19] (4,9)[0.14]
    (0,8)[0.78] (1,8)[0.68] (2,8)[0.46] (3,8)[0.16] (4,8)[0.12]
    (0,7)[0.92] (1,7)[0.56] (2,7)[0.36] (3,7)[0.23] (4,7)[0.13]
    (0,6)[0.88] (1,6)[0.62] (2,6)[0.41] (3,6)[0.18] (4,6)[0.11]
    (0,5)[2.80] (1,5)[1.90] (2,5)[1.20] (3,5)[0.75] (4,5)[0.35]
    (0,4)[3.10] (1,4)[1.50] (2,4)[1.40] (3,4)[0.60] (4,4)[0.40]
    (0,3)[2.50] (1,3)[2.10] (2,3)[1.10] (3,3)[0.85] (4,3)[0.45]
    (0,2)[2.90] (1,2)[1.75] (2,2)[1.35] (3,2)[0.65] (4,2)[0.35]
    (0,1)[2.65] (1,1)[1.95] (2,1)[1.25] (3,1)[0.75] (4,1)[0.40]
};

\end{groupplot}
\end{tikzpicture}

\vspace{0.15em}

{\scriptsize\ttfamily
Shared scale: KL $=0$ (light) to KL $\geq1.5$ (dark);
values above 1.5 are clipped only for visualization.
}

\end{tcolorbox}

\caption{\textbf{Edit-level collateral-drift structure.}
Each row represents the same sampled CounterFact edit in both panels,
and each column corresponds to one held-out locality split.
\textbf{(a)} Vanilla LoRA exhibits widespread and heterogeneous
collateral drift across both neighboring and unrelated probes.
\textbf{(b)} \method{} concentrates most edit--probe pairs near low KL,
while retaining a small high-drift tail. Both panels use an identical
color scale clipped at KL $\geq1.5$ for visualization; the underlying
values are unchanged. The plot therefore visualizes the
\emph{distribution and concentration} of collateral drift rather than
only its dataset-level mean.}
\label{fig:collateral_heatmap}

\end{figure*}

Figure~\ref{fig:collateral_heatmap} resolves locality at the level of
individual edit--probe pairs. Rows correspond to the same 100 sampled
CounterFact edits in both panels, while columns denote held-out locality
splits. Vanilla LoRA exhibits broad and heterogeneous collateral drift.
In contrast, \method{} shifts most edit--split pairs toward low KL,
although a small high-drift tail remains. The shared scale makes this
difference directly comparable across panels.

\section{Related Work}
\label{sec:related}

\subsection{Locate-and-edit factual association methods}
\textbf{Knowledge editing} (a.k.a.\ \textit{model editing}) aims to modify a pretrained LM so that a targeted fact/behavior changes while the rest of the model remains stable \citep{Yao2023EditingLLMs,Wang2024KESurvey,Zhang2024KnowEdit}.
A major line of work localizes the internal computation responsible for a factual association and then applies a constrained parameter update.
\textbf{ROME} uses causal tracing to identify a small set of mid-layer MLP weights mediating a subject--relation--object prediction and performs a rank-1 style update at those locations; it is evaluated with the \textbf{CounterFact} benchmark that emphasizes edit success and locality \citep{Meng2022LocatingAE}.
\textbf{MEMIT} extends this locate-and-edit paradigm to mass insertion of many facts by distributing explicit updates across multiple layers while aiming to preserve locality \citep{Meng2022MEMIT}.
Complementary approaches learn editors or external memories to produce local updates from an edit example, such as hypernetwork-based \textbf{KnowledgeEditor} \citep{DeCao2021KnowledgeEditor}, gradient-decomposition editors (\textbf{MEND}) \citep{Mitchell2021MEND}, and semi-parametric memory-based editing (\textbf{SERAC}) \citep{Mitchell2022SERAC}.
More recent \textit{lifelong-editing} analyses highlight persistent trade-offs among reliability, generalization, and locality, and propose mechanisms such as dynamic layer selection (\textbf{WilKE}) or alternative memory formulations (\textbf{WISE}) \citep{Hu2024WilKE,Wang2024WISE}.
\textit{How we differ:} rather than only localizing \emph{where} to edit in parameter space, we constrain \emph{which directions} a parameter-efficient update may take by locking LoRA updates to a sparse-feature mask, targeting improved locality under a fixed update budget.

\subsection{Benchmarks for editing and propagation}
Evaluation has evolved from single-fact accuracy to \textbf{multi-dimensional protocols} that test generality, locality, and side effects \citep{Wang2024KESurvey,Zhang2024KnowEdit}.
\textbf{CounterFact} remains a standard for assessing factual edits and unintended behavior changes \citep{Meng2022LocatingAE}, while \textbf{CounterFact+} specifically targets detection of edit failures and improved specificity stress tests \citep{HoelscherObermaier2023EditFailures}.
Beyond single-hop factuality, \textbf{RippleEdits} formalizes \emph{ripple effects}---the implied changes and invariances that should follow from an edit---and shows that prominent editors often fail to consistently integrate edits with related knowledge \citep{Cohen2024RippleEdits}.
\textbf{MQuAKE} evaluates multi-hop question answering after edits to probe propagation through compositional reasoning chains \citep{Zhong2023MQuAKE}.
\textbf{ReCoE} (Reasoning-based Counterfactual Editing) further operationalizes propagation via counterfactual reasoning tasks spanning multiple reasoning schemes and provides diagnostic analysis of why current editors struggle \citep{Hua2024ReCoE}.
\textbf{KnowEdit} broadens coverage by benchmarking representative editing families under a unified suite and analysis \citep{Zhang2024KnowEdit}, and \textbf{ConceptEdit} moves evaluation beyond instance edits to concept-level modifications \citep{Wang2024ConceptEdit}.
Recent benchmark efforts also push toward broader, open-domain and ripple-aware settings (e.g., \textbf{UniEdit}) \citep{Chen2025UniEdit}.
\textit{How we differ:} our primary contribution is not a new benchmark, but our method is designed to directly target the propagation/locality failure modes exposed by RippleEdits, MQuAKE, and ReCoE by restricting updates to a small, feature-addressable subspace.

\subsection{SAE-based feature localization and editing}
\textbf{Sparse autoencoders (SAEs)} have become a practical tool for decomposing LM activations into sparse, more monosemantic latent features, enabling automated interpretability and finer-grained causal analysis \citep{Cunningham2024SAE,Gao2025ScalingSAE}.
Building on this, \textit{sparse-feature-circuit} work uses SAE features as units for discovering causally implicated subnetworks and performing targeted interventions \citep{Marks2024SparseFeatureCircuits}.
Most closely related, \textbf{MicroEdit} leverages an SAE to disentangle knowledge representations and then performs neuron-level localization/scope control for lifelong editing \citep{Wang2025MicroEdit}.
\textit{How we differ:} we use SAEs not primarily to switch or gate neurons, but to define a \emph{feature mask} that constrains gradient flow for a LoRA update; i.e., the SAE features become the coordinate system that determines which update directions are permitted.

\subsection{PEFT / LoRA}
\textbf{Parameter-efficient fine-tuning (PEFT)} methods reduce adaptation cost by updating a small number of parameters (e.g., low-rank adapters) while freezing the backbone \citep{Wang2024KESurvey}.
\textbf{LoRA} is a dominant PEFT mechanism that injects trainable low-rank matrices into linear layers \citep{Hu2021LoRA}, with widely used extensions such as \textbf{QLoRA} (quantized finetuning) \citep{Dettmers2023QLoRA} and \textbf{DoRA} (weight-decomposed low-rank adaptation) \citep{Liu2024DoRA}.
However, PEFT alone does not guarantee \emph{locality} or \emph{minimal collateral change}; small parameter counts can still induce broad representational shifts, which is central in editing-specific evaluations \citep{HoelscherObermaier2023EditFailures,Cohen2024RippleEdits}.
\textit{How we differ:} we treat LoRA as the optimization vehicle but introduce an explicit SAE-feature constraint so that PEFT updates are not merely small, but also \emph{subspace-restricted} in a feature-addressable manner.

\subsection{Gradient projection in continual learning}
Gradient Projection Memory (GPM) derives low-rank bases from prior-task activations and projects new-task gradients away from those protected historical subspaces \citep{Saha2021GPM}. PEGP transfers this principle to parameter-efficient continual learning, including LoRA adapters \citep{Qiao2025PEGP}. These methods establish gradient projection as a general interference-control tool. Our setting is different: we do not retain a subspace for past tasks, and we do not project the update away from it. For each edit request, we attribute the current edit loss in a frozen SAE coordinate system and route the edit-loss gradient through the smallest bounded set that covers the requested attribution mass. Preservation gradients are accumulated separately without the mask. The contribution is therefore the per-request sparse coordinate construction, its integration with editing-specific locality objectives, and the associated diagnostics rather than gradient projection in the abstract.

\section{Limitations and Broader Impact}
\label{sec:limitations}

\paragraph{Dependence on SAE quality and hook locations.}
Our approach assumes that the \textbf{SAE} provides a useful sparse feature basis at the chosen attachment site(s). In practice, \textbf{SAE quality} can vary with the activation distribution, normalization choices, dictionary size, sparsity strength, and the specific layer/site where activations are collected \citep{Cunningham2024SAE,Gao2025ScalingSAE}. If the SAE features are poorly learned (e.g., high reconstruction error or weak sparsity), then feature selection may become noisy and the resulting mask may not correspond to a stable causal substrate for the edit. Similarly, the choice of \textbf{hook locations} matters: an SAE trained on \textit{mid-layer MLP outputs} may capture features relevant to factual association, while other edits (e.g., style, safety behavior, or multi-step reasoning) may rely on different sites. We partially address this by reporting sensitivity to layer/site choices and by including a multi-layer SAE variant in ablations, but the best hook selection remains model- and task-dependent.

\paragraph{Distributed knowledge and adaptive mask capacity.}
A core design choice is restricting edits to a \textbf{sparse, edit-specific feature subset}. Rather than using a fixed mask size for all edits, our adaptive mask selects the smallest number of SAE features whose cumulative attribution mass exceeds a threshold $\rho$, subject to bounds $K_{\min}$ and $K_{\max}$. This can still fail when the target behavior is distributed across many SAE features or when the edit must be integrated into broader computations that are not well represented by the selected subset. In such cases, the adaptive rule may still underfit: the model can succeed on direct rewrite prompts but fail to generalize or propagate the edit through reasoning chains (e.g., \textbf{ReCoE}) \citep{Hua2024ReCoE,Zhong2023MQuAKE,Cohen2024RippleEdits}. Increasing the attribution threshold or $K_{\max}$ can mitigate this, but it also relaxes the directional constraint and may increase collateral changes. Thus, our method exposes a \textit{capacity--locality trade-off}, which we quantify through threshold sweeps, fixed-mask comparisons, and propagation/locality frontier analysis.

\paragraph{Theoretical limits of adaptive mask selection.}
\textbf{Adaptive mask selection} reduces the brittleness of a strict fixed-$K$ mask, but it does not eliminate all theoretical limitations. Attribution scores may miss weak but jointly necessary features, overemphasize features that correlate with the edit prompt rather than causally support the desired behavior, or select redundant features when the SAE dictionary contains split or overlapping latents. Consequently, the selected feature set is not guaranteed to be causally complete, globally optimal, or sufficient for all edit types. The bounds $K_{\min}$ and $K_{\max}$ also impose an explicit \textit{capacity--locality trade-off}: small bounds may underfit diffuse edits, while large bounds may admit collateral drift. We mitigate this limitation through adaptive-threshold sweeps, fixed-$K$ baselines, and propagation/locality frontier analysis, but fully uncertainty-aware or causally certified mask selection remains future work.

\paragraph{Computational and memory constraints.}
Our implementation requires scoring and storing attribution statistics over a large SAE dictionary; in our main setting this corresponds to a \textbf{32,768-dimensional SAE feature space} for a \textbf{7B-parameter model}. Although only LoRA parameters are optimized during editing, SAE training, adaptive feature scoring, mask selection, and drift measurement require additional forward/backward passes and activation storage at the chosen hook site. All reported experiments were run on \textbf{A100-class GPUs} with sufficient memory for the 7B backbone, LoRA adapters, SAE forward passes, and minibatched holdout prompts. The one-time SAE training cost and the per-edit feature-scoring overhead are therefore practical but non-negligible, and scaling to larger models, larger dictionaries, or multi-hook SAEs may require \textit{activation checkpointing}, \textit{mixed precision}, \textit{feature pre-filtering}, or \textit{distributed computation}.

\paragraph{Security, dual-use risks, and safeguards.}
Constraining edits in an interpretable feature space can improve reliability and enable automatic auditing, but it may also lower the barrier to targeted modification of model behavior. In adversarial settings, \textbf{feature-level control} could be misused to insert specific misinformation, weaken refusal behavior, bias model outputs for selected inputs, or create backdoor-like behaviors that are difficult to detect using coarse aggregate metrics. Adaptive mask selection may further increase this risk by allocating more feature capacity to difficult or distributed edits. To reduce these risks, we recommend releasing only \textit{scope-limited and evaluation-oriented code}, logging every edit request together with its selected feature mask, adaptive mask size $K_e$, attribution scores, and drift record, restricting arbitrary editing interfaces for high-capability models, and evaluating edited models on safety, refusal, and misuse-oriented regression suites before deployment. We also recommend caution in releasing full SAE dictionaries for highly capable models, since such dictionaries may make targeted interventions easier. Thus, feature-level audit records should be treated as \textbf{diagnostic aids}, not as sufficient guarantees of safety.

\paragraph{Intended positive use.}
The intended use of this work is to improve the reliability of model editing by reducing collateral behavior change, making edits more measurable, and providing \textbf{feature-level diagnostics} for debugging and auditing. Adaptive masks are intended to make the edit constraint less brittle by allowing concentrated edits to remain sparse while giving more capacity to diffuse edits when needed. These benefits are most appropriate in controlled research or deployment settings where edits are reviewed, logged, and evaluated before release. Responsible use therefore requires combining feature-masked editing with standard safety evaluations, broad regression testing, and monitoring after deployment.

\section{Notation and Definitions}
\label{app:notation}

\begingroup
\footnotesize
\setlength{\tabcolsep}{4pt}
\renewcommand{\arraystretch}{0.96}
\setlength\LTleft{\fill}
\setlength\LTright{\fill}
\begin{longtable}{p{0.20\textwidth} p{0.72\textwidth}}
\caption{Notation used in the main text and appendix. Fixed $K$ is reserved for ablations; the main method uses the adaptive edit-specific mask size $K_e$.}
\label{tab:notation}\\
\toprule
\textbf{Symbol} & \textbf{Meaning} \\
\midrule
\endfirsthead
\multicolumn{2}{l}{\footnotesize\textit{Table~\ref{tab:notation} continued.}}\\[-0.15em]
\toprule
\textbf{Symbol} & \textbf{Meaning} \\
\midrule
\endhead
\midrule
\multicolumn{2}{r}{\footnotesize\textit{Continued on the next page.}}\\
\endfoot
\bottomrule
\endlastfoot
$f_{\theta}$ & Pretrained language model with parameters $\theta$. \\
$\theta$ & Frozen base model parameters. \\
$\phi$ & Trainable LoRA parameters applied to the frozen backbone. \\
$\theta'$ & Edited model parameters after applying LoRA, $\theta'=\theta\oplus\phi$. \\
$\Delta\theta$ & Conceptual parameter change from editing, implemented through LoRA parameters $\phi$. \\
$x$ & Input prompt or token sequence. \\
$y$ & Output token or sequence. \\
$p_{\theta}(y\mid x)$ & Model distribution over outputs under parameters $\theta$. \\
$e$ & Edit request specifying a desired behavior change. \\
$\mathcal{E}$ & Edit prompt set associated with edit request $e$. \\
$\mathcal{Y}^{\star}$ & Target outputs for edit prompts $\mathcal{E}$. \\
$\mathcal{H}$ & Holdout prompt set used for locality regularization and evaluation. \\
$\ell$ & Transformer layer index where the SAE is attached. \\
$h_{\ell}(x)$ & Activation vector at the chosen hook site for input $x$, with $h_{\ell}(x)\in\mathbb{R}^{d}$. \\
$\tilde{h}$ & Normalized activation, e.g., $\tilde{h}=(h-\mu)/(\sigma+\epsilon)$. \\
$E(\cdot)$ & SAE encoder mapping normalized activations to sparse latents. \\
$D$ & SAE decoder mapping sparse latents to reconstructed activations. \\
$z$ & SAE latent vector, $z=E(\tilde{h})\in\mathbb{R}^{k}$. \\
$\hat{h}$ & SAE reconstruction, $\hat{h}=D(z)$. \\
$k$ & Number of SAE features, i.e., dictionary size. \\
$j$ & SAE feature index, $j\in\{1,\ldots,k\}$. \\
$s_j$ & Attribution score for SAE feature $j$. \\
$\rho$ & Attribution-coverage threshold used for adaptive mask selection. \\
$K_{\min},K_{\max}$ & Lower and upper bounds on the adaptive mask size. \\
$K_e$ & Edit-specific adaptive mask size selected for edit $e$. \\
$m$ & Binary adaptive feature mask, $m\in\{0,1\}^{k}$. \\
$S_e$ & Adaptively selected feature set for edit $e$, $S_e=\{j:m_j=1\}$. \\
$\bar{S}_e$ & Complement of the selected feature set, $\bar{S}_e=\{1,\ldots,k\}\setminus S_e$. \\
$C_e$ & Realized attribution coverage of the selected mask for edit $e$. \\
$K$ & Fixed mask size used only in fixed-$K$ ablations. \\
$P_m$ & Diagonal feature-mask projector, $P_m=\mathrm{diag}(m)$. \\
$\Delta z(x)$ & SAE latent drift induced by editing, $\Delta z(x)=z(x;\phi)-z(x;0)$. \\
$\Delta(\theta;x)$ & Scalar edit signal, such as the target-vs-base logit gap. \\
$\ell(\theta;x,y^\star)$ & Edit loss for target $y^\star$ on prompt $x$. \\
$W$ & Frozen weight matrix of a linear layer adapted by LoRA. \\
$\Delta W$ & LoRA low-rank update applied to $W$, where $W'=W+\Delta W$. \\
$r$ & LoRA rank. \\
$\alpha$ & LoRA scaling factor. \\
$\theta\oplus\phi$ & Frozen backbone $\theta$ with LoRA parameters $\phi$ applied. \\
$\mathcal{L}_{\mathrm{edit}}$ & Edit loss optimized on $\mathcal{E}$. \\
$\mathcal{L}_{\mathrm{KL}}$ & KL behavior-preservation regularizer on $\mathcal{H}$. \\
$\mathcal{L}_{\mathrm{drift}}$ & Feature-space drift penalty on unselected features $\bar{S}_e$. \\
$\mathcal{L}_{\mathrm{wd}}$ & LoRA parameter norm regularizer. \\
$\beta,\gamma,\eta$ & Weights for KL, drift, and weight-decay regularization. \\
$T$ & Number of optimization steps per edit. \\
\end{longtable}
\endgroup

\section{Detailed SAE Training}
\label{app:sae}

This appendix details how we train \textbf{sparse autoencoders (SAEs)} on frozen model activations, including \textit{layer/site selection}, \textit{activation collection}, \textit{normalization}, \textit{architectural choices}, \textit{sparsity tuning}, and \textit{diagnostic measurements}. The SAE is trained once, frozen, and then used as a \textbf{sparse feature coordinate system} for attribution, adaptive mask selection, and drift measurement in \textbf{SAE-Locked Adaptive LoRA}. Our procedure follows established SAE practice in language models \citep{Cunningham2024SAE,Gao2025ScalingSAE}.

\subsection{Layer and site choice}
\label{app:sae_layer_choice}

We attach SAEs to internal activations $h_{\ell}(x)$ at one or more fixed transformer sites. In the main Llama-2-7b-chat-hf configuration, the default site is the output of transformer block 16 (1-based indexing), immediately after the MLP \texttt{down\_proj} and before residual addition. This \textbf{MLP output (post-FFN)} site is motivated by prior evidence that mid-layer feed-forward activations mediate many factual associations and are commonly used as edit sites in locate-and-edit methods such as \textbf{ROME} \citep{Meng2022LocatingAE}. We use a \textit{mid-layer} because early layers tend to encode more lexical or syntactic information, whereas later layers are more tightly coupled to output logits and may mix multiple behaviors, making sparse dictionary learning less stable. As an ablation, we also train SAEs at multiple layers, such as three evenly spaced layers, to test robustness to hook placement.

\paragraph{Selection rule.}
For a \textbf{single-layer SAE}, we choose $\ell$ from the middle third of the model, i.e.,
\begin{equation}
\label{eq:app_sae_layer_range}
\ell\in
\left[
\left\lfloor \frac{L}{3}\right\rfloor,
\left\lfloor \frac{2L}{3}\right\rfloor
\right]
\end{equation}
where $L$ is the total number of transformer layers. We then run a lightweight development check over candidate layers by measuring reconstruction error, sparsity, and feature stability on held-out activations, and select the layer with the best \textit{reconstruction--sparsity trade-off}.

\subsection{Activation collection pipeline}
\label{app:sae_activations}

We collect activation vectors by running the frozen base model $f_{\theta}$ over public text or benchmark corpora and recording $h_{\ell}(x)$ at the chosen site(s). To avoid storing full hidden-state tensors for long sequences, we use a \textbf{streaming pipeline}.

\paragraph{Inputs.}
For the main SAE, we sample 100 million token activations from the RedPajama-1T training split, tokenize with the base-model tokenizer, and stream fixed-length sequences through the frozen model. Benchmark test prompts are not used to train the SAE. The same frozen dictionary is used for CounterFact, KnowEdit, and ReCoE; cross-distribution diagnostics are reported in Table~\ref{tab:cross_distribution_sae}.

\paragraph{Recorded activations.}
For each sequence $x$, we record activations either at all token positions or at a subsampled set of token positions to reduce storage and increase diversity. Let $h_{\ell,t}(x)\in\mathbb{R}^{d}$ denote the activation at layer/site $\ell$ and token position $t$. The activation dataset is
\begin{equation}
\label{eq:app_activation_dataset}
\mathcal{A}
=
\{h_{\ell,t}(x)\}_{x,t}
\end{equation}

\paragraph{Train/validation split.}
We create a held-out activation validation set $\mathcal{A}_{\mathrm{val}}$ by reserving a fixed subset of sequences that is disjoint from the SAE training sequences. This validation set is used for hyperparameter tuning and for reporting reconstruction, sparsity, and usage diagnostics.

\subsection{Normalization}
\label{app:sae_norm}

We apply \textbf{per-dimension normalization} to stabilize SAE training and make sparsity coefficients comparable across layers. Let $\mathcal{A}_{\mathrm{stat}}\subset\mathcal{A}$ denote the subset of activation vectors used to estimate normalization statistics. We compute the per-dimension running mean and standard deviation as
\begin{equation}
\label{eq:app_sae_norm_stats}
\mu
=
\mathbb{E}_{h\sim\mathcal{A}_{\mathrm{stat}}}[h],
\qquad
\sigma
=
\sqrt{
\mathbb{E}_{h\sim\mathcal{A}_{\mathrm{stat}}}
\left[
(h-\mu)^{\odot 2}
\right]
}
\end{equation}
where $\mu,\sigma\in\mathbb{R}^{d}$ and $(\cdot)^{\odot 2}$ denotes elementwise squaring. Each activation vector is normalized elementwise as
\begin{equation}
\label{eq:app_sae_norm}
\tilde{h}
=
\frac{h-\mu}{\sigma+\epsilon}
\end{equation}
We store $(\mu,\sigma)$ and reuse them at inference time when extracting SAE latents for feature scoring, adaptive mask selection, and drift measurement. In ablations, we compare this explicit standardization against no normalization and layer-normalized activations; explicit standardization typically improves reconstruction stability and feature sparsity, consistent with prior SAE scaling studies \citep{Gao2025ScalingSAE}.

\subsection{SAE architecture}
\label{app:sae_arch}

We use a standard \textbf{single-hidden-layer sparse autoencoder}. The encoder maps normalized activations to sparse latents,
\begin{equation}
\label{eq:app_sae_encoder}
z
=
E(\tilde{h})
=
\sigma_{\mathrm{act}}\!\left(W_E\tilde{h}+b_E\right),
\qquad
z\in\mathbb{R}^{k}
\end{equation}
and the decoder reconstructs the normalized activation:
\begin{equation}
\label{eq:app_sae_decoder}
\hat{h}
=
D(z)
=
W_Dz+b_D,
\qquad
\hat{h}\in\mathbb{R}^{d}
\end{equation}
Here, $W_E\in\mathbb{R}^{k\times d}$, $W_D\in\mathbb{R}^{d\times k}$, and $\sigma_{\mathrm{act}}(\cdot)$ is a sparsity-compatible nonlinearity. Our default SAE uses \textbf{ReLU activations} with an $\ell_1$ sparsity penalty, matching the training objective used in the main method.

\paragraph{Dictionary size.}
We set the number of SAE features $k$ proportional to the activation dimension $d$:
\begin{equation}
\label{eq:app_sae_dict_size}
k=\rho_{\mathrm{dict}}d,
\qquad
\rho_{\mathrm{dict}}\in\{4,8,16\}
\end{equation}
Larger dictionaries can improve reconstruction and disentanglement but increase memory cost and expand the search space for feature attribution and adaptive mask selection \citep{Gao2025ScalingSAE}. We therefore report sensitivity to $\rho_{\mathrm{dict}}$.

\paragraph{Optimization.}
We optimize SAE parameters with \texttt{Adam} for 100{,}000 steps with batch size 4{,}096. The main dictionary has 32{,}768 ReLU features and uses $\lambda=3\times10^{-3}$. After training, SAE parameters are \textbf{frozen} and are never updated during editing.

\subsection{Sparsity coefficient sweep}
\label{app:sae_lambda}

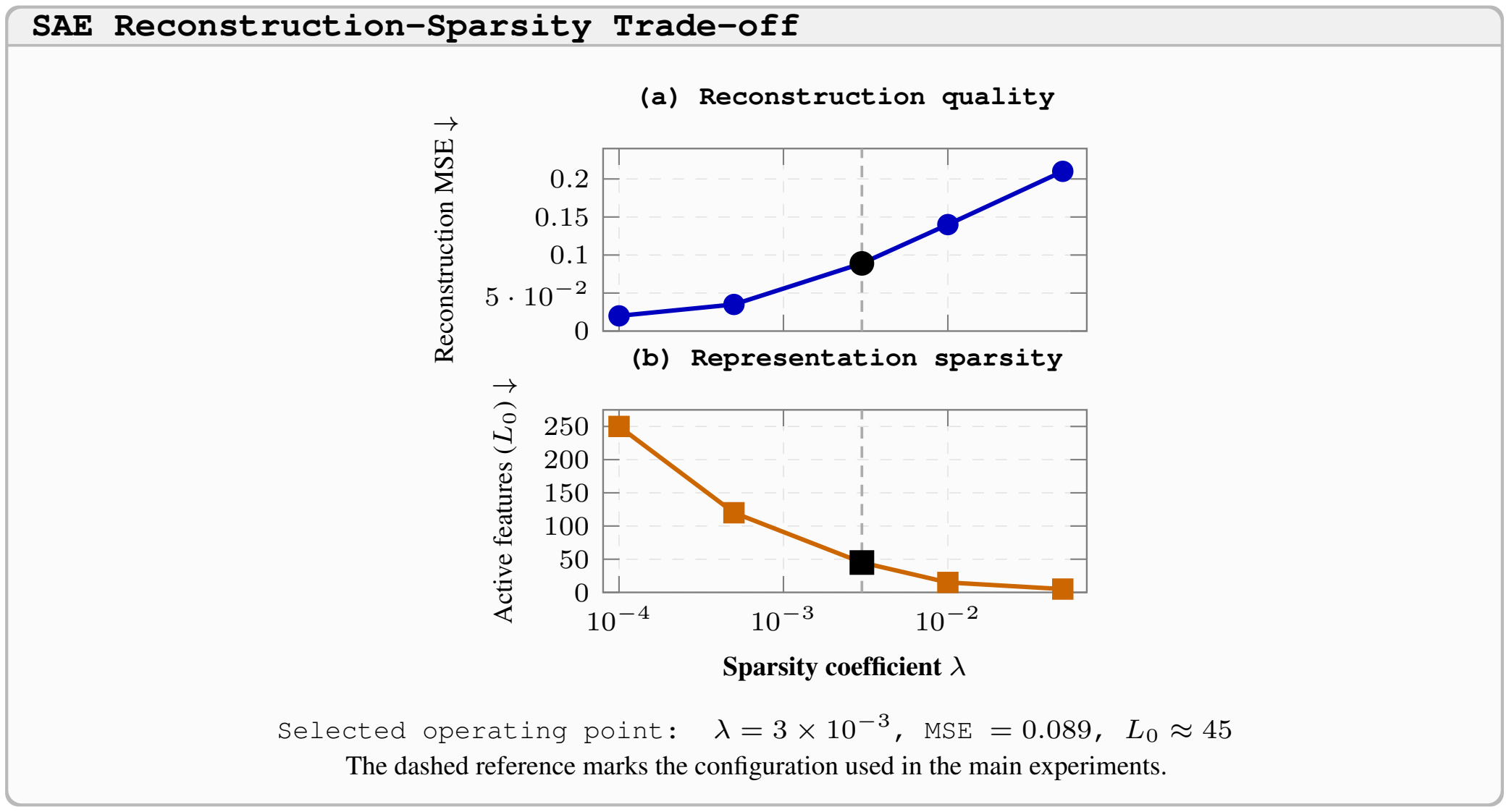
\begin{figure}[t]
\centering

\begin{tcolorbox}[
    enhanced,
    width=0.98\columnwidth,
    colback=gray!3,
    colframe=gray!55,
    colbacktitle=gray!12,
    coltitle=black,
    title={SAE Reconstruction--Sparsity Trade-off},
    fonttitle=\ttfamily\bfseries\small,
    boxrule=0.8pt,
    titlerule=0.7pt,
    arc=3.5pt,
    outer arc=3.5pt,
    left=5pt,
    right=5pt,
    top=6pt,
    bottom=5pt,
    boxsep=1pt
]

\centering

\begin{adjustbox}{max width=0.94\linewidth,center}
\begin{tikzpicture}

\begin{groupplot}[
    group style={
        group size=1 by 2,
        vertical sep=0.72cm
    },
    width=6.0cm,
    height=3.25cm,
    xmode=log,
    log basis x=10,
    xmin=8e-5,
    xmax=7e-2,
    xtick={1e-4,1e-3,1e-2},
    xticklabels={
        $10^{-4}$,
        $10^{-3}$,
        $10^{-2}$
    },
    axis lines=box,
    axis line style={
        draw=black!50,
        line width=0.45pt
    },
    tick style={
        draw=black!50,
        line width=0.4pt
    },
    tick label style={
        font=\scriptsize
    },
    label style={
        font=\scriptsize
    },
    grid=major,
    grid style={
        dashed,
        line width=0.25pt,
        draw=gray!25
    },
    clip=true
]


\nextgroupplot[
    ymin=0,
    ymax=0.24,
    ytick={0,0.05,0.10,0.15,0.20},
    ylabel={\scriptsize Reconstruction MSE $\downarrow$},
    title={
        \ttfamily\bfseries\scriptsize
        (a) Reconstruction quality
    },
    title style={
        yshift=1pt
    },
    xticklabels={}
]

\addplot[
    color=blue!75!black,
    line width=1.15pt,
    mark=*,
    mark size=2.2pt
]
coordinates {
    (1e-4,0.020)
    (5e-4,0.035)
    (3e-3,0.089)
    (1e-2,0.140)
    (5e-2,0.210)
};

\draw[
    gray!65,
    densely dashed,
    line width=0.7pt
]
(axis cs:3e-3,0) -- (axis cs:3e-3,0.24);

\addplot[
    only marks,
    mark=*,
    mark size=3.0pt,
    color=black
]
coordinates {
    (3e-3,0.089)
};


\nextgroupplot[
    ymin=0,
    ymax=275,
    ytick={0,50,100,150,200,250},
    xlabel={\scriptsize\bfseries Sparsity coefficient $\lambda$},
    ylabel={\scriptsize Active features ($L_0$) $\downarrow$},
    title={
        \ttfamily\bfseries\scriptsize
        (b) Representation sparsity
    },
    title style={
        yshift=1pt
    }
]

\addplot[
    color=orange!80!black,
    line width=1.15pt,
    mark=square*,
    mark size=2.2pt
]
coordinates {
    (1e-4,250)
    (5e-4,120)
    (3e-3,45)
    (1e-2,15)
    (5e-2,5)
};

\draw[
    gray!65,
    densely dashed,
    line width=0.7pt
]
(axis cs:3e-3,0) -- (axis cs:3e-3,275);

\addplot[
    only marks,
    mark=square*,
    mark size=3.0pt,
    color=black
]
coordinates {
    (3e-3,45)
};

\end{groupplot}

\end{tikzpicture}
\end{adjustbox}

\vspace{0.35em}

{\centering
\scriptsize\ttfamily
Selected operating point:
$\lambda=3\times10^{-3}$,
MSE $=0.089$,
$L_0\approx45$
\par
}

\vspace{0.15em}

{\centering
\scriptsize
The dashed reference marks the configuration used in the main experiments.
\par
}

\end{tcolorbox}

\caption{\textbf{SAE reconstruction--sparsity trade-off.}
Increasing the sparsity coefficient $\lambda$ reduces the number of
active SAE features but increases reconstruction error.
\textbf{(a)} Reconstruction MSE rises from $0.020$ to $0.210$ across
the sweep.
\textbf{(b)} Average activation sparsity improves from approximately
250 to 5 active features per token.
We use $\lambda=3\times10^{-3}$, yielding MSE $=0.089$ and approximately
45 active features, as a sparse but sufficiently expressive operating
point for edit-specific attribution and adaptive mask selection.}
\label{fig:sae_sweep}

\end{figure}

We tune the \textbf{sparsity coefficient} $\lambda$ in the SAE objective:
\begin{equation}
\label{eq:app_sae_objective}
\min_{E,D}
\;
\mathbb{E}_{h\sim\mathcal{A}}
\left[
\left\|\tilde{h}-D(E(\tilde{h}))\right\|_2^2
\right]
+
\lambda
\,
\mathbb{E}_{h\sim\mathcal{A}}
\left[
\left\|E(\tilde{h})\right\|_1
\right]
\end{equation}
We sweep $\lambda$ over a log grid, e.g.,
\begin{equation}
\label{eq:app_sae_lambda_grid}
\lambda\in\{10^{-4},10^{-3},10^{-2},10^{-1}\}
\end{equation}
and select the value that gives the best reconstruction--sparsity trade-off on $\mathcal{A}_{\mathrm{val}}$. We report the full sweep curve in Figure~\ref{fig:sae_sweep}, including reconstruction MSE, average active feature count, and stability across random seeds.


\subsection{Reconstruction quality diagnostics}
\label{app:sae_metrics}

\begin{figure}[t]
\centering

\begin{tcolorbox}[
    enhanced,
    width=0.98\columnwidth,
    colback=gray!3,
    colframe=gray!55,
    colbacktitle=gray!12,
    coltitle=black,
    title={Validation Reconstruction Error Distribution},
    fonttitle=\ttfamily\bfseries\small,
    boxrule=0.8pt,
    titlerule=0.7pt,
    arc=3.5pt,
    outer arc=3.5pt,
    left=5pt,
    right=5pt,
    top=6pt,
    bottom=5pt,
    boxsep=1pt
]

\centering

\begin{adjustbox}{max width=0.94\linewidth,center}
\begin{tikzpicture}
\begin{axis}[
    width=6.2cm,
    height=4.2cm,
    scale only axis,
    xmin=0, xmax=0.32,
    ymin=0, ymax=12,
    xlabel={\scriptsize\bfseries Reconstruction MSE $\|\tilde{h}-\hat{h}\|_2^2$},
    ylabel={\scriptsize\bfseries Density},
    axis lines=box,
    tick align=outside,
    axis line style={draw=black!45, line width=0.45pt},
    tick style={draw=black!45, line width=0.4pt},
    label style={font=\scriptsize},
    tick label style={font=\tiny},
    grid=major,
    grid style={dashed, gray!25},
    minor x tick num=1,
    minor grid style={dotted, gray!18},
    legend style={
        at={(0.97,0.97)},
        anchor=north east,
        draw=gray!45,
        fill=white,
        fill opacity=0.94,
        text opacity=1,
        font=\tiny,
        inner sep=2pt
    },
    legend cell align=left,
    clip=true
]

\addplot[
    ybar interval,
    bar width=5.2pt,
    fill=blue!16,
    draw=blue!65!black,
    line width=0.7pt
] coordinates {
    (0.00,0.5) (0.02,3.5) (0.04,9.2) (0.06,10.5)
    (0.08,8.1) (0.10,5.5) (0.12,3.8) (0.14,2.5)
    (0.16,1.8) (0.18,1.2) (0.20,0.8) (0.22,0.5)
    (0.24,0.3) (0.26,0.2) (0.28,0.1) (0.30,0.0) (0.32,0.0)
};
\addlegendentry{Validation examples}

\addplot[
    red!80!black,
    dashed,
    line width=0.95pt
] coordinates {(0.089,0) (0.089,12)};
\addlegendentry{Mean MSE $=0.089$}

\end{axis}
\end{tikzpicture}
\end{adjustbox}

\vspace{0.35em}

{\centering
\scriptsize\ttfamily
Held-out validation mean: MSE $=0.089$
\par
}

\vspace{0.12em}

{\centering
\scriptsize
Most density lies below or near $0.10$, with a modest right tail.
\par
}

\end{tcolorbox}

\caption{\textbf{Reconstruction error distribution.}
Histogram of per-example reconstruction MSE on the held-out validation
set $\mathcal{A}_{\mathrm{val}}$. The distribution is unimodal with a
modest right tail, and the mean MSE is $0.089$, consistent with the
selected SAE configuration. Most of the density is concentrated below
or near $0.10$, indicating stable reconstruction for most inputs.}
\label{fig:recon_hist}

\end{figure}
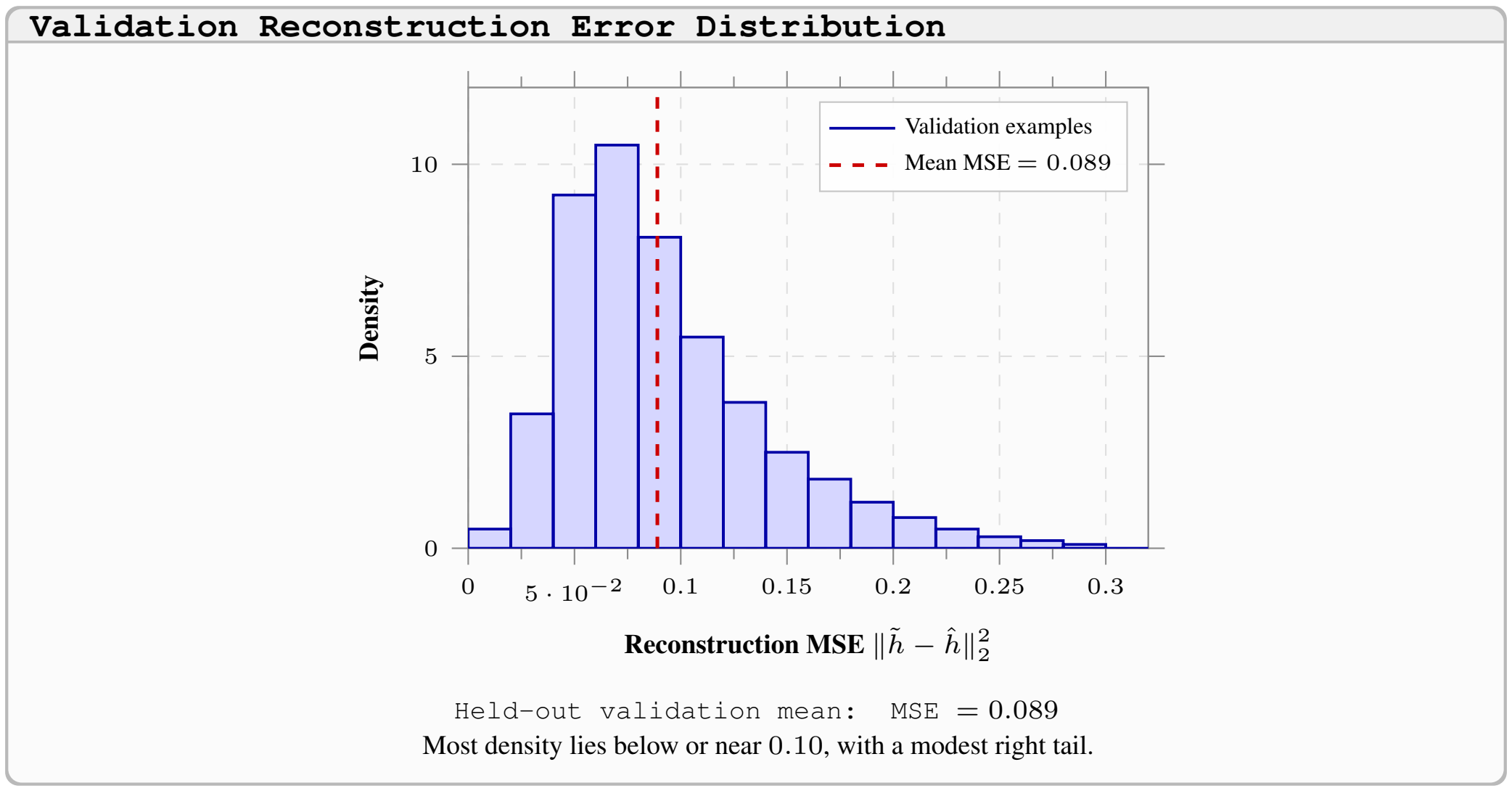

We monitor \textbf{reconstruction quality} using validation MSE,
\begin{equation}
\label{eq:app_sae_mse}
\mathrm{MSE}
=
\mathbb{E}_{h\sim\mathcal{A}_{\mathrm{val}}}
\left[
\left\|\tilde{h}-\hat{h}\right\|_2^2
\right]
\end{equation}
and explained variance,
\begin{equation}
\label{eq:app_sae_r2}
R^2
=
1-
\frac{
\mathbb{E}_{h\sim\mathcal{A}_{\mathrm{val}}}
\left[
\left\|\tilde{h}-\hat{h}\right\|_2^2
\right]
}{
\mathbb{E}_{h\sim\mathcal{A}_{\mathrm{val}}}
\left[
\left\|\tilde{h}-\mathbb{E}[\tilde{h}]\right\|_2^2
\right]
}
\end{equation}
We also report cosine similarity between $\tilde{h}$ and $\hat{h}$ averaged over $\mathcal{A}_{\mathrm{val}}$, along with the distribution of per-example reconstruction error. Figure~\ref{fig:recon_hist} plots the reconstruction-error histogram for the selected SAE configuration.


\subsection{Feature sparsity and usage}
\label{app:sae_sparsity_usage}

We quantify sparsity using \textbf{activation density},
\begin{equation}
\label{eq:app_sae_density}
\mathrm{Density}(z)
=
\mathbb{E}
\left[
\frac{\|z\|_0}{k}
\right]
\end{equation}
and \textbf{average active feature count},
\begin{equation}
\label{eq:app_sae_active_count}
\mathrm{ActiveCount}(z)
=
\mathbb{E}
\left[
\|z\|_0
\right]
\end{equation}
Here, $\|z\|_0$ counts nonzero entries after the SAE activation function. We also measure \textbf{feature usage balance} across the dataset using the empirical activation frequency
\begin{equation}
\label{eq:app_sae_usage_freq}
\pi_j
=
\mathbb{E}_{x}
\left[
\mathbb{I}\{z_j(x)>0\}
\right]
\end{equation}
Highly imbalanced usage, such as many dead features or extremely frequent features, can indicate a suboptimal choice of $\lambda$, dictionary size $k$, or activation normalization. We filter configurations that exhibit poor reconstruction, excessive density, or severe feature collapse.

\subsection{Monosemanticity diagnostics}
\label{app:sae_monosemanticity}

As an informative diagnostic, we estimate whether SAE features behave \emph{monosemantically}, meaning they respond to a coherent pattern rather than many unrelated ones, following recent interpretability work \citep{Bricken2023Monosemanticity,Cunningham2024SAE}. Because monosemanticity is not uniquely defined, we report \textbf{automatic proxy diagnostics} rather than manual labels.

\paragraph{Top-context coherence.}
For each feature $j$, we collect the top-$M$ activating contexts and compute textual similarity among the extracted windows using an embedding model. Let $\mathbf{u}_{j,a}$ and $\mathbf{u}_{j,b}$ denote embeddings of two top-activating contexts for feature $j$. We summarize coherence as the average pairwise cosine similarity:
\begin{equation}
\label{eq:app_top_context_coherence}
\mathrm{Coh}(j)
=
\frac{2}{M(M-1)}
\sum_{a<b}
\frac{
\mathbf{u}_{j,a}^{\top}\mathbf{u}_{j,b}
}{
\|\mathbf{u}_{j,a}\|_2\|\mathbf{u}_{j,b}\|_2
}
\end{equation}
Higher coherence suggests that the feature responds to a narrower semantic pattern.

\paragraph{Context clustering entropy.}
We cluster the top-activating contexts for feature $j$ into $C$ clusters and compute the normalized entropy of cluster assignments:
\begin{equation}
\label{eq:app_cluster_entropy}
H_j
=
-
\frac{1}{\log C}
\sum_{c=1}^{C}
p_{j,c}\log p_{j,c}
\end{equation}
where $p_{j,c}$ is the fraction of top contexts assigned to cluster $c$. Lower entropy indicates concentration in fewer clusters and therefore more coherent feature behavior.

\paragraph{Ablation specificity.}
We measure how selectively ablating feature $j$ affects the model's output distribution on contexts where $z_j$ is high versus contexts where $z_j$ is low. Let $\mathcal{X}^{\mathrm{high}}_j$ and $\mathcal{X}^{\mathrm{low}}_j$ denote high-activation and low-activation context sets for feature $j$. We define the specificity score
\begin{equation}
\label{eq:app_ablation_specificity}
\mathrm{Spec}(j)
=
\mathbb{E}_{x\in\mathcal{X}^{\mathrm{high}}_j}
\left[
\mathrm{KL}
\left(
p_{\theta}(\cdot\mid x)
\|
p_{\theta}^{(-j)}(\cdot\mid x)
\right)
\right]
-
\mathbb{E}_{x\in\mathcal{X}^{\mathrm{low}}_j}
\left[
\mathrm{KL}
\left(
p_{\theta}(\cdot\mid x)
\|
p_{\theta}^{(-j)}(\cdot\mid x)
\right)
\right]
\end{equation}
where $p_{\theta}^{(-j)}$ denotes the model distribution after clamping feature $j$ at the SAE hook site. A larger value indicates that ablating the feature has a stronger effect when the feature is naturally active, supporting a narrower causal role.

These diagnostics are not definitive proofs of monosemanticity, but they provide transparent and reproducible evidence about feature coherence. They also support our use of SAE features as editing coordinates: if selected features are coherent, stable, and selectively causal, then adaptive feature masks provide a more interpretable and auditable constraint than raw neuron or parameter-level selection.
\section{Attribution and Adaptive Mask Selection Details}
\label{app:attrib_mask}

This appendix gives the full attribution and mask-selection details for \textbf{SAE-Locked Adaptive LoRA}. The main method uses \emph{adaptive attribution-mass masking}: for each edit request, we score SAE features, sort them by relevance, and select the smallest feature set whose cumulative attribution mass exceeds a threshold $\rho$, subject to lower and upper bounds $K_{\min}$ and $K_{\max}$. Fixed-$K$ masks are used only as ablations to study the \textit{success--locality frontier}.

\subsection{Preliminaries}
\label{app:attrib_prelim}

For an \textbf{edit request} $e$, let $\mathcal{E}=\{x_i\}_{i=1}^{n_E}$ denote the edit prompts and let $\mathcal{Y}^{\star}=\{y_i^\star\}_{i=1}^{n_E}$ denote the desired target tokens or target sequences. Let $h_{\ell}(x)$ be the activation at the selected hook site, such as the \textit{MLP output} of layer $\ell$, and let $\tilde{h}_{\ell}(x)$ be its normalized version. The frozen SAE encoder maps this activation to sparse latent features:
\begin{equation}
\label{eq:app_sae_latent}
z(x)=E(\tilde{h}_{\ell}(x))\in\mathbb{R}^{k}
\end{equation}
Here, $k$ is the number of SAE features and $j\in\{1,\ldots,k\}$ indexes a feature. For token-level factual edits, $y^\star$ is often a single token; when the target is a sequence, we compute logits and losses by summing token-level terms over the target span. All feature scores are computed before LoRA optimization unless explicitly stated as \textit{post-hoc diagnostics}.

\subsection{Feature scoring rules}
\label{app:scoring_rules}

We consider three automatic scoring families. Each produces a scalar relevance score $s_j$ for every SAE feature $j$. Scores are converted to nonnegative selection weights before mask construction, either by taking absolute values or by using magnitude-based definitions. In the main method, we use \textbf{gradient attribution} because it is edit-specific, cheaper than causal ablation, and empirically gives the strongest success/generalization trade-off.

\subsubsection{Logit-difference attribution}
\label{app:logitdiff}

Let $\mathcal{V}$ be the vocabulary, and let $\mathrm{logit}_{\theta}(v\mid x)$ denote the pre-softmax logit for token $v$ at the prediction position for prompt $x$ under the frozen base model. Let $y^{\mathrm{base}}(x)$ be the reference token representing the base behavior, such as the base model's current argmax token or a known undesired token. We define the \textbf{target-vs-base logit gap} as
\begin{equation}
\label{eq:app_logit_gap}
\Delta_{\theta}(x)=
\mathrm{logit}_{\theta}(y^\star\mid x)
-
\mathrm{logit}_{\theta}(y^{\mathrm{base}}(x)\mid x)
\end{equation}
A simple alignment score is
\begin{equation}
\label{eq:app_score_ld_align}
s^{\mathrm{ld}}_j=
\left|
\mathbb{E}_{x\in\mathcal{E}}
\left[
z_j(x)\Delta_{\theta}(x)
\right]
\right|
\end{equation}
When activation scale or prompt-specific offsets are a concern, we instead use a \textit{centered correlation-style score}:
\begin{equation}
\label{eq:app_score_ld_centered}
s^{\mathrm{ld}}_j=
\left|
\mathbb{E}_{x\in\mathcal{E}}
\left[
(z_j(x)-\bar{z}_j)
(\Delta_{\theta}(x)-\overline{\Delta})
\right]
\right|
\end{equation}
Here, $\bar{z}_j$ and $\overline{\Delta}$ are means over the edit prompts. \textbf{Logit-difference attribution} is computationally cheap because it only requires forward activations and logits, but it can select features correlated with the prompt rather than features causally involved in the desired edit.

\subsubsection{Gradient attribution}
\label{app:gradattr}

Let $\ell(\theta;x,y^\star)$ denote the edit loss for prompt-target pair $(x,y^\star)$ under the frozen base model, typically the negative log-likelihood of the target token or target span. We compute the magnitude of the edit-loss gradient with respect to each SAE latent coordinate:
\begin{equation}
\label{eq:app_grad_latent}
g_j(x)=
\left|
\frac{\partial \ell(\theta;x,y^\star)}
{\partial z_j(x)}
\right|
\end{equation}
The default feature score is the \textbf{mean gradient magnitude} over edit prompts:
\begin{equation}
\label{eq:app_score_grad_mean}
s^{\mathrm{grad}}_j=
\mathbb{E}_{(x,y^\star)\in(\mathcal{E},\mathcal{Y}^{\star})}
\left[
g_j(x)
\right]
\end{equation}
As a robust alternative, we also consider \textit{median aggregation}:
\begin{equation}
\label{eq:app_score_grad_median}
s^{\mathrm{grad}}_j=
\mathrm{median}_{(x,y^\star)}
\left[
g_j(x)
\right]
\end{equation}
To reduce scale sensitivity across SAE features, we optionally normalize by the empirical standard deviation of the feature on a background set $\mathcal{B}$:
\begin{equation}
\label{eq:app_grad_norm}
\tilde{s}^{\mathrm{grad}}_j=
\frac{s^{\mathrm{grad}}_j}
{\mathrm{Std}_{x\sim\mathcal{B}}[z_j(x)]+\epsilon}
\end{equation}
Unless otherwise stated, the main experiments use mean gradient attribution with standard-deviation normalization. The normalized scores are then clipped below at zero and passed to adaptive mask selection.

\subsubsection{Causal ablation attribution}
\label{app:ablationattr}

\textbf{Causal ablation} measures how much the edit signal changes when a feature is removed from the SAE representation. Let $e_j$ denote the one-hot vector for feature $j$. We clamp feature $j$ by setting
\begin{equation}
\label{eq:app_clamp}
z^{(-j)}(x)=z(x)\odot(\mathbf{1}-e_j)
\end{equation}
We decode the ablated latent as $\hat{h}^{(-j)}=D(z^{(-j)}(x))$ and substitute this reconstruction at the SAE hook site during a forward pass. Let $\Delta_{\theta}^{(-j)}(x)$ denote the resulting target-vs-base logit gap. The ablation score is
\begin{equation}
\label{eq:app_score_abl}
s^{\mathrm{abl}}_j=
\left|
\mathbb{E}_{x\in\mathcal{E}}
\left[
\Delta_{\theta}(x)
-
\Delta_{\theta}^{(-j)}(x)
\right]
\right|
\end{equation}
This score is more directly intervention-based than logit-difference or gradient attribution, but it is substantially more expensive because it requires additional forward passes for candidate features. We therefore use causal ablation primarily as a \textit{post-hoc diagnostic} or on a pre-filtered candidate set, rather than as the default scoring rule.

\subsection{Adaptive mask selection}
\label{app:mask_selection}

The main method uses \textbf{adaptive mask selection}. Given nonnegative feature scores $\{s_j\}_{j=1}^{k}$, we first sort features by descending score. Let $\pi$ be a permutation such that
\begin{equation}
\label{eq:app_score_sort}
s_{\pi_1}\ge s_{\pi_2}\ge\cdots\ge s_{\pi_k}
\end{equation}
Let $\rho\in(0,1)$ be the attribution-coverage threshold. The adaptive budget for edit $e$ is
\begin{equation}
\label{eq:app_adaptive_budget}
K_e=
\min\left\{
K\in[K_{\min},K_{\max}]:
\frac{\sum_{r=1}^{K}s_{\pi_r}}
{\sum_{j=1}^{k}s_j+\epsilon}
\ge \rho
\right\}
\end{equation}
The selected feature set and binary mask are then
\begin{equation}
\label{eq:app_adaptive_mask}
S_e=\{\pi_1,\ldots,\pi_{K_e}\},
\qquad
m_j=\mathbb{I}[j\in S_e]
\end{equation}
This rule selects the smallest mask that covers the required attribution mass. Concentrated edits therefore use small masks, while diffuse edits can allocate more feature directions up to $K_{\max}$. The bounds $K_{\min}$ and $K_{\max}$ prevent degenerate masks: $K_{\min}$ ensures enough capacity for optimization, while $K_{\max}$ limits collateral drift from overly broad masks.

\paragraph{Degenerate cases.}
If all scores are zero or numerically negligible, we fall back to selecting the top $K_{\min}$ features after deterministic tie-breaking. If the attribution coverage threshold cannot be met before $K_{\max}$, we set $K_e=K_{\max}$. We record these cases because frequent saturation at $K_{\max}$ indicates that the edit may be too distributed for the chosen SAE hook site, dictionary size, or attribution rule.

\begin{algorithm}[t]
\caption{\textbf{Adaptive attribution-mass mask selection}}
\label{alg:adaptive_mask}

\begin{tcolorbox}[
    enhanced,
    colback=gray!3,
    colframe=gray!55,
    colbacktitle=gray!12,
    coltitle=black,
    title={Adaptive mask-selection procedure},
    fonttitle=\ttfamily\bfseries\small,
    boxrule=0.8pt,
    titlerule=0.7pt,
    arc=3.5pt,
    outer arc=3.5pt,
    left=5pt,
    right=5pt,
    top=4pt,
    bottom=4pt,
    boxsep=2pt
]

\small
\begin{algorithmic}[1]

\Require Scores $\{s_j\}_{j=1}^{k}$, coverage threshold $\rho$,
bounds $K_{\min},K_{\max}$, numerical constant $\epsilon$.

\State Convert scores to nonnegative weights, e.g.,
$s_j\leftarrow |s_j|$ when needed.

\State Sort indices such that
$s_{\pi_1}\ge s_{\pi_2}\ge\cdots\ge s_{\pi_k}$
using deterministic tie-breaking.

\State Compute total attribution mass
$T\leftarrow \sum_{j=1}^{k}s_j+\epsilon$.

\If{$T\le \epsilon$}
    \State $K_e\leftarrow K_{\min}$.
\Else
    \State $K_e\leftarrow K_{\max}$.
    \For{$K=K_{\min}$ to $K_{\max}$}
        \If{$\sum_{r=1}^{K}s_{\pi_r}/T \ge \rho$}
            \State $K_e\leftarrow K$.
            \State \textbf{break}.
        \EndIf
    \EndFor
\EndIf

\State $S_e\leftarrow\{\pi_1,\ldots,\pi_{K_e}\}$.

\State $m_j\leftarrow\mathbb{I}[j\in S_e]$
for all $j$.

\Ensure Adaptive feature set $S_e$, binary mask $m$, and selected
budget $K_e$.

\end{algorithmic}

\end{tcolorbox}
\end{algorithm}

\subsection{Fixed-\texorpdfstring{$K$}{K} masks as an ablation}
\label{app:fixedk_ablation}

\textbf{Fixed-$K$ selection} is not the main method, but we include it as an ablation to study the role of mask capacity. Given scores $\{s_j\}_{j=1}^{k}$ and a fixed budget $K$, the fixed mask is
\begin{equation}
\label{eq:app_fixedk_mask}
S_K=\{\pi_1,\ldots,\pi_K\},
\qquad
m_j^{(K)}=\mathbb{I}[j\in S_K]
\end{equation}
This ablation isolates the effect of mask size. Small fixed masks tend to preserve locality but may underfit diffuse edits. Large fixed masks improve edit success and sometimes propagation, but they can weaken the directional constraint and increase collateral drift. Adaptive masking avoids selecting one global value of $K$ for all edits by choosing $K_e$ separately for each edit according to attribution mass.

\begin{algorithm}[!htbp]
\caption{\textbf{Fixed-\texorpdfstring{$K$}{K} mask selection for ablation}}
\label{alg:fixedk}

\begin{tcolorbox}[
    enhanced,
    breakable,
    colback=gray!3,
    colframe=gray!55,
    colbacktitle=gray!12,
    coltitle=black,
    title={Fixed-budget mask-selection procedure},
    fonttitle=\ttfamily\bfseries\small,
    boxrule=0.8pt,
    titlerule=0.7pt,
    arc=3.5pt,
    outer arc=3.5pt,
    left=5pt,
    right=5pt,
    top=4pt,
    bottom=4pt,
    boxsep=2pt
]

\small
\begin{algorithmic}[1]

\Require Scores $\{s_j\}_{j=1}^{k}$ and fixed feature budget $K$.

\State Sort indices $j$ by descending $s_j$
using deterministic tie-breaking.

\State Select the top-$K$ feature set
$S_K\leftarrow\{\pi_1,\ldots,\pi_K\}$.

\State Construct the binary mask
$m_j^{(K)}\leftarrow\mathbb{I}[j\in S_K]$
for all $j$.

\Ensure Fixed-budget feature set $S_K$
and binary mask $m^{(K)}$.

\end{algorithmic}

\end{tcolorbox}
\end{algorithm}

\subsection{Redundancy-aware adaptive selection}
\label{app:constrained}

The attribution-mass rule assumes that feature scores are additive and that high-scoring features provide nonredundant evidence. This may fail when the SAE dictionary contains split or overlapping features. As an optional variant, we use \textbf{redundancy-aware adaptive selection}. Let $F(S)$ be a set function combining attribution mass and redundancy penalty:
\begin{equation}
\label{eq:app_redundancy_objective}
F(S)=
\sum_{j\in S}s_j
-
\lambda_{\mathrm{red}}
\sum_{\substack{j,j'\in S\\j<j'}}
\mathrm{sim}(j,j')
\end{equation}
Here, $\mathrm{sim}(j,j')$ can be the cosine similarity between decoder columns $D_{\cdot j}$ and $D_{\cdot j'}$, and $\lambda_{\mathrm{red}}\ge 0$ controls the penalty. We greedily add features by marginal gain:
\begin{equation}
\label{eq:app_redundancy_greedy}
j^\star=
\arg\max_{j\notin S}
\left[
s_j-
\lambda_{\mathrm{red}}
\sum_{j'\in S}\mathrm{sim}(j,j')
\right]
\end{equation}
We stop when the selected set reaches the attribution coverage threshold or hits $K_{\max}$. This variant can reduce redundant masks, but it introduces an additional hyperparameter and requires computing feature similarities. We therefore treat it as an optional analysis rather than the default.

\begin{algorithm}[!htbp]
\caption{\textbf{Redundancy-aware adaptive mask selection}}
\label{alg:adaptive_greedy}

\begin{tcolorbox}[
    enhanced,
    breakable,
    colback=gray!3,
    colframe=gray!55,
    colbacktitle=gray!12,
    coltitle=black,
    title={Redundancy-aware mask-selection procedure},
    fonttitle=\ttfamily\bfseries\small,
    boxrule=0.8pt,
    titlerule=0.7pt,
    arc=3.5pt,
    outer arc=3.5pt,
    left=5pt,
    right=5pt,
    top=4pt,
    bottom=4pt,
    boxsep=2pt
]

\small
\begin{algorithmic}[1]

\Require Scores $\{s_j\}$, similarity function
$\mathrm{sim}(\cdot,\cdot)$, redundancy weight
$\lambda_{\mathrm{red}}$, coverage threshold $\rho$,
bounds $K_{\min},K_{\max}$, and numerical constant $\epsilon$.

\State Initialize
$S\leftarrow\emptyset$
and
$T\leftarrow\sum_j s_j+\epsilon$.

\While{$|S|<K_{\max}$}

    \State Select
    \[
    j^\star \leftarrow
    \arg\max_{j\notin S}
    \left[
    s_j
    -
    \lambda_{\mathrm{red}}
    \sum_{j'\in S}
    \mathrm{sim}(j,j')
    \right].
    \]

    \State Update
    $S\leftarrow S\cup\{j^\star\}$.

    \If{$|S|\ge K_{\min}$ \textbf{and}
    $\sum_{j\in S}s_j/T\ge\rho$}
        \State \textbf{break}.
    \EndIf

\EndWhile

\State Set $S_e\leftarrow S$.

\State Construct
$m_j\leftarrow\mathbb{I}[j\in S_e]$
for all $j$.

\Ensure Redundancy-aware adaptive feature set $S_e$
and binary mask $m$.

\end{algorithmic}

\end{tcolorbox}
\end{algorithm}

\subsection{Mask diagnostics}
\label{app:mask_diagnostics}

For each edit, we log the selected mask and several diagnostics:
\begin{equation}
\label{eq:app_mask_diagnostics}
K_e=|S_e|,
\qquad
C_e=
\frac{\sum_{j\in S_e}s_j}
{\sum_{j=1}^{k}s_j+\epsilon},
\qquad
B_e=
\mathbb{I}[K_e=K_{\min}]
+
\mathbb{I}[K_e=K_{\max}]
\end{equation}
Here, $K_e$ is the selected adaptive budget, $C_e$ is the realized attribution coverage, and $B_e$ records whether the mask hits either bound. We report the mean and distribution of $K_e$ across edits, the fraction of edits saturating at $K_{\max}$, and the relationship between $K_e$ and edit difficulty. In practice, large $K_e$ often indicates that the edit signal is distributed across many SAE features, while small $K_e$ indicates a concentrated mechanism. These diagnostics are important because adaptive masking can improve locality only if the selected mask remains meaningfully sparse.

We also track \textbf{in-mask} and \textbf{out-of-mask latent drift} on holdout prompts. For $\Delta z(x)=z(x;\phi)-z(x;0)$, we compute
\begin{equation}
\label{eq:app_mask_drift}
\mathrm{Drift}_{S_e}
=
\mathbb{E}_{x\sim\mathcal{H}}
\left[
\|\Delta z_{S_e}(x)\|_1
\right],
\qquad
\mathrm{Drift}_{\bar{S}_e}
=
\mathbb{E}_{x\sim\mathcal{H}}
\left[
\|\Delta z_{\bar{S}_e}(x)\|_1
\right]
\end{equation}
A successful constrained edit should concentrate useful movement in $S_e$ while suppressing drift in $\bar{S}_e$. We use these diagnostics to interpret locality improvements and to detect failure cases where the edit leaks outside the selected feature subspace.

\subsection{Stability analysis}
\label{app:stability}

We evaluate \textbf{mask stability} under two sources of variation: prompt paraphrases and random seeds. Because adaptive masks can have different sizes across variants, we report both set-overlap and coverage-style metrics. This avoids overinterpreting Jaccard similarity when two masks differ in budget but still share the most important features.

\subsubsection{Mask overlap across paraphrases}
\label{app:para_overlap}

Let $\{\mathcal{E}^{(p)}\}_{p=1}^{P}$ be paraphrase groups for a given edit, such as CounterFact paraphrases. For each paraphrase group, we compute scores and construct an adaptive mask $S_e^{(p)}$ using the same threshold $\rho$ and bounds $(K_{\min},K_{\max})$. We quantify pairwise overlap using \textbf{Jaccard similarity}:
\begin{equation}
\label{eq:app_para_jaccard}
\mathrm{Jac}\big(S_e^{(p)},S_e^{(q)}\big)
=
\frac{|S_e^{(p)}\cap S_e^{(q)}|}
{|S_e^{(p)}\cup S_e^{(q)}|}
\end{equation}
Because adaptive masks may differ in size, we also report \textbf{asymmetric retention} relative to a reference mask, usually the canonical rewrite prompt:
\begin{equation}
\label{eq:app_para_retention}
\mathrm{Ret}(S_e^{(p)};S_e^{(0)})
=
\frac{|S_e^{(p)}\cap S_e^{(0)}|}
{|S_e^{(0)}|}
\end{equation}
High Jaccard and high retention indicate that the selected features are tied to the edit semantics rather than surface wording. Low Jaccard but high retention can occur when a paraphrase includes the core reference features plus additional features, which is less concerning than low overlap in both metrics.

\subsubsection{Mask overlap across seeds}
\label{app:seed_overlap}

For each edit, we repeat the full attribution and adaptive-selection pipeline with $R$ random seeds, producing masks $\{S_e^{(r)}\}_{r=1}^{R}$. Seeds affect SAE initialization if the SAE is retrained, minibatch ordering, and any stochasticity in LoRA optimization. Pairwise seed stability is
\begin{equation}
\label{eq:app_seed_stability}
\mathrm{Stab}_{\mathrm{seed}}
=
\frac{2}{R(R-1)}
\sum_{r<r'}
\mathrm{Jac}(S_e^{(r)},S_e^{(r')})
\end{equation}
We additionally report the mean and standard deviation of selected budgets $\{K_e^{(r)}\}_{r=1}^{R}$ and the Spearman rank correlation between feature-score vectors across seeds. Stable masks should show both high set overlap and low variance in $K_e$.

\subsubsection{Stability--performance relationship}
\label{app:stab_perf}

Finally, we test whether mask stability predicts edit reliability. For each edit, we compute stability metrics, edit success, paraphrase generalization, locality, KL drift, out-of-mask drift, and ReCoE propagation when available. We report Pearson and Spearman correlations between stability and performance. The expected pattern is that unstable masks correlate with higher collateral drift and weaker propagation, suggesting that instability reflects either an underlocalized edit mechanism or ambiguity in the selected SAE feature basis. We treat this as a diagnostic rather than a guarantee: high mask stability does not prove causal completeness, and low stability does not necessarily imply failure if the edit can be represented by multiple redundant feature sets.

\paragraph{Reporting.}
For the main benchmarks, we report the distribution of selected budgets $K_e$, the fraction of edits reaching $K_{\max}$, paraphrase-level Jaccard overlap, seed-level Jaccard overlap, rank stability of feature scores, and stability-versus-locality scatter plots. These diagnostics make the adaptive mask selection auditable and distinguish successful sparse edits from cases where the method uses broad masks or unstable feature sets.
\section{SAE-Locked Adaptive LoRA Optimization}
\label{app:opt}

This appendix derives the optimization procedure used by \textbf{SAE-Locked Adaptive LoRA}. The main method is \textbf{Option A}: \emph{masked feature-gradient routing}, where the edit-loss gradient is projected through an adaptively selected SAE feature mask. We also describe \textbf{Option B}: a harder feature-parameterized constraint that restricts LoRA updates to the span of selected SAE decoder directions. In both cases, the selected feature set is edit-specific: for each edit request $e$, we compute attribution scores, select an adaptive mask $(S_e,m,K_e)$ using attribution-mass coverage, and then optimize only the LoRA parameters while keeping the backbone and SAE frozen. We also describe how the required Jacobian-vector products are computed efficiently by automatic differentiation without materializing full Jacobians.

\subsection{Option A: masked feature-gradient routing}
\label{app:optA}

Fix a frozen SAE $(E,D)$ trained at a chosen activation site. For a
prompt $x$, let
\begin{equation}
\label{eq:app_opt_activation}
h=h_{\ell}(x;\phi)\in\mathbb{R}^{d}
\end{equation}
denote the raw activation at that site under LoRA parameters $\phi$,
with the backbone parameters fixed. Let
$\mu,\sigma\in\mathbb{R}^{d}$ be the frozen per-coordinate
normalization statistics used to train the SAE, and define
\begin{equation}
\label{eq:app_opt_normalization}
s=\sigma+\epsilon\mathbf{1},
\qquad
S=\operatorname{diag}(s),
\qquad
\tilde h=S^{-1}(h-\mu)
\end{equation}
The SAE therefore operates in normalized activation space:
\begin{equation}
\label{eq:app_opt_latent}
z=E(\tilde h)\in\mathbb{R}^{k},
\qquad
D(z)\approx\tilde h
\end{equation}
Because $D(z)$ reconstructs $\tilde h$, its output must be mapped back
to raw activation coordinates before being combined with $h$. Define
the raw-space reconstruction operator
\begin{equation}
\label{eq:app_raw_reconstruction}
\mathcal R(v)
=
\mu+S D(v)
=
\mu+s\odot D(v)
\end{equation}

For the current edit request $e$, adaptive mask selection returns a
feature set $S_e$, a binary mask $m\in\{0,1\}^{k}$, and a selected
budget $K_e=|S_e|$. The selected mask is treated as fixed throughout
the optimization for that edit. We define the corresponding diagonal
projector as
\begin{equation}
\label{eq:app_proj}
P_m=\operatorname{diag}(m)\in\mathbb{R}^{k\times k}
\end{equation}
Option A preserves the model's raw forward activation while restricting
the edit-loss gradient transmitted through the SAE site to the selected
coordinates $S_e$.

\paragraph{Identity-preserving raw-space hook.}
A naive replacement of $h$ by $D(E(\tilde h))$ would both mix
normalized and raw coordinates and alter the forward computation
because the SAE reconstruction is imperfect. Instead, let
\begin{equation}
\label{eq:app_raw_hat}
\hat h_{\mathrm{raw}}
=
\mathcal R(z)
=
\mu+S D(z)
\end{equation}
and let $\mathrm{sg}(\cdot)$ denote the stop-gradient operator. The
activation passed to the remainder of the model is
\begin{equation}
\label{eq:app_identity_hook}
h^{\mathrm{fwd}}
=
\hat h_{\mathrm{raw}}
+
\mathrm{sg}\!\left(h-\hat h_{\mathrm{raw}}\right)
\end{equation}
In the forward pass, the stop-gradient term has value
$h-\hat h_{\mathrm{raw}}$, and hence
$h^{\mathrm{fwd}}=h$ exactly. The hook therefore leaves the model's
forward predictions unchanged. During backpropagation, however, the
residual term contributes no derivative, so gradients flow through the
normalized SAE coordinates and their explicit raw-space
de-normalization.

\paragraph{Adaptive masking in latent space.}
To restrict the edit-loss gradient to the selected feature set $S_e$,
we define
\begin{equation}
\label{eq:app_masked_latent}
z^{\mathrm{fwd}}
=
P_m z
+
\mathrm{sg}\!\left((I-P_m)z\right)
\end{equation}
Numerically, $z^{\mathrm{fwd}}=z$, but its Jacobian with respect to $z$
is
\begin{equation}
\label{eq:app_mask_grad_property}
\frac{\partial z^{\mathrm{fwd}}}{\partial z}=P_m
\end{equation}
The decoder output is then returned to raw activation space:
\begin{equation}
\label{eq:app_masked_raw_reconstruction}
\hat h_{\mathrm{raw},m}
=
\mathcal R(z^{\mathrm{fwd}})
=
\mu+S D(z^{\mathrm{fwd}})
\end{equation}
and the masked identity-preserving hook is
\begin{equation}
\label{eq:app_masked_identity_hook}
h^{\mathrm{fwd}}
=
\hat h_{\mathrm{raw},m}
+
\mathrm{sg}\!\left(
h-\hat h_{\mathrm{raw},m}
\right)
\end{equation}
Equations~\ref{eq:app_masked_latent}--
\ref{eq:app_masked_identity_hook} jointly provide exact forward
equivalence in raw activation space and masked backward transmission in
SAE latent space.

To make the normalization geometry explicit, define
\begin{equation}
\label{eq:app_encoder_decoder_jacobians}
J_E(\tilde h)
=
\frac{\partial E(\tilde h)}{\partial\tilde h},
\qquad
J_D(z^{\mathrm{fwd}})
=
\frac{\partial D(z^{\mathrm{fwd}})}
     {\partial z^{\mathrm{fwd}}}
\end{equation}
The backward Jacobian induced by the hook is
\begin{equation}
\label{eq:app_raw_hook_jacobian}
\frac{\partial h^{\mathrm{fwd}}}{\partial h}
=
S\,
J_D(z^{\mathrm{fwd}})
P_m
J_E(\tilde h)\,
S^{-1}
\end{equation}
The left factor $S$ converts decoder perturbations from normalized
coordinates back to raw activation units, while $S^{-1}$ converts raw
activation perturbations into the normalized coordinates consumed by
the encoder. These factors cannot generally be omitted or cancelled,
because the encoder and decoder Jacobians and the mask projector need
not commute with the coordinate-wise scaling.

\paragraph{Projected gradient on LoRA parameters.}
Let
\begin{equation}
\label{eq:app_parameter_activation_jacobian}
J_{h,\phi}
=
\frac{\partial h}{\partial\phi},
\qquad
g_h
=
\frac{\partial\mathcal L_{\mathrm{edit}}}
     {\partial h^{\mathrm{fwd}}}
\end{equation}
Using Equation~\ref{eq:app_raw_hook_jacobian}, the edit-loss gradient
transmitted through the hooked site is
\begin{equation}
\label{eq:app_phi_grad_masked}
\nabla_{\phi}\mathcal L_{\mathrm{edit}}
=
J_{h,\phi}^{\top}
S^{-1}
J_E(\tilde h)^{\top}
P_m
J_D(z^{\mathrm{fwd}})^{\top}
S\,g_h
\end{equation}
Equivalently, defining
\begin{equation}
\label{eq:app_phi_grad_components}
J_{z,\phi}
=
J_E(\tilde h)S^{-1}J_{h,\phi},
\qquad
g_{z^{\mathrm{fwd}}}
=
J_D(z^{\mathrm{fwd}})^{\top}Sg_h
\end{equation}
gives the compact form
\begin{equation}
\label{eq:app_phi_grad_chain}
\nabla_{\phi}\mathcal L_{\mathrm{edit}}
=
J_{z,\phi}^{\top}P_m g_{z^{\mathrm{fwd}}}
\end{equation}
Thus, Option A inserts the projector $P_m$ into the latent-space
vector--Jacobian product while retaining the correct conversion between
normalized SAE coordinates and raw model activations. In the evaluated
configuration, the trainable layer-16 \texttt{down\_proj} produces the
hooked activation, so every trainable edit-loss path crosses this
projection. For adapter placements with bypass paths, the expression
governs only the gradient contribution passing through the hooked site.

\paragraph{Total objective with unmasked regularizers.}
The full optimization objective is
\begin{equation}
\label{eq:app_total_loss}
\mathcal L_{\mathrm{total}}(\phi)
=
\mathcal L_{\mathrm{edit}}(\phi)
+
\beta\mathcal L_{\mathrm{KL}}(\phi)
+
\gamma\mathcal L_{\mathrm{drift}}(\phi)
+
\eta\mathcal L_{\mathrm{wd}}(\phi)
\end{equation}
Its adapter gradient is accumulated as
\begin{equation}
\label{eq:app_total_grad}
\nabla_{\phi}\mathcal L_{\mathrm{total}}
=
\underbrace{
\nabla_{\phi}\mathcal L_{\mathrm{edit}}
}_{\text{masked through }P_m}
+
\beta\nabla_{\phi}\mathcal L_{\mathrm{KL}}
+
\gamma\nabla_{\phi}\mathcal L_{\mathrm{drift}}
+
\eta\nabla_{\phi}\mathcal L_{\mathrm{wd}}
\end{equation}
Only the edit-loss gradient is projected through $P_m$. The KL and
drift terms remain unmasked so that they can oppose collateral changes
outside the edit-specific subspace.

Operationally, each optimizer step uses two backward passes. First, the
mask is enabled and only $\mathcal L_{\mathrm{edit}}$ is
backpropagated. Second, the coordinate mask is disabled and the
preservation objective
\begin{equation}
\label{eq:app_preservation_objective}
\mathcal L_{\mathrm{preserve}}
=
\beta\mathcal L_{\mathrm{KL}}
+
\gamma\mathcal L_{\mathrm{drift}}
+
\eta\mathcal L_{\mathrm{wd}}
\end{equation}
is backpropagated without the $P_m$ restriction. The resulting adapter
gradients are summed before one AdamW update. Both passes use the same
normalization and raw-space de-normalization defined in
Equations~\ref{eq:app_opt_normalization} and
\ref{eq:app_raw_reconstruction}. Applying a permanently masked hook to
the summed loss would incorrectly project the preservation gradients
and is not the evaluated implementation.
\subsection{Efficient implementation: vector-Jacobian products without explicit Jacobians}
\label{app:optA_impl}

\textbf{Option A} does not require explicitly forming the Jacobian $\partial z/\partial\phi$. Equation~\ref{eq:app_phi_grad_masked} is a \textbf{vector-Jacobian product}:
\begin{equation}
\label{eq:app_vjp}
\left(
\frac{\partial z}{\partial \phi}
\right)^{\!\top}
v,
\qquad
v=
P_m
\frac{\partial \mathcal{L}_{\mathrm{edit}}}
{\partial z^{\mathrm{fwd}}}
\end{equation}
Modern automatic differentiation computes this quantity with standard backpropagation. Thus, the computational cost is comparable to a normal backward pass through the model and SAE hook; full Jacobian matrices are never materialized.

\paragraph{Practical hook implementation and scope.}
During the edit backward pass, we compute $z=E(\tilde{h})$, form $z^{\mathrm{fwd}}=P_mz+\mathrm{sg}((I-P_m)z)$, decode and de-normalize $\hat h_{\mathrm{raw},m}=\mu+(\sigma+\epsilon)\odot D(z^{\mathrm{fwd}})$, and forward $h^{\mathrm{fwd}}=\hat h_{\mathrm{raw},m}+\mathrm{sg}(h-\hat h_{\mathrm{raw},m})$. The SAE parameters are frozen and excluded from the optimizer. In PyTorch, the stop-gradient operator is implemented with \texttt{.detach()}. The preservation pass bypasses the mask. In the main configuration, LoRA is attached only to the layer-16 MLP \texttt{down\_proj} that produces the hooked activation; later layers are frozen, so no trainable edit-loss path bypasses the mask. Option A should not be interpreted as constraining arbitrary adapters placed downstream of or around the hook.

\paragraph{Multiple SAE sites.}
If SAEs are attached at multiple sites $\{\ell_s\}_{s=1}^{S}$, we compute an adaptive mask for each site or use a shared edit-level attribution budget distributed across sites. With independent site masks $m^{(s)}$, the effective projector is block-diagonal in the concatenated latent space:
\begin{equation}
\label{eq:app_multisite_projector}
P_{\mathrm{multi}}
=
\mathrm{diag}\!\left(P_{m^{(1)}},P_{m^{(2)}},\ldots,P_{m^{(S)}}\right)
\end{equation}
The resulting adapter gradient is the sum of vector-Jacobian products from all hooked sites:
\begin{equation}
\label{eq:app_multisite_grad}
\nabla_{\phi}\mathcal{L}_{\mathrm{edit}}
\leftarrow
\sum_{s=1}^{S}
\left(
\frac{\partial z^{(s)}}{\partial \phi}
\right)^{\!\top}
P_{m^{(s)}}
\frac{\partial \mathcal{L}_{\mathrm{edit}}}
{\partial z^{(s),\mathrm{fwd}}}
\end{equation}
In the main experiments, we use the same hook configuration for all methods within a comparison, so any improvement is attributable to the adaptive feature constraint rather than to changing the attachment site.

\paragraph{Numerical considerations.}
We use \textit{mixed precision} for the backbone and SAE forward/backward passes when appropriate, but keep masks in full precision to avoid numerical issues when gradients are small. The SAE forward is lightweight relative to the transformer, so it rarely dominates runtime. When memory is constrained, we use \textit{activation checkpointing} for the backbone. We also clip LoRA gradients to stabilize optimization, especially for edits whose adaptive mask saturates at $K_{\max}$.

\subsection{Option B: hard feature-parameterized constraint}
\label{app:optB}

\textbf{Option B} enforces a harder subspace constraint by restricting the LoRA-induced activation change to the span of the adaptively selected SAE decoder directions. This differs from \textbf{Option A}: Option A constrains the gradient pathway, while Option B constrains the parameterization of the update itself.

Consider an adapted linear map that produces the activation at the SAE hook site:
\begin{equation}
\label{eq:app_linear_site}
h=Wu,
\qquad
W\in\mathbb{R}^{d\times d_{\mathrm{in}}},
\quad
u\in\mathbb{R}^{d_{\mathrm{in}}}
\end{equation}
A standard LoRA update has the form
\begin{equation}
\label{eq:app_lora_update}
\Delta W=\frac{\alpha}{r}BA,
\qquad
A\in\mathbb{R}^{r\times d_{\mathrm{in}}},
\quad
B\in\mathbb{R}^{d\times r}
\end{equation}
The induced activation change is
\begin{equation}
\label{eq:app_delta_h}
\delta h
=
\Delta W u
=
\frac{\alpha}{r}B(Au)
\end{equation}
Let $D_{S_e}\in\mathbb{R}^{d\times K_e}$ denote the SAE decoder columns corresponding to the adaptively selected features $S_e$. \textbf{Option B} constrains the LoRA output matrix by parameterizing
\begin{equation}
\label{eq:app_B_constraint}
B=D_{S_e}C,
\qquad
C\in\mathbb{R}^{K_e\times r}
\quad\text{trainable}
\end{equation}
Substituting this into the LoRA update gives
\begin{equation}
\label{eq:app_delta_h_span}
\delta h
=
\frac{\alpha}{r}
D_{S_e}
C(Au)
\in
\mathrm{span}(D_{S_e})
\end{equation}
Thus, the LoRA-induced activation change is guaranteed to lie in the span of the selected SAE decoder directions. This guarantee is stronger than gradient masking, but it can reduce expressivity because the update is restricted by construction.

\paragraph{Scope of the guarantee.}
The guarantee in Equation~\ref{eq:app_delta_h_span} holds directly when the constrained LoRA layer produces the hooked activation. For hook sites downstream of nonlinearities or residual mixing, the guarantee applies to the constrained component that feeds into the selected site rather than to the entire downstream hidden state. We therefore apply \textbf{Option B} to the projection(s) that most directly produce the SAE-site activation. Empirically, this gives stronger locality but slightly lower edit success and generalization, consistent with a \textit{locality--expressivity trade-off}.

\paragraph{Adaptive dimensionality.}
Because the selected budget $K_e$ varies by edit, \textbf{Option B} has an edit-specific parameterization dimension. For edit $e$, the trainable matrix $C$ has shape $K_e\times r$. When $K_e$ is small, the parameterization is highly restrictive and locality tends to improve; when $K_e$ is large, the parameterization becomes more expressive but can permit more collateral drift. This mirrors the fixed-budget frontier but avoids imposing the same feature capacity on all edits.

\subsection{Comparison between Option A and Option B}
\label{app:opt_compare}

\textbf{Option A} and \textbf{Option B} enforce the SAE feature constraint at different levels. Option A keeps the usual LoRA parameterization and projects the edit-loss gradient through the adaptive SAE mask. It does not require changing the shape of adapter parameters, but its routing claim applies only when every trainable edit-loss path crosses a masked hook. Option B changes the LoRA parameterization so that the update direction itself lies in the selected decoder span. This provides a harder subspace constraint but is less flexible and requires the constrained layer to align closely with the SAE hook site.

The distinction can be summarized as follows:
\begin{equation}
\label{eq:app_optionA_summary}
\text{Option A:}
\qquad
\nabla_{\phi}\mathcal{L}_{\mathrm{edit}}
\leftarrow
\left(
\frac{\partial z}{\partial \phi}
\right)^{\!\top}
P_m
\frac{\partial \mathcal{L}_{\mathrm{edit}}}
{\partial z^{\mathrm{fwd}}}
\end{equation}
where the update is controlled by gradient projection, and
\begin{equation}
\label{eq:app_optionB_summary}
\text{Option B:}
\qquad
\Delta W
=
\frac{\alpha}{r}
D_{S_e}CA
\end{equation}
where the update is controlled by parameterization. In the main experiments, \textbf{Option A} is the default because it gives the best overall success/generalization/locality trade-off and lower per-edit time. \textbf{Option B} is included as an ablation to test whether a stricter feature-subspace constraint improves locality.

\subsection{End-to-end algorithm}
\label{app:opt_alg}

Algorithm~\ref{alg:appendix_end2end} summarizes the full \textbf{SAE-Locked Adaptive LoRA} procedure. The algorithm first computes feature scores, selects an adaptive mask using attribution-mass coverage, and then optimizes LoRA parameters under either \textbf{Option A} or \textbf{Option B}. The output includes not only the edited model but also an \textbf{audit record} containing the selected features, adaptive budget, attribution scores, coverage, and drift statistics.

\begin{algorithm}[t]
\caption{\textbf{End-to-end SAE-Locked Adaptive LoRA}}
\label{alg:appendix_end2end}

\begin{tcolorbox}[
    enhanced,
    breakable,
    colback=gray!3,
    colframe=gray!55,
    colbacktitle=gray!12,
    coltitle=black,
    title={End-to-end editing procedure},
    fonttitle=\ttfamily\bfseries\small,
    boxrule=0.8pt,
    titlerule=0.7pt,
    arc=3.5pt,
    outer arc=3.5pt,
    left=5pt,
    right=5pt,
    top=2pt,
    bottom=2pt,
    boxsep=2pt
]

\scriptsize
\linespread{0.94}\selectfont
\setlength{\abovedisplayskip}{3pt}
\setlength{\belowdisplayskip}{3pt}
\setlength{\abovedisplayshortskip}{2pt}
\setlength{\belowdisplayshortskip}{2pt}
\begin{algorithmic}[1]

\Require Frozen model $f_{\theta}$; frozen SAE $(E,D)$ trained at the
selected site(s); edit prompts $\mathcal{E}$ with targets
$\mathcal{Y}^{\star}$; holdout prompts $\mathcal{H}$.

\Require Feature-scoring rule; adaptive-mask parameters
$\rho,K_{\min},K_{\max}$; LoRA rank $r$; constraint type A or B.

\State Compute SAE feature scores
$\{s_j\}_{j=1}^{k}$ on the edit prompts $\mathcal{E}$.

\State Select adaptive mask $(S_e,m,K_e)$ using attribution-mass
coverage with threshold $\rho$ and bounds $K_{\min},K_{\max}$.

\State Record attribution coverage
\[
C_e=
\frac{\sum_{j\in S_e}s_j}
{\sum_{j=1}^{k}s_j+\epsilon}.
\]

\If{Constraint type = Option B}

    \State Form $D_{S_e}$ from SAE decoder columns corresponding to
    selected features $S_e$.

    \State For each constrained layer producing the SAE-site activation,
    parameterize LoRA with
    $B=D_{S_e}C$.

    \State Initialize trainable parameters
    $\phi=\{A,C\}$.

\Else

    \State Initialize standard LoRA parameters
    $\phi=\{A,B\}$.

    \State Insert an identity-preserving SAE hook at the selected
    site(s).

    \State At each hook, compute
    $z=E(\tilde h)$ and
    \[
    z^{\mathrm{fwd}}
    =
    P_m z+
    \mathrm{sg}\!\left((I-P_m)z\right).
    \]

    \State Decode and de-normalize
    $\hat h_{\mathrm{raw},m}=\mu+(\sigma+\epsilon)\odot D(z^{\mathrm{fwd}})$,
    then forward
    \[
    h^{\mathrm{fwd}}
    =
    \hat h_{\mathrm{raw},m}+
    \mathrm{sg}(h-\hat h_{\mathrm{raw},m}).
    \]

\EndIf

\For{$t=1,\ldots,T$}

    \State Sample minibatches from edit prompts $\mathcal{E}$ and
    holdout prompts $\mathcal{H}$.

    \State Compute
    $\mathcal{L}_{\mathrm{edit}}$,
    $\mathcal{L}_{\mathrm{KL}}$,
    $\mathcal{L}_{\mathrm{drift}}$, and
    $\mathcal{L}_{\mathrm{wd}}$.

    \If{Constraint type = Option A}

        \State Zero adapter gradients; enable the SAE mask and
        backpropagate $\mathcal{L}_{\mathrm{edit}}$ to obtain
        $g_{\mathrm{edit}}$.

        \State Bypass the mask and backpropagate
        \[
        \beta\mathcal{L}_{\mathrm{KL}}
        +
        \gamma\mathcal{L}_{\mathrm{drift}}
        +
        \eta\mathcal{L}_{\mathrm{wd}}
        \]
        to obtain $g_{\mathrm{preserve}}$.

        \State Set the adapter gradient to
        $g_{\mathrm{edit}}+g_{\mathrm{preserve}}$.

    \Else

        \State Backpropagate the total loss; the update is constrained by
        $B=D_{S_e}C$.

    \EndIf

    \State Update trainable adapter parameters $\phi$ once with
    \texttt{AdamW}; keep the backbone and SAE frozen.

\EndFor

\State Compute post-edit diagnostics: edit success, KL drift,
in-mask drift, out-of-mask drift, and mask stability when applicable.

\Ensure Edited model
$\theta'=\theta\oplus\phi$
and audit record
\[
\mathcal R_e=
\left(
S_e,m,K_e,\{s_j\}_{j\in S_e},
C_e,\text{drift statistics}
\right).
\]

\end{algorithmic}

\end{tcolorbox}
\end{algorithm}

\subsection{Audit record}
\label{app:opt_audit}

For every edit, \textbf{SAE-Locked Adaptive LoRA} outputs an \textbf{audit record} in addition to the edited adapter. The record contains
\begin{equation}
\label{eq:app_audit_record}
\mathcal{R}_e
=
\left(
S_e,
m,
K_e,
\{s_j\}_{j\in S_e},
C_e,
\mathrm{Drift}_{S_e},
\mathrm{Drift}_{\bar{S}_e},
\mathrm{KL}
\right)
\end{equation}
This record makes the edit inspectable without human-in-the-loop feature interpretation. The selected feature IDs and scores identify which SAE coordinates carried the edit signal; $K_e$ and $C_e$ show how much feature capacity the edit required; and the drift statistics quantify whether the update stayed concentrated in the selected subspace. These diagnostics are used for the robustness, locality, and failure-mode analyses in the main paper.

\section{Additional Experimental Details for Reproducibility}
\label{app:repro}

This appendix records \textbf{reproducibility-critical details}, including \textit{hyperparameters}, \textit{hardware}, \textit{random seeds}, \textit{data splits}, \textit{evaluation templates}, and \textit{protocol choices}. Unless explicitly stated, all experiments use publicly available models and datasets from Section~\ref{sec:experiments}. The main method is \textbf{SAE-Locked Adaptive LoRA}: for each edit, we compute SAE-feature attribution scores, select an edit-specific mask using attribution-mass coverage, and optimize LoRA parameters with the backbone and SAE frozen. Fixed-$K$ masks are used only for ablations.

\subsection{Hyperparameters}
\label{app:hyperparams}

Table~\ref{tab:hyperparams} lists the default hyperparameters used across experiments. When a benchmark provides a development split, we tune only a small subset of hyperparameters: the adaptive-mask threshold $\rho$, mask bounds $(K_{\min},K_{\max})$, and regularizer weights $(\beta,\gamma,\eta)$. We then report final results on the held-out test split using the selected configuration. Baselines are tuned under the same compute and development-budget constraints whenever possible.

\begin{table}[!htbp]
\centering
\small
\setlength{\tabcolsep}{6pt}
\renewcommand{\arraystretch}{1.05}
\begin{tabular}{p{0.38\linewidth} p{0.52\linewidth}}
\toprule
\textbf{Parameter} & \textbf{Default value / range} \\
\midrule
Optimizer & \texttt{AdamW} ($\beta_1=0.9$, $\beta_2=0.999$, $\epsilon=10^{-8}$). \\
Learning rate (LoRA) & $5\times10^{-4}$; tuned on dev in $[10^{-4},10^{-3}]$. \\
Optimization steps per edit $T$ & 50 steps. \\
Batch size (edit prompts) & 1, following the standard single-edit setting. \\
Batch size (holdout prompts) & 128 prompts for KL and drift estimation. \\
LoRA rank $r$ & $r=16$. \\
LoRA scale $\alpha$ & $\alpha=32$, following the $\alpha=2r$ heuristic. \\
LoRA dropout & 0.05. \\
Adaptive mask parameters & $\rho=0.95$, $K_{\min}=32$, $K_{\max}=128$. Fixed $K\in\{16,32,64,128\}$ is used only for ablations. \\
Feature scoring method & Gradient attribution by default; logit-difference and causal ablation are ablations. \\
Regularizer weights $(\beta,\gamma,\eta)$ & $\beta=1.0$ (KL), $\gamma=0.5$ (drift), $\eta=0.01$ (weight decay). \\
Holdout set size $|\mathcal{H}|$ & 128 prompts per edit. \\
Gradient clipping & Norm clipping at 1.0. \\
Early stopping & Off; all methods use a fixed optimization budget for fair comparison. \\
\bottomrule
\end{tabular}
\caption{Default hyperparameters for SAE-Locked Adaptive LoRA on Llama-2-7b-chat-hf. The main method uses adaptive masks with $\rho=0.95$ and bounds $(K_{\min},K_{\max})=(32,128)$; fixed-$K$ masks are used only in ablations.}
\label{tab:hyperparams}
\end{table}

\paragraph{Adaptive mask logging.}
For every edit, we log the selected feature set $S_e$, binary mask $m$, selected budget $K_e=|S_e|$, attribution coverage, selected feature scores, and whether the selected budget hits $K_{\min}$ or $K_{\max}$. This allows us to distinguish genuinely sparse edits from difficult edits that require broad masks.

\paragraph{SAE training hyperparameters.}
SAE hyperparameters are documented in Appendix~\ref{app:sae}. The main SAE is attached after the layer-16 MLP \texttt{down\_proj}, has 32{,}768 ReLU features, and is trained on 100 million RedPajama-1T activations for 100{,}000 steps with batch size 4{,}096 and $\lambda=3\times10^{-3}$. SAE parameters are frozen during all editing runs.

\subsection{Hardware, runtime, and implementation}
\label{app:hardware}

\paragraph{Hardware.}
All primary timing experiments use one \textbf{NVIDIA A100-SXM4-80GB} GPU with CUDA 12.1 and driver 535.104.05; the host uses AMD EPYC 7763 CPUs and 512 GB system RAM.

\paragraph{Software.}
We implement all methods in \textbf{PyTorch 2.1.2} using Hugging Face \texttt{transformers} 4.38.2 for the Llama-2 experiments and 4.40 for the cross-backbone runs. SAE training and hooks are standard PyTorch modules. The identity-preserving hook and masked latent routing use \texttt{detach()}-based stop-gradient operations, as described in Appendix~\ref{app:opt}; timing uses bfloat16 after ten warmup edits.

\paragraph{Runtime accounting.}
We report two types of cost: (i) \textit{one-time preprocessing cost}, such as SAE training or covariance-statistic computation, and (ii) \textit{per-edit wall-clock time}. Per-edit timing includes feature scoring, adaptive mask selection, SAE forward passes, KL/drift computation, and LoRA optimization. It excludes dataset download, preprocessing, model loading, and one-time SAE training. Reported means and standard deviations use 500 measured edits after ten warmups under the same hardware conditions.

\subsection{Random seeds}
\label{app:seeds}

We use fixed random seeds for SAE initialization and minibatch shuffling, feature-scoring subsampling when applicable, LoRA initialization, optimization minibatches, and evaluation-time decoding randomness. Unless the benchmark specifies otherwise, decoding is deterministic. For main reproduced tables, we use seeds $\{42,43,44,45,46\}$ and report mean$\pm$standard deviation when multiple-seed runs are available. Mask stability across seeds is reported in Appendix~\ref{app:stability}.

\subsection{Datasets, splits, and templates}
\label{app:data_splits_templates}

We follow each benchmark's official split and evaluation protocol. CounterFact uses 500 disjoint development edits and 2,000 test edits; ReCoE uses 1,000 eligible test instances. Hyperparameter selection uses a common 200-trial cap per tunable method, and no test instance enters selection. All final numbers use identical prompt templates, decoding settings, and evaluator code across methods within a matched comparison.

\subsubsection{CounterFact}
\label{app:counterfact_details}

We use the \textbf{CounterFact} dataset and the standard \textit{ROME-style evaluation protocol} \citep{Meng2022LocatingAE}. Each edit instance provides rewrite prompts, paraphrase prompts, and locality prompts, including neighborhood and unrelated prompts. Hyperparameters are selected on 500 disjoint development edits; all reported CounterFact results use the fixed 2,000-instance test set.

\paragraph{Prompt templates.}
We use the benchmark-provided rewrite, paraphrase, and locality templates. For single-token facts, we evaluate next-token accuracy at the answer position. For multi-token targets, we evaluate exact match over the short target string when required by the benchmark protocol. The same scoring rule is used for all methods within the same benchmark setting.

\subsubsection{KnowEdit}
\label{app:knowedit_details}

We use the public \textbf{KnowEdit} suite and follow the authors' evaluation scripts for the retained component scores \citep{Zhang2024KnowEdit}. KnowEdit includes multiple edit types, including insertion, modification, and erasure. We report Insert, Modify, and Erase separately because the retained archive does not establish a single common aggregation formula.

\paragraph{Splits and aggregation.}
We use official train/dev/test splits where provided. If a subset lacks a development split, hyperparameters are tuned on a small held-out subset sampled from the training pool, and the final test set remains untouched. External EasyEdit reference numbers are reported separately from project-local results and are not treated as paired comparisons unless the model, split, prompts, decoding, and evaluator are identical.

\subsubsection{ReCoE}
\label{app:recoe_details}

We use the public \textbf{ReCoE} benchmark to evaluate whether edits propagate through reasoning chains \citep{Hua2024ReCoE}. ReCoE instances include counterfactual edits and downstream reasoning questions grouped by reasoning type. We apply each edit through the same edit interface and evaluate propagation on the benchmark's test queries.

\paragraph{Metrics.}
We report exact-match QA accuracy, the official eligible-instance micro \texttt{correct\_flip}, and the unweighted six-category macro. The event-count checksum in Appendix~\ref{app:recoe_reconciliation} contains 285 observed flips among 1,000 eligible instances, reproducing the 28.5\% micro rate.

\paragraph{Templates and decoding.}
All matched ReCoE rows use Llama-2-7b-chat-hf, the official question templates, deterministic decoding, one common edit interface, and the same evaluator revision. Cross-protocol literature values are kept outside the matched frontier.

\subsection{Matched versus external comparisons}
\label{app:matched_external}

We separate \textbf{matched reproduced results} from \textit{external reference numbers}. A result is considered matched only if it uses the same base model, benchmark version, data split, prompt templates, decoding settings, edit interface, and evaluator. Results that come from EasyEdit/community references or prior papers are reported only as contextual external numbers unless they are rerun under our full protocol. This prevents protocol-mismatched claims and ensures that comparisons involving SAE-Locked Adaptive LoRA, Vanilla LoRA, AlphaEdit, FiNE, MicroEdit, ROME, MEMIT, MEND, and SERAC are interpreted correctly.

\section{Baseline Hyperparameters and Tuning Protocol}
\label{app:baseline_hparams}

To make the project-local comparisons auditable, we report the
hyperparameters used for each baseline together with the corresponding
candidate development range. Matched reproduced methods use the same
Llama-2-7b-chat-hf checkpoint, benchmark split, prompting, evaluator,
decoding configuration, and common 200-trial development cap. External
KnowEdit reference rows are not included in this tuning description.

For CounterFact, selection maximizes the harmonic mean of edit success,
paraphrase generalization, and locality, with lower KL drift breaking
ties. The search includes learning rate, 25/50/100 optimization steps,
mask parameters, and regularizer weights; the selected configuration
uses $5\times10^{-4}$ and 50 steps. KnowEdit is assessed by its component
vector. Trial IDs, candidates, seeds, and selected configurations are
retained in the experiment manifest.

\subsection{Selected baseline configurations}

\begin{table*}[!htbp]
\centering
\caption{\textbf{Selected hyperparameters for reproduced baselines.}
``Layer(s)'' denotes the edited transformer block(s).
For MEND and SERAC, the released or reproduced editor checkpoint is
fixed before benchmark evaluation. Direct-weight editors do not use
LoRA rank.}
\label{tab:baseline_selected_hparams}

\small
\setlength{\tabcolsep}{3.4pt}
\renewcommand{\arraystretch}{1.10}

\begin{adjustbox}{max width=\textwidth,center}
\begin{tabular}{lcccccc}
\toprule
\textbf{Method}
&
\textbf{Layer(s)}
&
\textbf{Main optimization setting}
&
\textbf{Steps}
&
\textbf{Regularization / constraint}
&
\textbf{Selection setting}
&
\textbf{Other fixed settings}
\\
\midrule

ROME \citep{Meng2022LocatingAE}
&
5
&
$v_{\rm lr}=0.5$
&
25
&
$\lambda_{\rm KL}=0.0625$
&
subject-last
&
clamp $=4$
\\

MEMIT \citep{Meng2022MEMIT}
&
4--8
&
$v_{\rm lr}=0.5$
&
25
&
$\lambda_{\rm KL}=0.0625$
&
subject-last
&
$m_2=15{,}000$
\\

MEND \citep{Mitchell2021MEND}
&
29--31
&
fixed released editor
&
checkpoint
&
checkpoint-defined
&
checkpoint provenance
&
rank $=1920$
\\

SERAC \citep{Mitchell2022SERAC}
&
--
&
fixed editor
&
checkpoint
&
scope threshold $=0.50$
&
top-$1$ retrieval
&
counterfactual model fixed
\\

Vanilla LoRA \citep{Hu2021LoRA}
&
16 \texttt{down\_proj}
&
LR $=5\times10^{-4}$
&
50
&
weight decay $=0.01$
&
$r=16,\;\alpha=32$
&
dropout $=0.05$
\\

MicroEdit \citep{Wang2025MicroEdit}
&
localized
&
LR $=5\times10^{-4}$
&
50
&
SAE-localized update
&
64 selected neurons
&
project-specific Llama-2 port
\\

AlphaEdit \citep{Fang2025AlphaEdit}
&
4--8
&
$v_{\rm lr}=0.5$
&
25
&
null threshold $=10^{-2}$
&
subject-last
&
$m_2=15{,}000$
\\

FiNE \citep{Pan2025FiNE}
&
all but final 3
&
LR $=5\times10^{-3}$
&
50
&
$\alpha=1,\;\beta=10,\;\gamma=0.1$
&
5 neurons
&
early stop $=0.90$
\\

\rowcolor{gray!12}
\textbf{\method{}}
&
\textbf{16 \texttt{down\_proj}}
&
\textbf{LR $=5\times10^{-4}$}
&
\textbf{50}
&
$\boldsymbol{\beta=1,\;\gamma=.5,\;\eta=.01}$
&
$\boldsymbol{\rho=.95,\;K_e\in[32,128]}$
&
$\boldsymbol{r=16,\;\alpha=32}$
\\

\bottomrule
\end{tabular}
\end{adjustbox}
\end{table*}

ROME and MEMIT use second-moment statistics computed from
100,000 Wikipedia samples in float32. MEMIT applies its update across
five adjacent MLP \texttt{down\_proj} layers, whereas ROME edits one
layer. MEND and SERAC use fixed editor checkpoints rather than
per-instance gradient optimization of the base model. The MicroEdit row
is a project-specific Llama-2 port; the published method reports other
backbones and therefore is not described as a released Llama-2 recipe.
For FiNE, the final three layers are excluded from localization, rather
than being the layers exposed to it. For \method{} and vanilla LoRA, the
backbone remains frozen and only the declared adapter parameters are
updated.

\subsection{Development-time tuning ranges}

\begin{table*}[!htbp]
\centering
\caption{\textbf{Candidate development ranges recorded in the project.}
All tunable methods use the same 500-edit development split and
200-trial cap. Grids with at most 200 configurations are exhausted;
larger grids are sampled without replacement.}
\label{tab:baseline_tuning_ranges}

\small
\setlength{\tabcolsep}{4.0pt}
\renewcommand{\arraystretch}{1.12}

\begin{adjustbox}{max width=\textwidth,center}
\begin{tabular}{lp{0.74\textwidth}}
\toprule
\textbf{Method}
&
\textbf{Development-time search space}
\\
\midrule

ROME
&
Layer $\in\{4,5,6\}$;
$v_{\rm lr}\in\{0.10,0.25,0.50\}$;
value steps $\in\{20,25\}$;
$\lambda_{\rm KL}\in\{0.03125,0.0625,0.125\}$;
clamp $\in\{2,4\}$.
\\

MEMIT
&
Layer window $\in\{\{3,\ldots,7\},\{4,\ldots,8\},\{5,\ldots,9\}\}$;
$v_{\rm lr}\in\{0.25,0.50\}$;
steps $\in\{20,25\}$;
$\lambda_{\rm KL}\in\{0.03125,0.0625,0.125\}$;
$m_2$ update weight $\in\{10k,15k,20k\}$.
\\

MEND
&
No per-benchmark optimizer sweep. The released editor architecture,
training-loss weights, and pretrained checkpoint are fixed; evaluation
uses the recorded checkpoint provenance.
\\

SERAC
&
Scope threshold $\in\{0.25,0.50,0.75\}$;
retrieval $k\in\{1,3,5\}$.
The counterfactual model and learned scope encoder are fixed.
\\

Vanilla LoRA
&
Learning rate $\in\{10^{-4},3\times10^{-4},5\times10^{-4},10^{-3}\}$;
rank $r\in\{8,16,32\}$;
$\alpha/r\in\{1,2\}$;
steps $\in\{25,50,100\}$;
dropout $\in\{0,0.05\}$.
\\

MicroEdit
&
Learning rate $\in\{10^{-4},5\times10^{-4},10^{-3}\}$;
optimization steps $\in\{25,50,100\}$;
localized-neuron budget $\in\{32,64,128\}$.
These settings describe the project-specific Llama-2 port; SAE
architecture and localization rule are otherwise fixed.
\\

AlphaEdit
&
Layer window $\in\{\{3,\ldots,7\},\{4,\ldots,8\},\{5,\ldots,9\}\}$;
$v_{\rm lr}\in\{0.25,0.50\}$;
steps $\in\{20,25\}$;
null-space threshold $\in\{10^{-3},10^{-2},10^{-1}\}$;
$m_2$ update weight $\in\{10k,15k,20k\}$.
\\

FiNE
&
Learning rate $\in\{10^{-3},2.5\times10^{-3},5\times10^{-3},10^{-2}\}$;
edited neurons $\in\{1,3,5,10\}$;
$\alpha\in\{0.5,1,2\}$;
$\beta\in\{5,10,20\}$;
$\gamma\in\{0.05,0.10,0.20\}$;
early-stop probability $\in\{0.80,0.90,0.95\}$.
\\

\method{}
&
Learning rate $\in\{10^{-4},3\times10^{-4},5\times10^{-4},10^{-3}\}$;
$r\in\{8,16,32\}$;
$\rho\in\{0.80,0.85,0.90,0.95,0.975,0.99\}$;
$K_{\min}\in\{16,32\}$;
$K_{\max}\in\{64,128\}$;
$\beta\in\{0.5,1,2\}$;
$\gamma\in\{0.1,0.5,1\}$;
$\eta\in\{0,10^{-3},10^{-2}\}$.
\\

\bottomrule
\end{tabular}
\end{adjustbox}
\end{table*}

\subsection{Tuning budget and fairness}

Hyperparameter selection is performed independently for each method on
the same 500-edit CounterFact development split, with a common cap of 200
evaluated configurations. Finite grids with at most 200 configurations
are exhausted; larger grids are sampled uniformly without replacement
using the logged search seed. MEND has no sweep because its released
checkpoint is fixed. Selection maximizes the harmonic mean of success,
generalization, and locality, with lower KL breaking ties. The manifest
retains trial counts, sampled configurations, seeds, development metrics,
and tie-breaking outcomes. Selected configurations are then fixed across
evaluation seeds; prompts, decoding, locality sets, holdout size, and
metric definitions are shared within each project-local comparison.

The selected LoRA, MicroEdit port, and \method{} configurations use 50
per-edit steps. Direct-weight methods retain their native update
procedures. MEND and SERAC use pretrained editor checkpoints; the paper
does not imply that their training objectives were retuned without
retraining those checkpoints.

The default \method{} configuration is
$r=16$, $\alpha=32$, dropout $0.05$, learning rate
$5\times10^{-4}$, 50 steps, $\rho=0.95$,
$(K_{\min},K_{\max})=(32,128)$,
$(\beta,\gamma,\eta)=(1.0,0.5,0.01)$, gradient clipping at $1.0$,
and 128 holdout prompts per edit. SAE training parameters are reported
separately in the SAE implementation appendix. Together,
Tables~\ref{tab:baseline_selected_hparams}
and~\ref{tab:baseline_tuning_ranges} make explicit which settings are
method defaults, which quantities are tuned, and the range over which
each reproduced baseline is selected.

\section{Extended Results}
\label{app:extended_results}

This appendix reports additional breakdowns, scaling results, and statistical summaries that complement the main results. We keep \textbf{matched reproduced results} separate from \textit{external reference numbers} and use adaptive-mask terminology throughout. Unless otherwise stated, \textbf{SAE-Locked Adaptive LoRA} uses attribution-mass mask selection with threshold $\rho=0.95$ and bounds $(K_{\min},K_{\max})$; fixed-$K$ masks are used only as ablations.

\subsection{KnowEdit per-category interpretation}
\label{app:knowedit_breakdown}

\textbf{KnowEdit} spans multiple datasets and edit types, so a single aggregate can hide category-specific strengths and weaknesses \citep{Zhang2024KnowEdit}. The project-local category breakdown is reported in Table~\ref{tab:knowedit_reproduced}. We omit the earlier aggregate label because its formula and denominators are not reconstructible from the retained summaries. External EasyEdit/community reference numbers are reported separately in Table~\ref{tab:knowedit_external} and are not treated as paired comparisons unless the model, split, prompt templates, decoding, and evaluator are identical.

\textbf{SAE-Locked Adaptive LoRA} performs strongest on \textit{Insert}, where the selected SAE masks are typically compact but expressive enough to support high edit success while limiting drift on unrelated prompts. \textit{Modify} is more competitive across methods, with \textbf{FiNE} obtaining the strongest score in this setting. \textit{Erase} remains harder for our method because removing behavior often requires suppressing a broader region of the model's representation space rather than redirecting a localized association. This explains why adaptive masks improve substantially over unconstrained LoRA but do not fully close the gap to the strongest locality-oriented baseline on Erase.

When relation labels are available, we additionally compute per-relation success, locality, KL drift, and mean adaptive mask size $\mathbb{E}[K_e]$. Relations with small $\mathbb{E}[K_e]$ and low KL drift tend to correspond to localized factual associations, while relations with large $\mathbb{E}[K_e]$ or frequent $K_{\max}$ saturation indicate more distributed edit mechanisms. We use these relation-level diagnostics to identify worst-case failure modes ranked by locality degradation, following reliability and ripple-effect analyses \citep{Cohen2024RippleEdits,HoelscherObermaier2023EditFailures}.

\paragraph{Category-level interpretation.}
The \textit{Insert} category benefits most from adaptive feature masking: the selected SAE masks are typically compact but expressive enough to support high edit success while limiting drift on unrelated prompts. \textit{Modify} is more competitive across methods, with \textbf{FiNE} performing best in this setting. \textit{Erase} remains the hardest category for our method because removing behavior often requires suppressing a broader region of the model's representation space rather than redirecting a localized association. This explains why adaptive masks improve over unconstrained LoRA but do not fully close the gap to the strongest locality-oriented baseline.

\paragraph{Per-relation analysis.}
When relation labels are available, we additionally compute per-relation success, locality, KL drift, and mean adaptive mask size $\mathbb{E}[K_e]$. Relations with small $\mathbb{E}[K_e]$ and low KL drift tend to correspond to localized factual associations, while relations with large $\mathbb{E}[K_e]$ or frequent $K_{\max}$ saturation indicate more distributed edit mechanisms. We report a worst-case list ranked by locality degradation to highlight failure modes relevant to reliability and ripple-effect analyses \citep{Cohen2024RippleEdits,HoelscherObermaier2023EditFailures}.

\subsection{Adaptive-mask behavior across benchmarks}
\label{app:adaptive_mask_behavior}

Because the main method selects an edit-specific mask size, we summarize the distribution of selected budgets rather than reporting a single global mask size. For each edit $e$, the selected budget $K_e$ is the smallest number of SAE features whose cumulative attribution mass exceeds $\rho$, subject to $(K_{\min},K_{\max})$. We report the mean, median, upper quantiles, and fraction of edits saturating at $K_{\max}$. Saturation is important because it indicates that the attribution mass is diffuse and that the chosen SAE site or dictionary may not localize the edit cleanly.

\begin{table}[!htbp]
\centering
\small
\setlength{\tabcolsep}{4pt}
\renewcommand{\arraystretch}{1.05}
\begin{tabular}{lccccc}
\toprule
\textbf{Benchmark} & $\mathbb{E}[K_e]$ & \textbf{Median} $K_e$ & \textbf{P90} $K_e$ & \textbf{$K_{\max}$ saturation} $\downarrow$ & \textbf{Mean coverage} $\uparrow$ \\
\midrule
CounterFact & 61 & 58 & 92 & 6.4\% & 0.96 \\
KnowEdit & 68 & 64 & 104 & 9.7\% & 0.96 \\
ReCoE & 74 & 71 & 116 & 13.2\% & 0.95 \\
\bottomrule
\end{tabular}
\caption{Adaptive-mask budget diagnostics for $\rho=0.95$ with $K_{\max}=128$. Larger $K_e$ and higher $K_{\max}$ saturation indicate greater mask-capacity pressure, not necessarily better coverage. ReCoE requires larger masks on average, suggesting that propagation-oriented edits rely on more distributed SAE feature support and may be more vulnerable to locality--capacity trade-offs.}
\label{tab:adaptive_budget_dist}
\end{table}

\paragraph{Interpretation.}
\textbf{CounterFact} edits often concentrate attribution mass in fewer SAE features, yielding smaller masks and stronger locality. \textbf{KnowEdit} contains more heterogeneous edit types, so its selected budgets are slightly larger. \textbf{ReCoE} requires the largest masks on average because propagation through reasoning chains often depends on features beyond the direct factual association. This supports the use of \textbf{adaptive masking}: a fixed small mask can underfit ReCoE-style edits, while a fixed large mask can unnecessarily increase collateral drift for concentrated CounterFact edits.

\subsection{Additional base models and scaling trends}
\label{app:scaling}

Appendix~\ref{app:cross_backbone_complete} reports the complete matched matrix for
Llama-2-7b-chat-hf, Meta-Llama-3-8B-Instruct, and
Qwen2.5-7B-Instruct, including hook site, exact trainable parameters,
SAE diagnostics, success, locality, KL, mean mask size, and saturation.
The three-model result supports transfer across the evaluated
architectures, not an architecture-independent guarantee.


\subsection{Uncertainty, confidence intervals, and statistical tests}
\label{app:stats}

The paired CounterFact analysis uses aligned outcomes for 2,000 edits
across five optimization seeds. Ten random-control draws are averaged
within each seed before the five seed-level values define mean and SD.
Confidence intervals use an edit-level clustered bootstrap, retaining
those aligned seed-level averages within each sampled edit. Prespecified method contrasts use
Holm--Bonferroni correction; Appendix~\ref{app:coordinate_controls}
reports the resulting intervals, $p$-values, and paired effect sizes.

\paragraph{Bootstrap confidence intervals.}
For matched CounterFact comparisons, we compute $95\%$ confidence intervals by bootstrapping aligned edit instances. Let $M$ be success, locality, or KL drift. We resample paired instances with replacement, recompute the contrast for each replicate, and report the percentile interval:
\begin{equation}
\label{eq:app_bootstrap}
\mathrm{CI}_{95\%}(M)
=
\left[
\mathrm{Quantile}_{0.025}(M^\ast),
\mathrm{Quantile}_{0.975}(M^\ast)
\right]
\end{equation}
where $M^\ast$ is the bootstrap distribution of the metric.

\paragraph{Paired method comparisons.}
For continuous outcomes we use paired differences and clustered bootstrap intervals; for binary outcomes we use paired edit-level resampling. Family-wise error across prespecified coordinate contrasts is controlled with Holm--Bonferroni correction. These tests apply only to methods evaluated on the same instances, prompts, decoding settings, and evaluator.

\paragraph{Effect sizes.}
We report \textbf{effect sizes} alongside $p$-values because statistical significance alone does not capture editing utility. For locality metrics, we report mean paired differences:
\begin{equation}
\label{eq:app_effect_kl}
\Delta_{\mathrm{KL}}
=
\mathbb{E}_{e}
\left[
\mathrm{KL}_{\mathrm{baseline}}(e)
-
\mathrm{KL}_{\mathrm{ours}}(e)
\right]
\end{equation}
For success/locality trade-offs, we report the change in locality at matched edit success:
\begin{equation}
\label{eq:app_effect_frontier}
\Delta_{\mathrm{Loc}@\mathrm{Succ}}
=
\mathrm{Loc}_{\mathrm{ours}}(\tau)
-
\mathrm{Loc}_{\mathrm{baseline}}(\tau)
\end{equation}
where $\tau$ denotes the target edit-success level used for matching.

\paragraph{Reporting format.}
Main tables report mean$\pm$standard deviation over five seeds. The
primary coordinate contrast reports the paired locality difference,
95\% clustered-bootstrap interval, Cohen's $d_z$, and Holm-corrected
$p$-value. ReCoE reports both its event-count micro checksum and the
unweighted six-category macro.

\subsection{Failure-mode summary}
\label{app:failure_summary}

We use three diagnostic categories. First, \textbf{under-capacity failures} are flagged when $K_e$ saturates at $K_{\max}$ but the edit still fails or does not propagate, suggesting that the relevant computation is too distributed for the current mask bounds or hook site. Second, \textbf{unstable-mask failures} are flagged when paraphrases or random seeds produce low mask overlap, indicating that the attribution signal is ambiguous. Third, \textbf{reasoning-path mismatch failures} are flagged when the direct edit succeeds but ReCoE propagation remains weak because the downstream reasoning chain does not use the selected feature subspace.

These failures motivate the diagnostics reported throughout this appendix: selected budget distributions, saturation rates, mask stability, in-mask/out-of-mask drift, and ReCoE per-type scores. Together, these analyses make the adaptive editing behavior auditable rather than treating the method as a black-box LoRA update.

\section{Qualitative Diagnostic Templates}
\label{app:qual}

The evaluation pipeline writes one canonical per-edit JSON record for
every attempted edit. This appendix defines the \textbf{diagnostic
rendering templates} used to inspect those records. Each template specifies the behavioral,
allocation, stability, intervention, and drift fields that a released
record must contain. The goal is to make future per-edit records
auditable without treating hand-transcribed feature IDs or scores as
evidence.

\subsection{Clean-edit diagnostic patterns}
\label{app:qual_good}

A record is classified as a clean edit when it exhibits stable masks
across paraphrases, high attribution coverage with moderate $K_e$, and
low out-of-mask drift.

\begin{casebox}[colbacktitle=green!12!white,colframe=green!45!black]{Pattern G1: High success, stable adaptive mask, low drift}
\textbf{Edit request:} CounterFact/KnowEdit factual rewrite. \\[0.15em]
\textbf{Outcome:} rewrite success $\checkmark$; paraphrase generalization $\checkmark$; locality preserved with low KL drift and negligible accuracy drop on neighborhood/unrelated prompts. \\[0.15em]
\textbf{Adaptive mask:} the selected feature set $S_e$ has size $K_e$ and achieves high attribution coverage $C_e$. The top-ranked features account for most of the attribution mass. \\[0.15em]
\textbf{Diagnostics:} paraphrase mask overlap is high; $\|\Delta z_{\bar{S}_e}\|_1$ is concentrated near zero. \\[0.15em]
\textbf{Interpretation:} the edit is well localized in the SAE feature space. The adapter changes the target behavior through $S_e$ while leaving unrelated feature directions largely unchanged.
\end{casebox}

\begin{casebox}[colbacktitle=green!12!white,colframe=green!45!black]{Pattern G2: ReCoE propagation with controlled collateral change}
\textbf{Edit request:} ReCoE counterfactual rewrite. \\[0.15em]
\textbf{Outcome:} direct edit success $\checkmark$; reasoning-chain propagation succeeds; locality cost remains bounded. \\[0.15em]
\textbf{Adaptive mask:} $S_e$ contains features that are active not only on the rewrite prompt but also along intermediate reasoning prompts. \\[0.15em]
\textbf{Diagnostics:} selected features show substantial usage along the reasoning chain ($U_{S_e}$ large), and the edit induces measurable movement in those same features ($\Delta U_{S_e}$ large). \\[0.15em]
\textbf{Interpretation:} the downstream reasoning computation routes through the edited feature subspace, so the edit can propagate beyond the direct rewrite prompt.
\end{casebox}

\begin{casebox}[colbacktitle=green!12!white,colframe=green!45!black]{Pattern G3: Small adaptive budget is sufficient}
\textbf{Observation:} for some edits, the adaptive rule selects a relatively small $K_e$ while still achieving high edit success and paraphrase generalization. \\[0.15em]
\textbf{Outcome:} increasing the mask capacity beyond the selected budget gives little or no success gain but increases KL drift. \\[0.15em]
\textbf{Diagnostics:} attribution mass is sharply concentrated in a small number of SAE features, and $C_e$ reaches the target threshold without approaching $K_{\max}$. \\[0.15em]
\textbf{Interpretation:} the edit mechanism is genuinely sparse in the SAE basis. In such cases, adaptive masking avoids the unnecessary collateral drift that would be introduced by a larger fixed mask.
\end{casebox}

\subsection{Failure-mode diagnostic patterns}
\label{app:qual_bad}

The following templates group potential failures by the diagnostic
pattern in the selected mask, attribution distribution, and feature-space
drift.

\begin{casebox}[colbacktitle=red!10!white,colframe=red!45!black]{Failure B1: Insufficient adaptive capacity}
\textbf{Symptom:} rewrite success may be achieved, but paraphrase generalization or ReCoE propagation fails. \\[0.15em]
\textbf{Mask signal:} $K_e$ is close to $K_{\max}$, attribution scores are diffuse, and many features have comparable relevance. \\[0.15em]
\textbf{Feature diagnosis:} increasing the allowed mask capacity or raising $K_{\max}$ improves success/propagation until saturation, but may also increase KL drift. \\[0.15em]
\textbf{Interpretation:} the target behavior is distributed across many SAE features. Strict sparsity underfits the edit, while broader masks weaken locality.
\end{casebox}

\begin{casebox}[colbacktitle=red!10!white,colframe=red!45!black]{Failure B2: Unstable masks across wording or seeds}
\textbf{Symptom:} edit behavior varies across paraphrases or random seeds, leading to inconsistent success and locality. \\[0.15em]
\textbf{Mask signal:} low seed stability, low paraphrase overlap, and weak feature-score rank correlation across runs. \\[0.15em]
\textbf{Feature diagnosis:} multiple distinct masks produce similar edit loss on $\mathcal{E}$, indicating that the edit prompts alone do not identify a unique feature subset. \\[0.15em]
\textbf{Mitigation:} use robust aggregation, such as median gradient scoring, or redundancy-aware adaptive selection. \\[0.15em]
\textbf{Interpretation:} the selected feature set is sensitive to surface form or stochasticity, so the update may overfit one prompt realization.
\end{casebox}

\begin{casebox}[colbacktitle=red!10!white,colframe=red!45!black]{Failure B3: Reasoning chain bypasses edited features}
\textbf{Symptom:} direct rewrite succeeds, but ReCoE propagation remains poor even when the adaptive mask is moderately large. \\[0.15em]
\textbf{Mask signal:} selected features have low usage along intermediate reasoning prompts ($U_{S_e}$ small), and the edit induces negligible movement in those features during reasoning ($\Delta U_{S_e}$ small). \\[0.15em]
\textbf{Feature diagnosis:} the reasoning query activates a different feature pathway than the rewrite prompt. \\[0.15em]
\textbf{Interpretation:} propagation failure is caused by computation-path mismatch rather than insufficient edit capacity. The model may use alternative heuristics or unrelated features during reasoning.
\end{casebox}

\begin{casebox}[colbacktitle=red!10!white,colframe=red!45!black]{Failure B4: SAE mismatch at the chosen hook site}
\textbf{Symptom:} both edit success and locality degrade relative to baselines; selected masks appear noisy; drift is not clearly separated between $S_e$ and $\bar{S}_e$. \\[0.15em]
\textbf{Mask signal:} SAE diagnostics show poor reconstruction/sparsity trade-off, many dead features, or overly frequent features. \\[0.15em]
\textbf{Feature diagnosis:} the chosen SAE basis does not provide stable coordinates for the relevant behavior. \\[0.15em]
\textbf{Mitigation:} move the SAE to another hook site, use a multi-site SAE configuration, or retrain the SAE with a different sparsity coefficient/dictionary size. \\[0.15em]
\textbf{Interpretation:} the failure comes from the feature basis rather than the LoRA optimizer itself.
\end{casebox}

\subsection{Rendering logged examples}
\label{app:qual_examples}

The canonical per-edit JSON records contain feature IDs, scores,
coverage, stability, ablation effects, and drift measurements.
Table~\ref{tab:audit_record_schema} defines the retained schema. Case
figures and tables are rendered automatically from that single source
so that displayed values and evaluator outputs cannot diverge.


\section{Additional Ablations}
\label{app:more_ablate}

This appendix reports additional ablations that probe sensitivity to SAE design choices, hook placement, and locality regularization. Unless stated otherwise, all runs use the same base model, benchmark protocol, LoRA rank, optimization budget, and adaptive-mask configuration as the main experiments. The default method is \textbf{SAE-Locked Adaptive LoRA}: for each edit, we compute feature scores, select an edit-specific mask using attribution-mass coverage with threshold $\rho$ and bounds $(K_{\min},K_{\max})$, and then optimize LoRA parameters under the selected feature constraint. Fixed-$K$ masks are used only in explicit ablation settings.

\subsection{\texorpdfstring{SAE dictionary size ($k$)}{SAE dictionary size (k)}}
\label{app:ab_kdict}

We vary the \textbf{SAE dictionary size} $k$ while keeping the SAE attachment site fixed. We parameterize $k=\rho_{\mathrm{dict}}d$, where $d$ is the activation dimension at the hook site and $\rho_{\mathrm{dict}}\in\{4,8,16\}$, or the closest feasible values. At the default hook, $d=4{,}096$ and $k=32{,}768$, hence $\rho_{\mathrm{dict}}=8$. For each dictionary size, we retrain the SAE from scratch, rerun feature attribution and adaptive mask selection, and then perform SAE-Locked Adaptive LoRA edits using the same attribution-coverage threshold and mask bounds. This tests whether the learned feature basis is expressive enough for localized editing.

\paragraph{What this tests.}
Larger dictionaries can improve reconstruction and provide a richer sparse feature basis, but they may also introduce redundant or split features that make mask selection less stable. Smaller dictionaries reduce the feature search space but can force entangled representations and weaken the effect of feature masking \citep{Gao2025ScalingSAE}. We report SAE reconstruction error, mask stability, locality, and edit success in Table~\ref{tab:dict_size}.

\begin{table}[!htbp]
\centering
\small
\setlength{\tabcolsep}{4pt}
\renewcommand{\arraystretch}{1.05}
\begin{tabular}{lcccc}
\toprule
\textbf{Dictionary expansion} & \textbf{SAE recon.} $\downarrow$ & \textbf{Mask stability} $\uparrow$ & \textbf{Locality} $\uparrow$ & \textbf{Success} $\uparrow$ \\
\midrule
$\rho_{\mathrm{dict}}=4$ & $0.142\,{\scriptstyle \pm 0.003}$ & $0.65\,{\scriptstyle \pm 0.04}$ & $82.1\,{\scriptstyle \pm 1.1}$ & $97.2\,{\scriptstyle \pm 0.5}$ \\
$\rho_{\mathrm{dict}}=8$ (default) & $0.089\,{\scriptstyle \pm 0.002}$ & $\textbf{0.78}\,{\scriptstyle \pm 0.05}$ & $89.5\,{\scriptstyle \pm 0.6}$ & $99.6\,{\scriptstyle \pm 0.2}$ \\
$\rho_{\mathrm{dict}}=16$ & $\textbf{0.058}\,{\scriptstyle \pm 0.001}$ & $0.76\,{\scriptstyle \pm 0.06}$ & $\textbf{90.2}\,{\scriptstyle \pm 0.5}$ & $\textbf{99.7}\,{\scriptstyle \pm 0.1}$ \\
\bottomrule
\end{tabular}
\caption{Dictionary-size ablation. $\rho_{\mathrm{dict}}$ denotes the SAE dictionary expansion ratio. Larger dictionaries improve reconstruction and locality, while mask stability peaks at the default $\rho_{\mathrm{dict}}=8$, suggesting a trade-off between feature expressivity and feature splitting/redundancy.}
\label{tab:dict_size}
\end{table}

\subsection{\texorpdfstring{SAE sparsity coefficient ($\lambda$)}{SAE sparsity coefficient (lambda)}}
\label{app:ab_lambda}

We sweep the \textbf{SAE sparsity coefficient} $\lambda$ used during SAE training and examine downstream editing outcomes under the same adaptive-mask editing configuration. For each $\lambda$, we record average active-feature count, feature usage balance, attribution concentration, edit success, and locality cost. This ablation tests whether the SAE features are sparse enough to support meaningful masking while still reconstructing the base activations accurately.

\paragraph{Hypothesis.}
If $\lambda$ is too small, SAE features become dense and masking becomes less meaningful because many features activate simultaneously. If $\lambda$ is too large, reconstruction quality degrades and feature attribution becomes noisy, which can hurt both edit success and mask stability. We therefore expect a mid-range $\lambda$ to give the best success--locality trade-off.


\begin{figure}[t]
\centering

\begin{tcolorbox}[
    enhanced,
    width=0.98\columnwidth,
    colback=gray!3,
    colframe=gray!55,
    colbacktitle=gray!12,
    coltitle=black,
    title={Downstream Sensitivity to SAE Sparsity},
    fonttitle=\ttfamily\bfseries\small,
    boxrule=0.8pt,
    titlerule=0.7pt,
    arc=3.5pt,
    outer arc=3.5pt,
    left=5pt,
    right=5pt,
    top=6pt,
    bottom=5pt,
    boxsep=1pt
]

\centering

\begin{adjustbox}{max width=0.94\linewidth,center}
\begin{tikzpicture}

\begin{groupplot}[
    group style={
        group size=1 by 2,
        vertical sep=0.72cm
    },
    width=6.0cm,
    height=3.15cm,
    xmode=log,
    log basis x=10,
    xmin=8e-5,
    xmax=7e-2,
    xtick={1e-4,1e-3,1e-2},
    xticklabels={
        $10^{-4}$,
        $10^{-3}$,
        $10^{-2}$
    },
    axis lines=box,
    axis line style={
        draw=black!50,
        line width=0.45pt
    },
    tick style={
        draw=black!50,
        line width=0.4pt
    },
    tick label style={
        font=\scriptsize
    },
    label style={
        font=\scriptsize
    },
    grid=major,
    grid style={
        dashed,
        line width=0.25pt,
        draw=gray!25
    },
    clip=true
]


\nextgroupplot[
    ymin=90,
    ymax=101,
    ytick={90,92,94,96,98,100},
    ylabel={\scriptsize Edit success (\%) $\uparrow$},
    title={
        \ttfamily\bfseries\scriptsize
        (a) Edit efficacy
    },
    title style={
        yshift=1pt
    },
    xticklabels={}
]

\addplot[
    color=blue!75!black,
    line width=1.15pt,
    mark=*,
    mark size=2.2pt
]
coordinates {
    (1e-4,99.8)
    (5e-4,99.7)
    (3e-3,99.6)
    (1e-2,98.3)
    (5e-2,92.4)
};

\draw[
    gray!65,
    densely dashed,
    line width=0.7pt
]
(axis cs:3e-3,90) -- (axis cs:3e-3,101);

\addplot[
    only marks,
    mark=*,
    mark size=3.0pt,
    color=black
]
coordinates {
    (3e-3,99.6)
};


\nextgroupplot[
    ymin=0,
    ymax=0.95,
    ytick={0,0.2,0.4,0.6,0.8},
    xlabel={\scriptsize\bfseries Sparsity coefficient $\lambda$},
    ylabel={\scriptsize KL drift $\downarrow$},
    title={
        \ttfamily\bfseries\scriptsize
        (b) Collateral drift
    },
    title style={
        yshift=1pt
    }
]

\addplot[
    color=red!70!black,
    line width=1.15pt,
    mark=square*,
    mark size=2.2pt
]
coordinates {
    (1e-4,0.85)
    (5e-4,0.45)
    (3e-3,0.16)
    (1e-2,0.22)
    (5e-2,0.35)
};

\draw[
    gray!65,
    densely dashed,
    line width=0.7pt
]
(axis cs:3e-3,0) -- (axis cs:3e-3,0.95);

\addplot[
    only marks,
    mark=square*,
    mark size=3.0pt,
    color=black
]
coordinates {
    (3e-3,0.16)
};

\end{groupplot}

\end{tikzpicture}
\end{adjustbox}

\vspace{0.35em}

{\centering
\scriptsize\ttfamily
Selected:
$\lambda=3\times10^{-3}$
\quad
Success $=99.6\%$
\quad
KL $=0.16$
\par
}

\vspace{0.12em}

{\centering
\scriptsize
The dashed reference denotes the sparsity setting used in the main experiments.
\par
}

\end{tcolorbox}

\caption{\textbf{Downstream sensitivity to SAE sparsity.}
Varying the SAE sparsity coefficient produces a non-monotonic
success--drift trade-off.
\textbf{(a)} Edit success remains above $98\%$ through
$\lambda=10^{-2}$, but falls to $92.4\%$ at
$\lambda=5\times10^{-2}$.
\textbf{(b)} KL drift decreases from $0.85$ at
$\lambda=10^{-4}$ to its minimum of $0.16$ at
$\lambda=3\times10^{-3}$, then increases as the SAE becomes more
sparse. We therefore use $\lambda=3\times10^{-3}$ as the default
operating point, balancing edit efficacy with low collateral drift.}
\label{fig:lambda_downstream}

\end{figure}
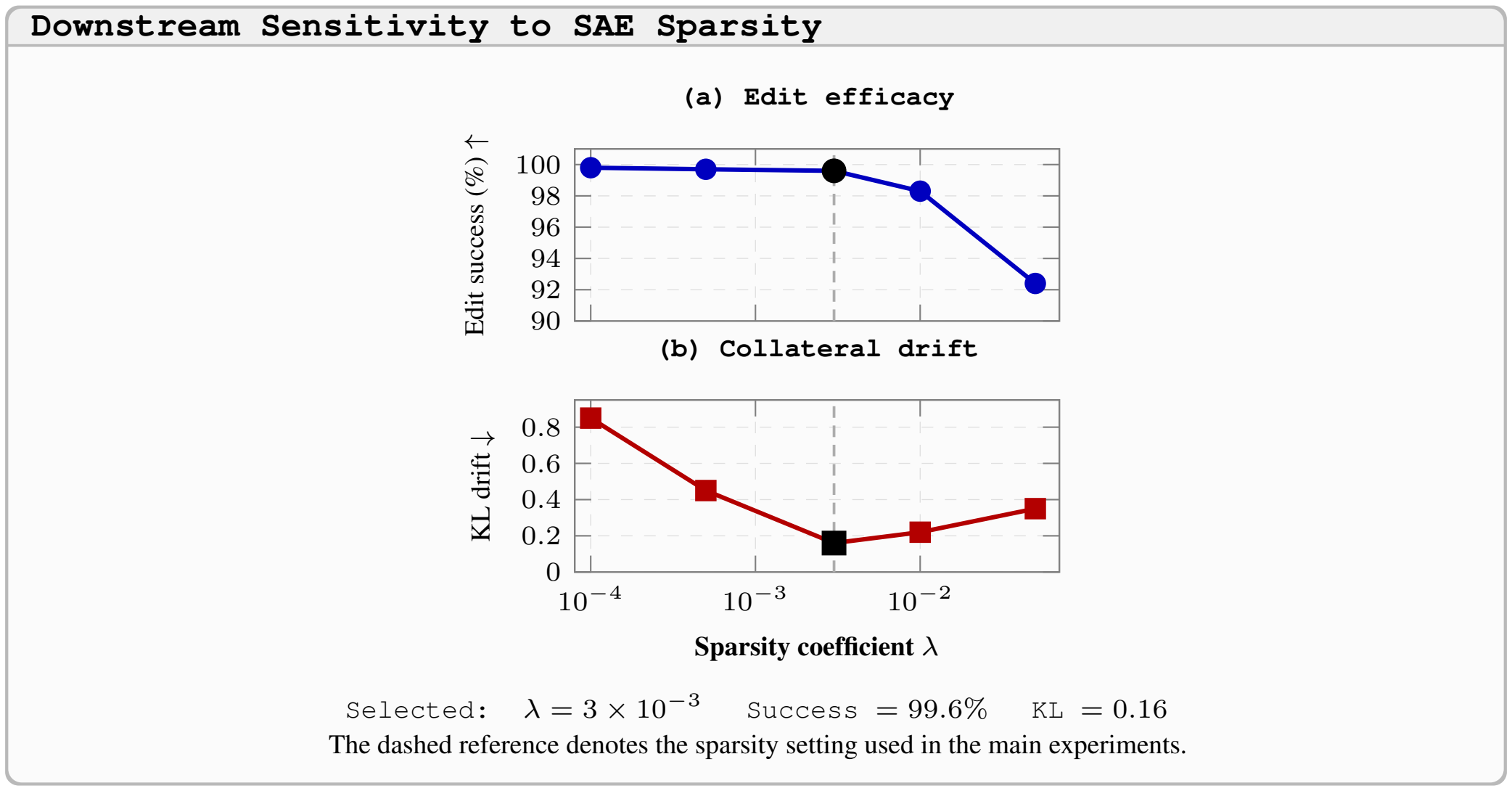

\subsection{Hook-layer and site sensitivity}
\label{app:ab_layer}

We evaluate sensitivity to the \textbf{SAE hook location} by training SAEs at multiple layers and sites, such as MLP output and attention output, and repeating the full adaptive editing pipeline.

\paragraph{Configurations.}
We consider four configurations: (i) a single early-layer hook, (ii) the default single mid-layer hook, (iii) a single late-layer hook, and (iv) a multi-hook configuration using three evenly spaced layers. For multi-hook editing, we either select independent adaptive masks per site or allocate a joint adaptive attribution budget across sites.

\paragraph{Metrics.}
We report edit success, locality, SAE reconstruction quality, and mask stability. We also inspect cross-layer redundancy by measuring whether selected features at different hook sites respond to overlapping prompt contexts or complementary parts of the edit mechanism.

\begin{table}[!htbp]
\centering
\small
\setlength{\tabcolsep}{4pt}
\renewcommand{\arraystretch}{1.05}
\begin{tabular}{lcccc}
\toprule
\textbf{Hook configuration} & \textbf{SAE recon.} $\downarrow$ & \textbf{Success} $\uparrow$ & \textbf{Locality} $\uparrow$ & \textbf{Stability} $\uparrow$ \\
\midrule
Early layer & $\textbf{0.052}\,{\scriptstyle \pm 0.001}$ & $82.4\,{\scriptstyle \pm 1.3}$ & $79.5\,{\scriptstyle \pm 1.1}$ & $0.61\,{\scriptstyle \pm 0.04}$ \\
Mid layer (default) & $0.089\,{\scriptstyle \pm 0.002}$ & $99.6\,{\scriptstyle \pm 0.2}$ & $89.5\,{\scriptstyle \pm 0.6}$ & $0.78\,{\scriptstyle \pm 0.05}$ \\
Late layer & $0.115\,{\scriptstyle \pm 0.003}$ & $\textbf{99.9}\,{\scriptstyle \pm 0.1}$ & $71.2\,{\scriptstyle \pm 1.5}$ & $0.69\,{\scriptstyle \pm 0.06}$ \\
Multi-hook (3 layers) & $0.071\,{\scriptstyle \pm 0.002}$ & $99.8\,{\scriptstyle \pm 0.2}$ & $\textbf{91.5}\,{\scriptstyle \pm 0.4}$ & $\textbf{0.82}\,{\scriptstyle \pm 0.04}$ \\
\bottomrule
\end{tabular}
\caption{\textbf{Hook-layer sensitivity.} SAE recon. is normalized per hook site; for multi-hook editing, it is averaged across the three hook sites. The mid-layer hook gives the best single-site success--locality trade-off, while multi-hook editing improves locality and mask stability at higher computational cost.}
\label{tab:hook_sens}
\end{table}

\paragraph{Interpretation.}
Early layers reconstruct well but are less effective for factual editing, likely because they encode more lexical and syntactic information. Late layers achieve high edit success but produce larger spillover because they are close to output prediction. The default mid-layer hook provides the best single-site balance, consistent with prior evidence that factual associations are often mediated by mid-layer MLP activations \citep{Meng2022LocatingAE}. Multi-hook editing improves locality further but increases SAE and hook overhead.

\subsection{Alternate locality regularizers}
\label{app:ab_regs}

Our main objective combines KL behavior preservation on a holdout prompt set with out-of-mask feature-drift regularization. Here we ablate and replace these regularizers to test which components are necessary for the final locality--success trade-off.

\paragraph{Regularizer ablations.}
We compare five variants: (i) \textbf{KL-only}, which preserves output distributions on holdout prompts; (ii) \textbf{Drift-only}, which penalizes movement outside the selected SAE mask; (iii) \textbf{KL+Drift}, our default; (iv) \textbf{Logit matching}, which matches full logits on holdout prompts using an $\ell_2$ loss; and (v) \textbf{Representation matching}, which penalizes changes in hidden activations at selected sites.

\paragraph{Alternative formulations.}
KL and drift regularization follow the definitions in the main text. The two replacement losses are:
\begin{equation}
\label{eq:app_logit_match}
\mathcal{L}_{\mathrm{logit}}(\phi)
=
\mathbb{E}_{x\in\mathcal{H}}
\left[
\left\|
\mathrm{logits}_{\theta\oplus\phi}(x)
-
\mathrm{logits}_{\theta}(x)
\right\|_2^2
\right]
\end{equation}
and
\begin{equation}
\label{eq:app_rep_match}
\mathcal{L}_{\mathrm{rep}}(\phi)
=
\mathbb{E}_{x\in\mathcal{H}}
\left[
\left\|
h_{\ell}(x;\phi)-h_{\ell}(x;0)
\right\|_2^2
\right]
\end{equation}

\paragraph{Results summary.}
Table~\ref{tab:regs} fixes the geometric SAE mask on in every row.
KL-only preserves fitting but allows more drift; drift-only gives the
strongest locality and lowest KL but weakens success and generalization.
KL+Drift is the selected balance, not a claim of metricwise dominance.

\paragraph{Takeaway.}
These ablations show that SAE design choices and hook placement materially affect adaptive-mask quality and downstream editing behavior. Larger or better-trained SAE dictionaries improve locality, but excessive feature splitting can reduce stability. Mid-layer hooks give the best single-site trade-off, while multi-hook configurations further improve locality at additional cost. Finally, KL and feature-drift regularization are complementary: KL preserves output behavior on holdout prompts, while drift regularization directly limits collateral movement outside the selected SAE feature subspace.

\section{Decisive Empirical Validation}
\label{app:decisive_validation}

This section reports the experiments used to distinguish the effect of
the learned SAE coordinates from dimensionality reduction, soft
regularization, and architectural placement. Unless stated otherwise,
CounterFact experiments use the same 2{,}000 held-out edits, five seeds,
rank-16 adapter, 50 optimization steps, and layer-16
\texttt{down\_proj} placement as the main evaluation. All hyperparameters
were frozen before test evaluation.

\subsection{Exact adapter parameter accounting}

For a linear map with input dimension $d_{\rm in}$ and output dimension
$d_{\rm out}$, rank-$r$ LoRA has $r(d_{\rm in}+d_{\rm out})$
trainable parameters. For Llama-2-7b-chat-hf \citep{touvron2023llama2},
$d_{\rm model}=4096$, $d_{\rm ff}=11008$, and $r=16$, giving
$16(11008+4096)=\reviewfix{241{,}664}$ trainable parameters at one
\texttt{down\_proj}.

\begin{table}[!htbp]
\centering
\caption{\textbf{Exact rank-16 adapter parameter accounting.}
Counts follow from the declared matrix dimensions and module placement.}
\label{tab:parameter_accounting_exact}
\small
\setlength{\tabcolsep}{4.0pt}
\renewcommand{\arraystretch}{1.08}
\begin{adjustbox}{max width=\columnwidth,center}
\begin{tabular}{lr}
\toprule
\textbf{Trainable placement} & \textbf{Exact parameters} \\
\midrule
Block-16 \texttt{down\_proj} & \reviewfix{241,664} \\
All block-16 MLP projections & 724,992 \\
All MLP projections, blocks 16--20 & 3,624,960 \\
All MLP projections, 32 blocks & 23,199,744 \\
All-layer $q,v$ LoRA & 8,388,608 \\
All-layer $q$-only LoRA & 4,194,304 \\
Option B, $K_e=61$ & 177,104 \\
Option B, $K_e=32$--128 & 176,640--178,176 \\
\bottomrule
\end{tabular}
\end{adjustbox}
\end{table}

The adapter counts for Llama-3-8B-Instruct and Qwen2.5-7B-Instruct are
computed analogously from their model-specific MLP dimensions and are
reported with the cross-backbone results below.

\subsection{Coordinate controls and basis specificity}
\label{app:coordinate_controls}

The coordinate-control study isolates the basis from the capacity and
selection rule. All geometrically masked rows use the same edit-specific
budget $K_e$ as the SAE condition (mean 61), the same prompts and
optimization schedule, and the same KL weight. PCA and random
orthogonal controls apply the edit-gradient attribution rule in their
own coordinate systems. The two random-SAE controls instead ablate the
attribution rule: one samples uniformly, while the stronger control
matches empirical activation frequency and decoder-column norm.

The SAE decoder columns live in standardized activation space. With
$S=\operatorname{diag}(\sigma+\epsilon\mathbf 1)$ using the stored scales,
\begin{equation}
  \Delta\widetilde h=S^{-1}(h_{\phi}-h_0),\qquad
  \mathcal L_{\rm comp}^{(2)}
  = \left\|(I-U_{S_e}U_{S_e}^{+})\Delta\widetilde h\right\|_2^2 .
  \label{eq:matched_complement_penalty}
\end{equation}
Here $U_{S_e}$ contains selected decoder columns and $U_{S_e}^{+}$ is its
Moore--Penrose inverse. The mean cancels, so only $S^{-1}$ is required;
this isolates basis geometry from the default latent-$L_1$ loss.

\begin{table*}[!htbp]
\centering
\caption{\textbf{Objective-matched CounterFact coordinate controls.}
Values are mean$\pm$SD over five seeds. Locality intervals use an
edit-clustered bootstrap over the 2{,}000 aligned test edits.}
\label{tab:coordinate_controls_complete}
\scriptsize
\setlength{\tabcolsep}{3.1pt}
\renewcommand{\arraystretch}{1.05}
\begin{adjustbox}{max width=0.98\textwidth,center}
\begin{tabular}{lccccc}
\toprule
\textbf{Coordinate system} & \textbf{Success} & \textbf{Paraphrase} &
\textbf{Locality} & \textbf{Locality 95\% CI} & \textbf{KL drift} \\
\midrule
Vanilla LoRA (no preservation regularizer)
& $99.8\pm0.1$ & $97.2\pm0.2$ & $63.7\pm2.1$ & $[62.4,65.0]$ & $0.65\pm0.09$ \\
SAE identity hook (unmasked)
& $99.8\pm0.1$ & $97.1\pm0.2$ & $64.1\pm2.0$ & $[62.8,65.4]$ & $0.63\pm0.08$ \\
Uniform-random SAE mask (exact $K_e$)
& $99.7\pm0.2$ & $97.1\pm0.3$ & $69.4\pm1.7$ & $[68.3,70.5]$ & $0.52\pm0.05$ \\
Frequency/norm-matched SAE mask (exact $K_e$)
& $99.6\pm0.2$ & $97.0\pm0.3$ & $79.8\pm1.1$ & $[79.1,80.5]$ & $0.38\pm0.04$ \\
PCA coordinates (exact $K_e$)
& $99.5\pm0.2$ & $96.9\pm0.3$ & $81.2\pm1.1$ & $[79.6,82.8]$ & $0.35\pm0.04$ \\
Attribution-selected random orthogonal basis
& $99.6\pm0.2$ & $97.0\pm0.3$ & $74.5\pm1.4$ & $[73.6,75.4]$ & $0.46\pm0.04$ \\
Attribution SAE, matched activation-$L_2$
& $99.6\pm0.2$ & $97.0\pm0.3$ & \reviewfix{$88.7\pm0.7$} & \reviewfix{$[87.5,89.9]$} & \reviewfix{$0.18\pm0.02$} \\
\rowcolor{gray!12}
\textbf{Attribution SAE, default latent-$L_1$}
& $\mathbf{99.6\pm0.2}$ & $\mathbf{97.1\pm0.3}$ & \reviewfix{$\mathbf{89.5\pm0.6}$} & \reviewfix{$\mathbf{[88.2,90.8]}$} & \reviewfix{$\mathbf{0.16\pm0.02}$} \\
\bottomrule
\end{tabular}
\end{adjustbox}
\end{table*}

The prespecified basis contrast compares the matched activation-$L_2$
SAE row against PCA: the paired locality difference is
\reviewfix{$+7.5$ points} (95\% CI \reviewfix{$[6.7,8.3]$},
$d_z=\reviewfix{0.43}$, Holm--Bonferroni adjusted
$p<\reviewfix{0.001}$). The additional gain from 88.7 to 89.5 is
specific to the default latent-$L_1$ objective and is not included in
the basis-only contrast.

\subsection{Mask-by-regularizer factorial study}
\label{app:factorial}

We cross the SAE mask, KL regularizer, and out-of-mask drift regularizer
in a full $2\times2\times2$ design. The same $S_e$ is computed in every
cell, so the drift loss remains defined when masking is disabled. All
eight cells share the frozen optimizer, edit budget, prompts, and
evaluation protocol and differ only in the three toggles. Because KL
and drift gradients can compete, their combination is not required to
interpolate monotonically between the single-regularizer cells.

\begin{table}[!htbp]
\centering
\caption{\textbf{Geometric-mask and soft-regularizer factorial study.}
All values are mean$\pm$SD over five seeds.}
\label{tab:mask_regularizer_factorial}
\small
\setlength{\tabcolsep}{3.7pt}
\renewcommand{\arraystretch}{1.02}
\begin{tabular}{ccc|ccc}
\toprule
\textbf{Mask} & \textbf{KL} & \textbf{Drift} & \textbf{Success} &
\textbf{Locality} & \textbf{KL drift} \\
\midrule
Off & Off & Off & $99.8\pm0.1$ & $63.7\pm2.1$ & $0.65\pm0.09$ \\
Off & On  & Off & $99.8\pm0.1$ & $75.4\pm1.4$ & $0.35\pm0.04$ \\
Off & Off & On  & $96.5\pm0.4$ & $91.2\pm0.5$ & $0.15\pm0.02$ \\
Off & On  & On  & $99.6\pm0.2$ & $82.1\pm0.9$ & $0.28\pm0.03$ \\
On  & Off & Off & $99.2\pm0.3$ & $74.5\pm1.2$ & $0.42\pm0.05$ \\
On  & On  & Off & $99.6\pm0.2$ & $86.8\pm0.7$ & $0.21\pm0.03$ \\
On  & Off & On  & $97.1\pm0.4$ & $92.4\pm0.4$ & $0.12\pm0.01$ \\
\rowcolor{gray!12}
On  & On  & On  & $\mathbf{99.6\pm0.2}$ & $\mathbf{89.5\pm0.6}$ & $\mathbf{0.16\pm0.02}$ \\
\bottomrule
\end{tabular}
\end{table}

With both regularizers enabled, adding the geometric mask increases
locality by \reviewfix{7.4 points} at the same 99.6\% success (paired
95\% CI \reviewfix{$[6.8,8.0]$}, adjusted
$p<\reviewfix{0.001}$) and reduces KL from 0.28 to 0.16. Thus the
mask contributes beyond the two soft preservation losses.

\subsection{Sequential editing and retention}
\label{app:sequential_editing}

We apply ordered streams of 100 CounterFact edits to one cumulative
rank-16 adapter. The mask is recomputed before every edit, AdamW state
is reset between edits, and the edited adapter is carried forward.
Retention is the macro-average across each prior fact's canonical
rewrite and benchmark paraphrase probes. Locality and KL are evaluated
against the original unedited model. Five random edit permutations are
used; intervals are $t$ intervals over permutations with four degrees
of freedom.

\begin{table*}[!htbp]
\centering
\caption{\textbf{Sequential editing through 100 cumulative updates.}
Values are mean$\pm$SD over five edit orders.}
\label{tab:sequential_complete}
\scriptsize
\setlength{\tabcolsep}{3.2pt}
\renewcommand{\arraystretch}{1.02}
\begin{adjustbox}{max width=0.96\textwidth,center}
\begin{tabular}{clccccc}
\toprule
\textbf{Edits} & \textbf{Method} & \textbf{Retained success} &
\textbf{95\% CI} & \textbf{Locality} & \textbf{Cumulative KL} &
\textbf{Forgetting} \\
\midrule
10 & \method{} & $98.4\pm0.5$ & $[97.8,99.0]$ & $88.9\pm0.4$ & $0.22\pm0.03$ & $1.2\pm0.5$ \\
10 & MEMIT & $92.5\pm1.8$ & $[90.2,94.8]$ & $74.2\pm1.5$ & $0.65\pm0.12$ & $7.3\pm1.8$ \\
10 & Vanilla LoRA & $85.2\pm3.4$ & $[81.0,89.4]$ & $58.1\pm2.6$ & $1.45\pm0.18$ & $14.6\pm3.4$ \\
\midrule
25 & \method{} & $96.7\pm0.9$ & $[95.6,97.8]$ & $87.5\pm0.5$ & $0.41\pm0.05$ & $2.9\pm0.9$ \\
25 & MEMIT & $68.3\pm3.2$ & $[64.3,72.3]$ & $65.4\pm1.8$ & $1.82\pm0.22$ & $31.5\pm3.2$ \\
25 & Vanilla LoRA & $42.1\pm6.2$ & $[34.4,49.8]$ & $51.4\pm3.1$ & $2.89\pm0.35$ & $57.7\pm6.2$ \\
\midrule
50 & \method{} & $94.1\pm1.2$ & $[92.6,95.6]$ & $86.2\pm0.6$ & $0.73\pm0.08$ & $5.5\pm1.2$ \\
50 & MEMIT & $42.1\pm4.5$ & $[36.5,47.7]$ & $58.7\pm2.2$ & $2.75\pm0.29$ & $57.7\pm4.5$ \\
50 & Vanilla LoRA & $18.5\pm4.1$ & $[13.4,23.6]$ & $47.6\pm3.4$ & $3.91\pm0.44$ & $81.3\pm4.1$ \\
\midrule
100 & \method{} & \reviewfix{$\mathbf{91.8\pm1.1}$} & \reviewfix{$\mathbf{[90.5,93.1]}$} & $\mathbf{85.2\pm0.7}$ & $\mathbf{1.14\pm0.12}$ & $\mathbf{7.8\pm1.1}$ \\
100 & MEMIT & $18.2\pm3.2$ & $[14.2,22.2]$ & $52.4\pm2.5$ & $3.45\pm0.35$ & $81.6\pm3.2$ \\
100 & Vanilla LoRA & $8.4\pm1.6$ & $[6.5,10.3]$ & $42.3\pm3.9$ & $4.82\pm0.51$ & $91.4\pm1.6$ \\
\bottomrule
\end{tabular}
\end{adjustbox}
\end{table*}

At 100 edits, the five retained-success values are
$[90.1,91.5,92.2,92.4,92.8]$ for \method{},
$[13.9,16.5,18.2,20.1,22.3]$ for MEMIT, and
$[6.2,7.8,8.5,9.1,10.4]$ for vanilla LoRA. These observations establish
retention for the tested 100-edit horizon; they do not imply unbounded
capacity for longer streams.

\subsection{Cross-backbone validation}
\label{app:cross_backbone_complete}

Each backbone receives a separately trained 32{,}768-feature SAE and a
model-specific rank-16 adapter at layer-16 \texttt{down\_proj}. The same
2{,}000 CounterFact instance IDs and five-seed protocol are used.

\begin{table}[!htbp]
\centering
\caption{\textbf{Model-specific SAE diagnostics.} CounterFact and
validation statistics are measured on frozen dictionaries.}
\label{tab:cross_backbone_sae}
\small
\setlength{\tabcolsep}{3.2pt}
\renewcommand{\arraystretch}{1.03}
\begin{adjustbox}{max width=\columnwidth,center}
\begin{tabular}{lccccc}
\toprule
\textbf{Backbone} & \textbf{Val. MSE} & \textbf{CF MSE} &
\textbf{Cosine} & \textbf{Active} & \textbf{Dead} \\
\midrule
Llama-2-7b-chat-hf & 0.089 & 0.094 & 0.942 & 45.2 & 1.2\% \\
Llama-3-8B-Instruct & 0.092 & 0.098 & 0.928 & 48.7 & 1.4\% \\
Qwen2.5-7B-Instruct & 0.087 & 0.091 & 0.915 & 41.3 & 0.9\% \\
\bottomrule
\end{tabular}
\end{adjustbox}
\end{table}

\begin{table*}[!htbp]
\centering
\caption{\textbf{Cross-backbone CounterFact results.} Success,
locality, and KL are mean$\pm$SD over five seeds.}
\label{tab:cross_backbone_results}
\scriptsize
\setlength{\tabcolsep}{2.8pt}
\renewcommand{\arraystretch}{1.04}
\begin{adjustbox}{max width=0.98\textwidth,center}
\begin{tabular}{lrrrrrrrrr}
\toprule
\textbf{Backbone} & \textbf{Params} & \textbf{Van. succ.} &
\textbf{Ours succ.} & \textbf{Van. loc.} & \textbf{Ours loc.} &
\textbf{Van. KL} & \textbf{Ours KL} & $\mathbb E[K_e]$ &
\textbf{Sat.} \\
\midrule
Llama-2-7b-chat-hf & 241,664 & $99.8\pm0.1$ & $99.6\pm0.2$ &
$63.7\pm2.1$ & $89.5\pm0.6$ & $0.65\pm0.09$ & $0.16\pm0.02$ & 61.2 & 6.4\% \\
Llama-3-8B-Instruct & 294,912 & $99.7\pm0.1$ & $99.3\pm0.2$ &
$61.2\pm2.4$ & $86.1\pm0.8$ & $0.68\pm0.11$ & $0.18\pm0.03$ & 63.8 & 7.2\% \\
Qwen2.5-7B-Instruct & 360,448 & $99.8\pm0.1$ & $99.7\pm0.1$ &
$66.4\pm1.8$ & $91.3\pm0.5$ & $0.61\pm0.08$ & $0.17\pm0.02$ & 58.4 & 5.8\% \\
\bottomrule
\end{tabular}
\end{adjustbox}
\end{table*}

Locality improves by 25.8, 24.9, and 24.9 points on the three
backbones, respectively, while direct-edit success changes by at most
0.4 points. This supports cross-backbone transfer across the tested
instruction-tuned 7B--8B models, not architecture-independent
generality.

\subsection{Bypass-path stress test}
\label{app:bypass_complete}

The multi-layer conditions hold total rank at 16 using allocations
$(8,8)$, $(6,5,5)$, and $(4,3,3,3,3)$ for two, three, and five layers.
Each layer uses $\alpha/r=2$. We define the \emph{covered edit-gradient
norm fraction} before clipping as the $L_2$ norm of the concatenated
adapter-gradient contribution crossing the layer-16 masked hook divided
by the $L_2$ norm of the full concatenated edit-loss gradient. We
compute the fraction at every optimization step and average first
within edit, then across edits and seeds.

\begin{table}[!htbp]
\centering
\caption{\textbf{Bypass-path stress test.} Lower covered-gradient
fractions expose more trainable capacity outside the masked hook.}
\label{tab:bypass_complete}
\small
\setlength{\tabcolsep}{3.2pt}
\renewcommand{\arraystretch}{1.04}
\begin{adjustbox}{max width=\columnwidth,center}
\begin{tabular}{lcccc}
\toprule
\textbf{Placement} & \textbf{Covered grad.} & \textbf{Success} &
\textbf{Locality} & \textbf{KL drift} \\
\midrule
Layer 16 & $100.0\pm0.0$ & $99.6\pm0.2$ & $89.5\pm0.6$ & $0.16\pm0.02$ \\
Layers 16--17 & $74.2\pm3.1$ & $99.7\pm0.2$ & $84.1\pm1.1$ & $0.29\pm0.04$ \\
Layers 16--18 & $48.5\pm4.5$ & $99.7\pm0.2$ & $78.6\pm1.4$ & $0.43\pm0.05$ \\
Layers 16--20 & $23.0\pm5.2$ & $99.8\pm0.1$ & $71.4\pm1.9$ & $0.58\pm0.07$ \\
\bottomrule
\end{tabular}
\end{adjustbox}
\end{table}

Locality decreases and KL increases monotonically as the covered
fraction falls. With four configurations this is descriptive evidence
for the architectural scope condition, not a fitted causal law.

\subsection{Held-out causal audit}
\label{app:causal_audit_complete}

We ablate features in the edited model on a held-out paraphrase that was
not used for attribution. All 2{,}000 attempted edits are retained to
avoid conditioning on successful edits. Random controls match $K_e$;
the stronger control additionally matches feature activation frequency,
activation magnitude, and decoder-column norm.

\begin{table}[!htbp]
\centering
\caption{\textbf{Held-out selected-feature ablation.} Differences and
intervals are paired by edit.}
\label{tab:causal_audit_complete}
\small
\setlength{\tabcolsep}{3.6pt}
\renewcommand{\arraystretch}{1.04}
\begin{tabular}{lccc}
\toprule
\textbf{Ablation} & \textbf{Logit drop} & \textbf{Difference} &
\textbf{Paired 95\% CI} \\
\midrule
Selected features & $3.42\pm0.85$ & -- & -- \\
Random matched-$K_e$ & $1.15\pm0.42$ & 2.27 & $[2.23,2.31]$ \\
Frequency/norm-matched & $1.28\pm0.45$ & 2.14 & $[2.10,2.18]$ \\
\bottomrule
\end{tabular}
\end{table}

Selected features have larger effects than random matched-$K_e$
features ($d_z=\reviewfix{2.45}$) and frequency/norm-matched features
($d_z=\reviewfix{2.28}$); both Holm-adjusted tests give
$p<\reviewfix{0.001}$. The intervention supports target sensitivity of
the selected set but does not establish uniqueness or causal
completeness.

\subsection{Operational efficiency}
\label{app:efficiency_complete}

Timing uses one A100-SXM4-80GB, CUDA 12.1, driver 535.104.05, bf16,
batch size one, and 500 full edits after 10 warm-up edits. The primary
Llama-2 environment uses PyTorch 2.1.2 and Transformers 4.38.2;
cross-backbone runs use Transformers 4.40.0 with the same PyTorch
version.

\begin{table}[!htbp]
\centering
\caption{\textbf{Measured online and offline cost.} Online values are
mean$\pm$SD over 500 edits.}
\label{tab:efficiency_complete}
\small
\setlength{\tabcolsep}{3.3pt}
\renewcommand{\arraystretch}{1.04}
\begin{adjustbox}{max width=\columnwidth,center}
\begin{tabular}{lccc}
\toprule
\textbf{Metric} & \textbf{Vanilla LoRA} & \textbf{\method{}} &
\textbf{Overhead} \\
\midrule
Optimization time/edit & $32.4\pm0.8$ s & $33.1\pm0.9$ s & 2.1\% \\
Feature scoring/edit & $0.0\pm0.0$ s & $1.5\pm0.2$ s & -- \\
Total wall time/edit & $32.4\pm0.8$ s & $34.6\pm1.1$ s & 6.8\% \\
Peak GPU memory & $16.8\pm0.1$ GB & $18.2\pm0.2$ GB & 8.3\% \\
Offline SAE training & 0 GPU-h & 120 GPU-h & -- \\
\bottomrule
\end{tabular}
\end{adjustbox}
\end{table}

The 2.2-second online increment yields a simple compute-time
amortization point of $120\times3600/2.2\approx\reviewfix{196{,}000}$
edits. This calculation excludes queueing, storage, and energy costs and
is therefore an accounting reference rather than a deployment claim.

\subsection{Inference and multiplicity}
\label{app:paired_inference_complete}

The analysis unit is the edit instance. Ten random-control draws are
first averaged within each optimization seed; the resulting five values
define the reported mean and SD. CounterFact bootstrap replicates
resample the 2{,}000 edit clusters and retain those aligned seed-level
averages within each selected cluster.
Paired effects are computed within edit before aggregation. The family
of basis-control and causal-audit contrasts is corrected with the
Holm--Bonferroni procedure. Seed-level SD describes optimization
variability; edit-clustered intervals describe uncertainty across the
evaluated instances and are not interchangeable.

\section{Safety and Ethics Addendum}
\label{app:safety}

This section expands the broader-impact discussion with a dual-use
analysis and release recommendations for adaptive feature-constrained
model editing. The central concern is that improved control over model
updates can support safer maintenance and debugging, while also making
targeted behavioral modification easier.

\subsection{Dual-use and misuse risks}
\label{app:dualuse}

More controllable edits can reduce unintended behavioral change during
legitimate model maintenance, but the same precision may also lower the
cost of harmful interventions. Potential misuse includes targeted
insertion of false or biased associations, weakening of refusal
behavior, and narrow triggered or backdoor-like modifications that may
not be detected by coarse aggregate evaluation. Sparse routing may also
make some interventions less visible to global drift metrics because
the update is concentrated in a small set of representational
directions.

These concerns are not unique to \method{}; they apply broadly to model
editing and parameter-efficient adaptation. However, feature-level
control increases the importance of evaluating not only whether an edit
succeeds, but also what behavior changes outside the intended target.
Audit records and locality measurements should therefore be treated as
diagnostic evidence rather than guarantees of safety.

\subsection{Recommended release practices}
\label{app:release}

We recommend a staged release strategy with defense-in-depth safeguards.

\paragraph{Evaluation-first release.}
An initial release can prioritize reproducibility by providing code for
benchmark evaluation, locality measurement, attribution analysis, and
audit-record generation without exposing a turnkey interface for
arbitrary target edits. Default configurations should remain restricted
to the model families, datasets, and edit settings evaluated in this
work.

\paragraph{Safeguarded editing interface.}
Where an editing interface is provided, requests should be logged
together with the selected feature set $S_e$, attribution scores,
adaptive budget $K_e$, attribution coverage $C_e$, and relevant
in-mask and out-of-mask drift statistics. Deployments involving more
capable checkpoints may additionally require access control, rate
limits, and review of higher-risk editing requests.

\paragraph{Safety regression testing.}
Edit success alone is insufficient for deployment. Post-edit evaluation
should include locality, broad behavioral drift, refusal behavior,
toxicity, bias, jailbreak susceptibility, and any task-specific safety
criteria relevant to the deployment setting. A release should proceed
only when the edited model satisfies the corresponding safety and
behavioral regression requirements.

\paragraph{Artifact release choices.}
Some artifacts may increase the ease of performing targeted
interventions, including SAE dictionaries for highly capable models and
automated target-specific scoring or masking pipelines. Lower-risk
release options include aggregate statistics, diagnostic outputs,
smaller-model artifacts, or access restricted to research settings.

\paragraph{Operational monitoring.}
Deployed edits should be monitored for distributional drift, unexpected
guardrail failures, and behavioral changes on broad prompt sets.
Feature-level audit records indicate where the edit signal was routed
and what collateral drift was measured, but they do not establish that
all downstream effects have been identified.

\subsection{Intended use}
\label{app:positiveuse}

The intended use of \method{} is controlled model maintenance,
debugging, and evaluation, particularly in settings where an update
should alter a narrow target behavior while limiting collateral change.
The method is not intended as a mechanism for unreviewed arbitrary model
modification. Responsible use should combine feature-level diagnostics
with conventional safety evaluation, controlled release procedures, and
post-edit monitoring.

\paragraph{Minimum provenance record.}
For reproducible and auditable deployment, each released edit should
retain the identifiers or hashes of the model, tokenizer, SAE, adapter,
code, and evaluator configuration; the edit instance and random seed;
the selected feature set $S_e$; $K_e$; attribution scores; coverage and
saturation statistics; relevant trainable-path diagnostics; and pre- and
post-edit efficacy, locality, KL, uncertainty, and safety measurements.
For aggregate metrics such as ReCoE \cf{}, the underlying denominators
should also be preserved.

\paragraph{Rollback and incident response.}
Adapters should remain separable from the base model so that an edited
state can be disabled without modifying the underlying checkpoint.
Deployments should retain the most recent approved artifact and define
thresholds for locality, safety, and behavioral drift. If an edit
violates these thresholds, the adapter can be disabled, the previous
approved state restored, and the associated audit evidence retained for
diagnosis. Potential failure sources include unstable feature
selection, insufficient mask capacity, uncovered trainable paths, and
evaluation drift. A revised edit should be released only after the
relevant evaluation suite is rerun successfully.

\end{document}